\documentclass[aps,pre,onecolumn,superscriptaddress,longbibliography,nofootinbib]{revtex4-2}

\usepackage{amsmath,amssymb,amsthm}
\usepackage{bm}
\usepackage{graphicx}
\usepackage{booktabs}
\usepackage{listings}
\usepackage[colorlinks=true,linkcolor=blue,citecolor=blue,urlcolor=blue]{hyperref}

\theoremstyle{plain}
\newtheorem{Theorem}{Theorem}
\newtheorem{Proposition}{Proposition}
\newtheorem{Corollary}{Corollary}
\theoremstyle{definition}
\newtheorem{Example}{Example}

\newcommand{\vx}{\mathbf{x}}
\newcommand{\vw}{\mathbf{w}}

\newcommand{\nF}{n_{\mathrm{F}}}
\newcommand{\nB}{n_{\mathrm B}}
\newcommand{\Sres}{S_{\mathrm{res}}}
\newcommand{\Stot}{S_{\mathrm{tot}}}
\newcommand{\kfree}{k_{\mathrm{free}}}
\newcommand{\Teff}{T_{\mathrm{eff}}}
\newcommand{\R}{\mathbb{R}}
\DeclareMathOperator*{\argmax}{arg\,max}

\begin{document}

\title{Support Vector Machines as Degenerate Fermi and Bose Systems: Exclusion, Residual Entropy and Condensation in Margin Classifiers}

\author{Eugene Pinsky}
\email{epinsky@bu.edu}
\affiliation{Department of Computer Science, Metropolitan College, Boston University, 1010 Commonwealth Avenue, Boston, Massachusetts 02215, USA}

\date{\today}

\begin{abstract}
We show that the soft-margin support vector machine (SVM) is exactly the zero-temperature limit of a maximum-entropy allocation of support among training points, a self-consistent gas of fermions. Smoothing the hinge loss at a temperature makes the SVM dual a grand potential: dual variables are occupation numbers, the box constraint is Pauli exclusion, the margin target is the chemical potential, and the Karush--Kuhn--Tucker conditions are the zero-temperature Fermi--Dirac distribution; logistic regression is the same system at finite temperature. We prove a residual-entropy law: as the temperature goes to zero, the smoothed objective approaches the SVM optimum with slope equal to the entropy of the free support vectors, and when the optimum is not unique, the limit selects the maximum-entropy solution, which on Fisher's Iris data differs from the one returned by a standard solver. Bose--Einstein statistics yields the hard-margin SVM, whose total occupation diverges at the separability threshold: Bose--Einstein condensation. A kernel changes the interaction between training points, not their statistics, and decides whether the Bose system exists. Switching networks and the Erlang loss system obey the same two statistics, and fitting a logistic intercept is computing a fugacity. On breast-cancer data, the residual-entropy law holds to within $0.02\%$.
\end{abstract}

\maketitle

\section{Introduction}

Support vector machines~\cite{Boser1992,CortesVapnik1995,Vapnik1998,ScholkopfSmola2002} and logistic regression~\cite{Bishop2006,Hastie2009} are two of the most widely used linear classifiers. The analogy between learning and statistical physics is old and productive. Replica and cavity methods describe the storage capacity and generalization of perceptrons~\cite{Gardner1988,GardnerDerrida1988,Seung1992,EngelVandenBroeck2001}, and the same methods were applied to support vector machines (SVMs) shortly after their introduction~\cite{Dietrich1999}. In that line of work, the statistical-mechanics apparatus is a \emph{tool} for averaging over random data. The classifier itself is not usually viewed as a physical system with its own thermodynamics.

This paper takes the second view. We ask what kind of physical system a margin classifier \emph{is}, and we find a precise answer: the soft-margin SVM is the ground state of a self-consistent gas of fermions. The resemblance between the logistic sigmoid and the Fermi function is widely noticed, and smoothing the hinge loss with a temperature parameter is known~\cite{Zhang2012}. What has not been done, to our knowledge, is to take the correspondence seriously as an exact statement about the optimization problem and to derive from it predictions that are new on the machine-learning side. That is the purpose of this paper.

\subsection{Two worked examples: the hard and the soft margin}\label{sec:examples}

We do not assume that the reader is familiar with support vector machines, and we begin with two small examples in the plane, worked out with explicit numbers. A linear classifier assigns to a point $\vx\in\R^2$ the label $\operatorname{sign}f(\vx)$, where $f(\vx)=\vw\cdot\vx+b$; the decision boundary is the line $f(\vx)=0$. For a labeled point $(\vx_i,y_i)$, $y_i\in\{+1,-1\}$, the quantity $m_i=y_if(\vx_i)$ is its (functional) margin: it is positive when the point is classified correctly and large when the point is far on the correct side. We follow the textbook order and treat separable data first.

\begin{Example}[Hard margin]\label{ex:hard}
\upshape Consider the thirteen points of Figure~\ref{fig:ex1}: seven with label $+1$, among them $B=(1,3)$, $G=(2,1)$ and $F=(1,4)$, and six with label $-1$, among them $A=(1,1)$ and $E=(1,0)$. (We skip the letter $C$, which is reserved for the regularization parameter of the SVM introduced in Example~\ref{ex:soft}.) The two classes can be separated by a straight line, in fact, by infinitely many. The hard-margin SVM~\cite{Boser1992} chooses the line that leaves the widest empty band between the classes. It requires every point to satisfy $m_i=y_if(\vx_i)\ge1$, which fixes the scale of $\vw$ so that the lines $f(\vx)=\pm1$ bound the band, and among all such $(\vw,b)$ it minimizes $\frac12\|\vw\|^2$:
\[
\min_{\vw,b}\ \tfrac12\|\vw\|^2\qquad\text{subject to}\qquad m_i=y_i(\vw\cdot\vx_i+b)\ge1\quad\text{for all }i.
\] Since the distance between the lines $f=\pm1$ is $2/\|\vw\|$, minimizing $\|\vw\|$ maximizes the width.

\begin{figure}[tp]
\centering
\centering
\includegraphics[width=\linewidth]{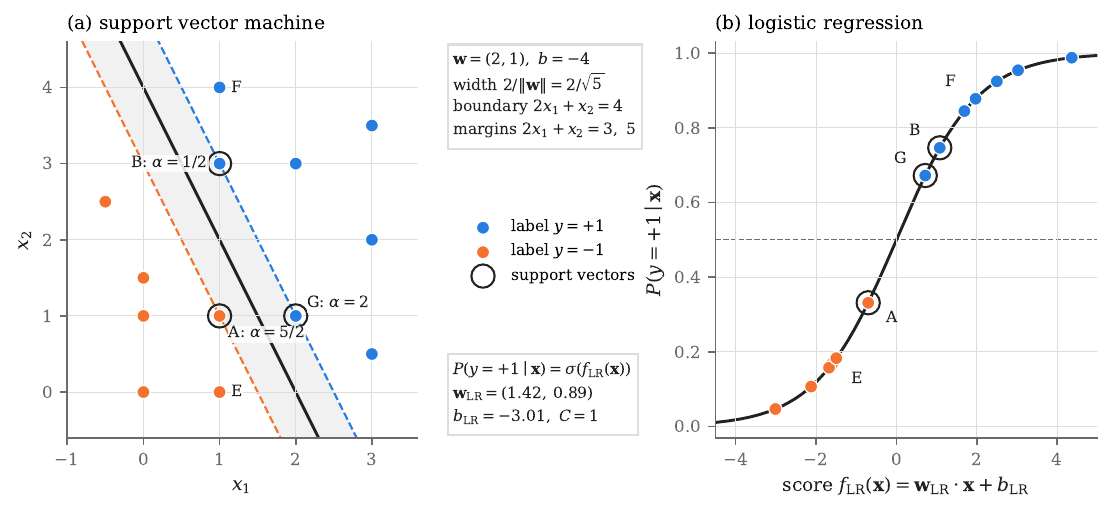}
\caption{Example~\ref{ex:hard}. (\textbf{a}) The hard-margin SVM. The decision boundary $2x_1+x_2=4$ (solid), the margin lines $2x_1+x_2=3$ and $5$ (dashed), the empty margin (shaded) of width $2/\sqrt5$, and the three support vectors $A$, $B$, $G$ (circled) with their weights. Only these three points determine the boundary: moving or deleting any other point, as long as it stays outside the margin, leaves the solution unchanged. No point lies inside the margin: in physical terms, no level lies below the chemical potential, the Bose condition. (\textbf{b}) $L_2$-regularized logistic regression on the same data, with $C=1$: every point is placed on the logistic curve $P(y=+1\mid\vx)=\sigma(f_{\mathrm{LR}}(\vx))$ at its own score, with the support vectors of panel (\textbf{a}) circled. The three support vectors are the three points closest to $P=\frac12$, the points logistic regression is least certain about; points far from the boundary lie on the flat parts of the curve. Every point has a probability strictly between $0$ and $1$, so in logistic regression every point carries some weight (Section~\ref{sec:logreg}).\label{fig:ex1}}
\end{figure}

The solution is $\vw=(w_1,w_2)=(2,1)$ and $b=-4$. The decision boundary is the line $2x_1+x_2=4$, the margin lines are $2x_1+x_2=3$ and $2x_1+x_2=5$, and the width of the margin is $2/\|\vw\|=2/\sqrt5\approx0.89$. Three points lie exactly on the margin lines: $f(A)=2+1-4=-1$, so $m_A=1$, and $f(B)=f(G)=1$. Every other point lies strictly beyond the margin; for example, $f(3,2)=4$ and $f(E)=-2$. These three points are the \emph{support vectors}: the solution depends on them alone. It can be written as $\vw=\sum_i\alpha_iy_i\vx_i$ with weights $\alpha_i\ge0$ that satisfy $\sum_i\alpha_iy_i=0$; here
\[
\alpha_A=\tfrac52,\quad\alpha_B=\tfrac12,\quad\alpha_G=2,\qquad \tfrac12(1,3)+2\,(2,1)-\tfrac52(1,1)=(2,1),\qquad \tfrac12+2-\tfrac52=0,
\]
and $\alpha_i=0$ for every other point. These weights solve the \emph{dual} problem, which is the form in which the SVM is usually solved:
\[
\min_{\bm\alpha}\ \Omega(\bm\alpha)=\underbrace{\tfrac12\Big\|\sum_i\alpha_iy_i\vx_i\Big\|^2}_{U}\;-\;\underbrace{\sum_i\alpha_i}_{N}\qquad\text{subject to}\qquad \alpha_i\ge0,\quad \sum_i\alpha_iy_i=0.
\]
Here $U=\frac12\|\vw\|^2$ and $N=\sum_i\alpha_i$. At the solution $U=\frac52$, $N=5$ and $\Omega=-\frac52$, which is minus the optimal value $\frac12\|\vw\|^2=\frac52$ of the problem above. We use the letter $\Omega$ because this function is the grand potential~\eqref{eq:intro} of Section~\ref{sec:construction} at zero temperature and without an upper limit on the weights: it is the quantity whose minimum the physical system seeks. Note also that $N=\sum_i\alpha_i=5=\|\vw\|^2$, an identity we shall meet again (Section~\ref{sec:hard}).

\emph{Classifying a new point.} Once $\vw$ and $b$ are known the training data are no longer needed. A new point $\vx^*=(x_1^*,x_2^*)$ is assigned the label $\hat y^*=\operatorname{sign}f(\vx^*)$, and the value of $f(\vx^*)=\vw\cdot\vx^*+b=2x_1^*+x_2^*-4$ also tells us how confident the assignment is:
\[
\hat y^*=\begin{cases}
+1, & \vw\cdot\vx^*+b\ge1 \quad\text{(beyond the $+$ margin line: confident)},\\
+1, & 0<\vw\cdot\vx^*+b<1 \quad\text{(inside the margin: less confident)},\\
-1, & -1<\vw\cdot\vx^*+b<0 \quad\text{(inside the margin: less confident)},\\
-1, & \vw\cdot\vx^*+b\le-1 \quad\text{(beyond the $-$ margin line: confident)}.
\end{cases}
\]
For example, $\vx^*=(\frac12,\frac12)$ gives $f=1+\frac12-4=-\frac52\le-1$, so it is assigned $-1$, and $\vx^*=(5,5)$ gives $f=10+5-4=11\ge1$, so it is assigned $+1$. The point $\vx^*=(1.5,1.2)$ gives $f=0.2$: it is assigned $+1$, but it lies inside the empty margin, closer to the boundary than any training point, and the assignment is the least certain. In general $|f(\vx^*)|/\|\vw\|$ is the distance of $\vx^*$ from the boundary. Turning $f$ into a probability of the label is what logistic regression does (Figure~\ref{fig:ex1}b), and in this paper it is the finite-temperature version of the same construction (Section~\ref{sec:logreg}).

\emph{Physical reading.} In this paper each point is an energy level with energy $\varepsilon_i=m_i$, the margin target $1$ is the chemical potential $\mu$, and the weight $\alpha_i$ is the occupation of the level. The machine-learning statement that \emph{no point may enter the margin}, $m_i\ge1$, is the physical statement that \emph{no level may lie below the chemical potential}, $\varepsilon_i\ge\mu$. This is the defining condition of a Bose--Einstein system, whose grand partition function does not exist otherwise (Section~\ref{sec:bosesite}). The occupations have no upper limit; the whole weight sits on the levels at exactly $\varepsilon=\mu$, and can be large there ($\alpha_A=5/2$). The hard-margin SVM is the ground state of a Bose system, with its support vectors as the condensate.

\emph{Energies, forces, volume and pressure.} The picture can be made concrete. The margins $m_i$ of all the points form the spectrum of energy levels: a point far from the boundary is a high level that remains empty and plays no role. Distances from the boundary are therefore energies, not volume. Each training point is a site that can hold particles, and the volume is the number of sites, here $n=13$. The weight $\alpha_i$ measures how hard point $i$ pushes on the empty band between the classes. Only the three points touching its edges push, and their total push $N=\sum_i\alpha_i=5$ equals $\|\vw\|^2=4/(\text{width})^2$: it grows as the inverse square of the width. The pressure is the optimal objective per point, $P=\frac12\|\vw\|^2/n=\frac5{26}\approx0.19$ (Section~\ref{sec:energy}). It is set by how close the two classes come, not by how many points lie near the boundary: further points placed exactly on the margin lines would not change $\vw$, but would share the same total push among more support vectors. If the classes are moved closer together, the band narrows, and the pressure rises; when they touch, the band closes, the pressure and the total push diverge, and the hard-margin SVM ceases to exist. This divergence is Bose--Einstein condensation (Section~\ref{sec:limit}). Finally, the temperature here is zero: every point either pushes or does not. Logistic regression (Figure~\ref{fig:ex1}b) is the same system at a finite temperature, in which every point pushes a little.
\end{Example}

\begin{Example}[Soft margin]\label{ex:soft}
\upshape Add to the data of Example~\ref{ex:hard} one more point, $D=(1,3.5)$ with label $-1$ (Figure~\ref{fig:ex2}). It lies on the segment between $B$ and $F$, both labeled $+1$, so no straight line can separate the classes and the hard-margin problem has no solution. The soft-margin SVM~\cite{CortesVapnik1995} allows points to violate the margin at a price: it minimizes
\[
\tfrac12\|\vw\|^2+C\sum_i\max\bigl(0,\,1-m_i\bigr),
\]
where the second term, the hinge loss, charges each point in proportion to how far it falls short of $m_i=1$. The constant $C>0$ is the \emph{cost of a margin violation}: a hyperparameter, chosen by the user before training, that sets the price of one unit of violation relative to the width of the margin (which is controlled by $\frac12\|\vw\|^2$). A small $C$ makes violations cheap, so the SVM accepts several of them in exchange for a wide margin; a large $C$ makes them expensive, and as $C\to\infty$ none is tolerated, which is the hard margin of Example~\ref{ex:hard} whenever the data are separable. In practice $C$ is tuned, for instance by cross-validation~\cite{Hastie2009}. We take $C=1$. The solution is $\vw=(1,\tfrac12)$ and $b=-2$, that is, $f(\vx)=\frac12(2x_1+x_2-4)$. The decision boundary is the same line $2x_1+x_2=4$ as before, but the margin lines are now $2x_1+x_2=2$ and $2x_1+x_2=6$, and the width is $2/\|\vw\|=4/\sqrt5\approx1.79$, twice that of Example~\ref{ex:hard}. The points now fall into three groups.

\begin{figure}[tp]
\centering
\centering
\includegraphics[width=\linewidth]{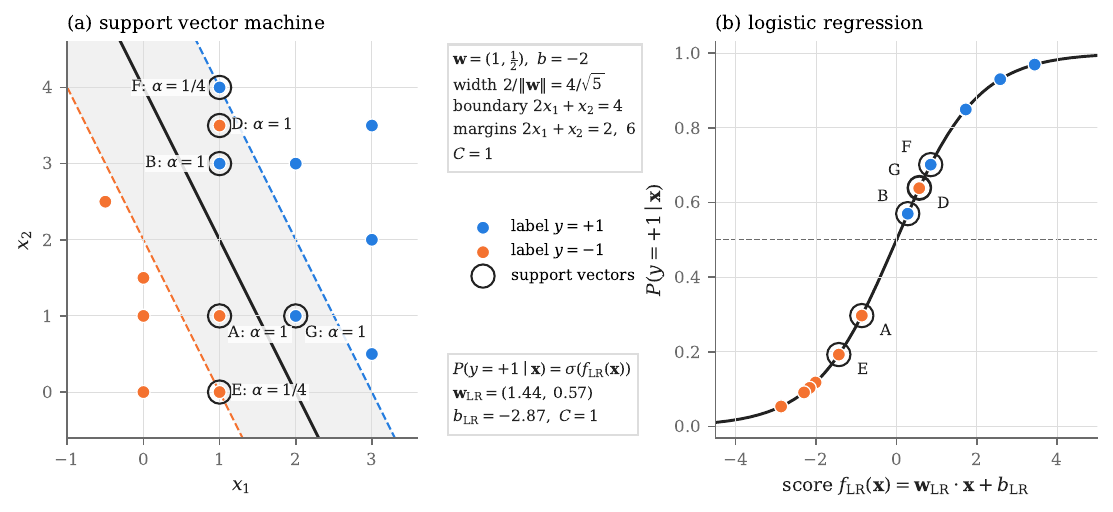}
\caption{Example~\ref{ex:soft}. (\textbf{a}) The soft-margin SVM with $C=1$ on the data of Figure~\ref{fig:ex1} plus the point $D$, which makes the classes inseparable. The boundary is unchanged, but the margin doubles in width: once one point must be misclassified, the SVM trades a few violations for a wider margin. $A$, $B$, $G$ (inside the margin) and $D$ (misclassified) carry the maximal weight $\alpha=C=1$; $E$ and $F$ (on the margin) carry $\alpha=\frac14$. In physical terms: filled levels below the Fermi level, partially filled levels at it, and empty levels above it, with occupation at most one (Pauli exclusion). (\textbf{b}) Logistic regression with $C=1$ on the same data, as in Figure~\ref{fig:ex1}b. The six support vectors are again the six points closest to $P=\frac12$. The point $D$, with label $-1$, is misclassified by both classifiers: logistic regression gives it $P(y=+1\mid\vx)=0.64$.\label{fig:ex2}}
\end{figure}

\begin{itemize}
\item \emph{Inside the margin or misclassified}, $m_i<1$: $A$, $B$ and $G$ have $m=\frac12$ (correctly classified, but inside the margin) and $D$ has $m=-\frac34$ (on the wrong side). All four have $\alpha_i=C=1$.
\item \emph{On the margin}, $m_i=1$: $E$ and $F$, with $\alpha_E=\alpha_F=\frac14$.
\item \emph{Beyond the margin}, $m_i>1$: all other points, with $\alpha_i=0$.
\end{itemize}
One checks $\vw=B+G+\frac14F-A-\frac14E-D=(1,\frac12)$ and $\sum_i\alpha_iy_i=(1+1+\frac14)-(1+\frac14+1)=0$. The weights now obey $0\le\alpha_i\le C$: in Example~\ref{ex:hard} two support vectors carried more than one unit of weight, which the price $C=1$ no longer permits, so the weight is shared with $E$ and $F$ and the margin widens.

\emph{Classifying a new point.} The rule is the same as in Example~\ref{ex:hard}, now with $f(\vx^*)=\frac12(2x_1^*+x_2^*-4)$:
\[
\hat y^*=\begin{cases}
+1, & f(\vx^*)\ge1,\ \text{i.e.}\ 2x_1^*+x_2^*\ge6 \quad\text{(confident)},\\
+1, & 0<f(\vx^*)<1,\ \text{i.e.}\ 4<2x_1^*+x_2^*<6 \quad\text{(inside the margin)},\\
-1, & -1<f(\vx^*)<0,\ \text{i.e.}\ 2<2x_1^*+x_2^*<4 \quad\text{(inside the margin)},\\
-1, & f(\vx^*)\le-1,\ \text{i.e.}\ 2x_1^*+x_2^*\le2 \quad\text{(confident)}.
\end{cases}
\]
Since the boundary has not moved, every new point receives the same label as in Example~\ref{ex:hard}: $(\frac12,\frac12)$ gives $f=-\frac54$ and is assigned $-1$, and $(5,5)$ gives $f=\frac{11}2$ and is assigned $+1$. What changes is the confidence. The margin is twice as wide, so more points fall inside it: $\vx^*=(2.5,0.5)$ gives $f=1.5$ in Example~\ref{ex:hard}, beyond the margin, but $f=0.75$ here, inside it. The soft margin also misclassifies a training point: $f(D)=\frac12(2+3.5-4)=0.75>0$, so the classifier assigns $+1$ to $D$, whose label is $-1$. This is the price of a solution that exists for inseparable data.

\emph{Physical reading.} The cap $\alpha_i\le C$ says that the occupation $n_i=\alpha_i/C$ of each level is at most one: this is the Pauli exclusion principle. The three groups are the three kinds of level of a Fermi system at zero temperature: levels below the Fermi level $\mu$ are filled ($n=1$: $A$, $B$, $G$, $D$), levels above it are empty ($n=0$), and the levels exactly at the Fermi level are partially occupied ($n=\frac14$: $E$, $F$). This is the Fermi--Dirac distribution at $T=0$, and the soft-margin SVM is the ground state of a Fermi system.

\emph{The price $C$ and the temperature.} The dual problem changes in only one respect, the cap on the weights:
\[
\min_{\bm\alpha}\ \Omega(\bm\alpha)=U-N\qquad\text{subject to}\qquad 0\le\alpha_i\le C,\quad \sum_i\alpha_iy_i=0,
\]
with $U$ and $N$ as in Example~\ref{ex:hard}. At the solution $U=\frac58$, $N=\frac92$ and $\Omega=-\frac{31}8$, which is minus the optimal value $\frac{31}8$ of the objective above ($\frac58$ from $\frac12\|\vw\|^2$ and $\frac{13}4$ from the hinge loss). Physically, $C$ is the capacity of a site: the largest push that any single point may exert. It is not a temperature. The temperature here is still zero, since every level is full, empty, or exactly at the Fermi level. A smaller $C$ caps the push of the violating points more severely, so more points must share the load, the band widens, and more levels fill. This resembles the effect of heating, in which more points also take part, but the two are different controls: $C$ sets the size of each level, while the temperature $T$ of Section~\ref{sec:construction} sets how sharply the levels fill, and in this paper $T$ is varied at fixed $C$. Letting $C\to\infty$ removes the cap and returns to the Bose system of Example~\ref{ex:hard} when the data are separable. The pressure is again the optimal objective per point, $P=\frac{31}8/14\approx0.28$. It is higher than in Example~\ref{ex:hard} although the band is twice as wide, because the four points inside it or on the wrong side now add their violations: overlap between the classes raises the pressure.
\end{Example}

Throughout the paper, we develop the soft margin first, although the examples above follow the textbook order. The soft margin is the general case: it exists for any data, the hard margin requires separability, and the hard margin is recovered from the soft one either by letting the violation cost $C$ of Example~\ref{ex:soft} tend to infinity or, at fixed cost $C$, by passing from the Fermi to the Bose system and letting the temperature go to zero (Section~\ref{sec:hard}). Section~\ref{sec:iris} applies the same reading to a real data set, Fisher's Iris data, where both systems appear side by side.

\subsection{The central construction: the SVM as a physical system}\label{sec:construction}

Each training point $(\vx_i,y_i)$ is a single-particle level with energy equal to its functional margin, $\varepsilon_i=y_i f(\vx_i)$. Smoothing the hinge loss at temperature $T$ and taking the convex dual, we obtain (Theorem~\ref{thm:grand})
\begin{equation}
\Omega(\bm\alpha)=\underbrace{\tfrac12\textstyle\sum_{ij}q_iq_jK_{ij}}_{U}\;-\;\mu\underbrace{\textstyle\sum_i\alpha_i}_{N}\;-\;T\underbrace{C\textstyle\sum_iS(\alpha_i/C)}_{\Stot},\qquad q_i=\alpha_iy_i,\label{eq:intro}
\end{equation}
Here $\Omega(\bm\alpha)$ is the grand potential of the system as a function of the occupations $\bm\alpha=(\alpha_1,\dots,\alpha_n)$: the smoothed SVM solution is the $\bm\alpha$ that minimizes it subject to $0\le\alpha_i\le C$ and $\sum_i\alpha_iy_i=0$. In physics, the grand potential of a system in contact with a reservoir at temperature $T$ and chemical potential $\mu$ is $\Omega=U-\mu N-TS$, energy minus the reward for particles minus temperature times entropy, and equilibrium is the state that minimizes it. Equation~\eqref{eq:intro} is its variational (Landau) form: it is defined for any trial occupations $\bm\alpha$ and equals the thermodynamic grand potential at the minimizing $\bm\alpha$. In SVM terms, $-\Omega$ is the SVM dual objective with an entropy term added (Theorem~\ref{thm:grand}), and its three terms are:
\begin{itemize}
\item $U=\frac12\sum_{ij}q_iq_jK_{ij}=\frac12\|\vw\|^2$, the interaction energy of the charges, which is also the regularizer of the SVM;
\item $-\mu N=-\sum_i\alpha_i$, the linear term of the SVM dual, which rewards giving points weight and comes from the hinge loss;
\item $-T\Stot$, the entropy of the occupations, which is the smoothing and vanishes at $T=0$.
\end{itemize}
Minimizing $\Omega$ over the allowed occupations is therefore equivalent to solving the smoothed SVM, and the minimum yields the optimal objective, $V(T)=-\min\Omega$; at $T=0$ this is the standard SVM dual, whose minimizer is the set of support-vector weights.

In~\eqref{eq:intro}, $\alpha_i\in[0,\, C]$ is the dual variable of point $i$, the weight of Examples~\ref{ex:hard} and~\ref{ex:soft}, so that $\vw=\sum_i\alpha_iy_i\vx_i$; $n_i=\alpha_i/C\in[0,1]$ is the fraction of its maximum weight that the point receives, which is the mean occupation of level $i$, the probability that the level is filled; $K_{ij}=\vx_i\cdot\vx_j$ for the linear SVM, or a kernel function $k(\vx_i,\vx_j)$ in general (Section~\ref{sec:kernels}); $S(n)=-n\ln n-(1-n)\ln(1-n)$, defined for $0\le n\le1$, is the entropy of a fermionic level with mean occupation $n$, the Shannon entropy of the alternative filled or empty; and $\mu=1$ is the chemical potential, the margin target of the SVM.

The temperature $T\ge0$ is the parameter that smooths the hinge loss: it rounds the corner of the hinge over a width of order $T$ (Section~\ref{sec:smooth}). At $T=0$, the loss is the hinge itself, every occupation is $n_i=0$ or $n_i=1$ except for points lying exactly on the margin, and $\Omega$ is the dual of the SVM. At higher temperature the occupations spread smoothly between $0$ and $1$, points farther from the margin receive some weight, and the classifier commits less sharply to any single boundary; at $T=1$, with $\mu=0$, it is regularized logistic regression (Section~\ref{sec:logreg}). Lower temperature therefore means a sharper, more selective classifier in which fewer points carry the support, and $T\to0$ is the SVM.

Read through Jaynes' maximum-entropy principle~\cite{Jaynes1957}, the smoothed solution is the least committal allocation of support among the training points consistent with a given quality of fit, and the SVM is its zero-temperature limit (Section~\ref{sec:maxent}).

Every element of the SVM acquires a physical meaning: the functional margin $m_i=y_if(\vx_i)$ is the energy $\varepsilon_i$ of level $i$ and the margin target is the chemical potential $\mu$; the dual variables $\alpha_i$ are occupation numbers, $n_i=\alpha_i/C$, and their sum $N=\sum_i\alpha_i$ is the particle number; the box constraint $0\le\alpha_i\le C$ is Pauli exclusion, $n_i\le1$; the kernel $K_{ij}$ is a pairwise interaction between the charges $q_i=\alpha_iy_i$; the weight vector $\vw=\sum_iq_i\vx_i$ is their dipole moment; and the bias $b$ is the potential enforcing charge neutrality, $\sum_iq_i=0$, between the two classes. At fixed weights, the sites of the soft-margin SVM form an ideal Fermi gas on the spectrum of margins, and those of the hard-margin SVM an ideal Bose gas, the two systems treated in Chapters~8 and~7 of Pathria~\cite{Pathria1996}. Because the weight vector is itself determined by the occupations, the levels are set self-consistently, and the precise statement is that each is an ideal gas in a self-consistent (Hartree) field.

Throughout the paper we follow the data of Examples~\ref{ex:hard} and~\ref{ex:soft} and add the physical ingredients one at a time: the Fermi and Bose functions (Figures~\ref{fig:s2} and~\ref{fig:s2b}), kernels as the medium through which the points interact (Figure~\ref{fig:kernels}), temperature (Figure~\ref{fig:s3}), the Fermi sea (Figure~\ref{fig:s4}), logistic regression as the same system at finite temperature (Figure~\ref{fig:s7}), charges and the dipole moment (Figure~\ref{fig:s5}), the three quantum statistics (Figure~\ref{fig:s8}) and, finally, exclusion versus condensation (Figure~\ref{fig:s6}). The dictionary between the two languages is assembled in the same way, in short tables placed next to the results that establish each entry (Tables~\ref{tab:levels}--\ref{tab:ensembles}).

\subsection{Main results}\label{sec:contrib}

The construction is useful only if it predicts something. We report five results.
\begin{enumerate}
\item \emph{An exact correspondence} (Section~\ref{sec:grand}). The temperature-smoothed SVM dual is the grand potential~\eqref{eq:intro}, and its solution is the maximum-entropy allocation of support at fixed energy; its stationarity conditions are a self-consistent Fermi--Dirac distribution, and its $T\to0$ limit reproduces the Karush--Kuhn--Tucker (KKT) conditions as the zero-temperature Fermi distribution, with free support vectors as partially occupied states at the Fermi level.
\item \emph{A residual-entropy law} (Section~\ref{sec:lowT}). The optimal smoothed objective obeys $V(T)=V(0)+T\,\Sres+o(T)$, with $\Sres$ the entropy of the degenerate Fermi-level states, bounded by $C\,\kfree\ln2$. For $T>0$, the thermodynamic identity $dV/dT=\Stot(T)$ holds exactly. The law quantifies the cost of smoothing the hinge loss and identifies the free support vectors as the only source of a first-order effect; we verify this on synthetic data, Fisher's Iris data, and the Wisconsin diagnostic breast-cancer data set. Thermal and parameter fluctuations combine into an effective temperature, $\Teff^2=T^2+\pi s^2/8$.
\item \emph{Maximum-entropy selection} (Corollary~\ref{cor:maxent} and Section~\ref{sec:iris}). When the SVM optimum is not unique, the zero-temperature limit selects the solution of maximum entropy among the optimal ones. This is a concrete instance of Jaynes' principle inside a standard learning algorithm, and it is visible on real data: on the Iris data, two coincident flowers on the margin receive the weights $0.707$ and $1.000$ from a standard solver and $0.854$ each in the limit, and only the maximum-entropy value is consistent with the measured residual entropy.
\item \emph{Three statistics, three classifiers; exclusion prevents condensation} (Sections~\ref{sec:statistics}, \ref{sec:kernels} and~\ref{sec:limit}). Replacing fermionic by bosonic entropy yields the hard-margin SVM exactly, as a barrier method. Its total occupation equals $1/\kappa^2$, where $\kappa$ is the margin, and on random data it diverges as $32/[\pi(2-\alpha)^2]$ at the separability threshold $\alpha=n/d=2$. The soft-margin SVM, which obeys exclusion, passes through the same threshold smoothly. Maxwell--Boltzmann statistics, which lies between the two, yields the exponential loss of boosting. The residual-entropy law has a bosonic counterpart (Section~\ref{sec:boseresid}), which is not capped by $\ln2$ per point. A kernel changes the interaction between the points but not their statistics, and it decides whether the Bose system exists and how close it is to condensation.
\item \emph{The same statistics elsewhere} (Sections~\ref{sec:ensembles} and~\ref{sec:others}). Switching networks of computer systems are Fermi systems without transitions, and the Erlang loss system of telephone engineering condenses like the hard-margin SVM, with the same kind of finite-size window. Fitting the intercept of logistic regression is computing the fugacity of a grand-canonical ensemble, and the equivalence of ensembles explains the equivalence of the $C$-SVM and the $\nu$-SVM.
\end{enumerate}
Section~\ref{sec:ensembles} places the construction in a methodological lineage. Statistical-mechanical methods were introduced into the performance analysis of telephone and computer systems by Bene\v{s}~\cite{Benes1963,Benes1963BSTJ}, Ferdinand~\cite{Ferdinand1970} and Yemini~\cite{Yemini1983}; the equilibrium theory of reversible stochastic networks developed by Kelly~\cite{Kelly1979} and Whittle~\cite{Whittle1986} supplied the product-form Gibbs distributions on which such analyses rest. These ideas were developed into a computational method, \emph{ensemble averaging}, in a series of papers by the author and co-workers~\cite{PinskyYemini1984,Pinsky1986,WangPinsky1989}. We show that the central step of that method, choosing a fugacity so that the grand-canonical mean matches a prescribed size, is the same convex problem as fitting a logistic classifier, and that the equivalence of canonical and grand-canonical ensembles, which underlies the method, explains the known equivalence of the $C$-SVM and the $\nu$-SVM~\cite{Scholkopf2000,ChangLin2001}.

\subsection{Relation to prior work}\label{sec:prior}

Statistical mechanics of SVM generalization was developed by Dietrich, Opper and Sompolinsky~\cite{Dietrich1999} and, for the closely related maximally stable perceptron, by Gardner~\cite{Gardner1988}. Risau-Gusman and Gordon extended the replica analysis to soft-margin classifiers, obtaining their typical learning curves for realizable and unrealizable tasks~\cite{RisauGusman2001}, and Cohen and Sompolinsky developed a mean-field theory of soft-margin classification of object manifolds~\cite{CohenSompolinsky2022}. These works compute typical properties of random data in the thermodynamic limit; the identities derived here (the grand potential, the residual-entropy law and the correspondence of statistics) hold exactly for any finite data set, and the two approaches meet in Section~\ref{sec:limit}. Sollich interpreted the SVM as the maximum a posteriori solution of an inference problem with a Gaussian-process prior and defined a normalized SVM evidence for setting $C$ and the kernel parameters~\cite{Sollich2002}; the weight-space partition function of Section~\ref{sec:partition} is closely related, the difference being that here, at $\beta=1/(CT)$, the smoothing temperature turns each site factor into a normalized Fermi function, so that no separate normalization of the hinge loss is needed. Zhang et~al.~\cite{Zhang2012} introduced a temperature-indexed family of losses bridging the hinge and logistic losses via maximum entropy, and Jaakkola and Haussler~\cite{JaakkolaHaussler1999} derived the dual of kernel logistic regression, which contains binary-entropy terms. On separable data, logistic regression converges in direction to the maximum-margin SVM~\cite{Rosset2004,Soudry2018}. A thermodynamic reading of statistical learning, with Gibbs posteriors and an inverse temperature, underlies PAC-Bayesian classification~\cite{Catoni2007}; there the temperature acts on a distribution over classifiers, whereas here it acts on the occupation of individual training points. Maximum entropy discrimination~\cite{Jaakkola2000MED} recovers the SVM from a maximum-entropy principle over \emph{distributions of classifier parameters}, the SVM arising as a special case of a minimum-relative-entropy projection. The entropy in the present construction lives on the other side of the duality: it is the entropy of the occupations of individual training points, and it is this choice that produces fermionic statistics, a Fermi surface formed by the free support vectors, and the residual-entropy law. Closest in construction is recent work on quantum hypothesis testing and semidefinite optimization~\cite{LiuWilde2026}, which interprets the eigenvalue constraint $0\le m_i\le1$ of a measurement operator as Pauli exclusion and regularizes with a Fermi--Dirac entropy. The present paper applies the same mechanism to the dual variables of margin classifiers, where it acquires a different physical content: charges, a self-consistent field, a Fermi surface formed by the free support vectors, and the low-temperature laws derived below. Our contribution is to assemble these facts into one exact thermodynamic formulation and to derive from it the residual-entropy law, the condensation picture and the ensemble interpretation of $C$- and $\nu$-SVMs, none of which, to our knowledge, appear in the literature.

\subsection{Organization of this paper}\label{sec:organization}

This paper is organized as follows. In Section~\ref{sec:sites} we treat a single training point as a two-state site and show that its occupation follows Fermi--Dirac statistics when the support is capped and Bose--Einstein statistics when it is not. In Section~\ref{sec:grand}, we assemble the sites into the temperature-smoothed soft-margin SVM, show that its dual is the grand potential of a Fermi gas, and interpret the kernels, the KKT conditions, and the bias in physical terms. Section~\ref{sec:spins} introduces the partition functions of the model, its spin and Ising formulation, and logistic regression as the finite-temperature state of the same system. In Section~\ref{sec:bose} we show that the hard-margin SVM is a Bose gas and compare the three statistics and the losses they produce. Section~\ref{sec:lowT} derives the low-temperature thermodynamics of the SVM: the fermionic and bosonic residual-entropy laws, the maximum-entropy selection of degenerate solutions, and the energy and pressure. In Section~\ref{sec:ensembles} we identify the $C$-SVM and the $\nu$-SVM with the grand-canonical and canonical ensembles and show that fitting a logistic classifier is computing a fugacity. Section~\ref{sec:limit} studies the thermodynamic limit: the separability transition as Bose condensation and its scaling. Section~\ref{sec:others} places the SVM among other systems with the same statistics, switching networks and the Erlang loss system, whose large-size limits show the same absence of transitions under exclusion and the same condensation, and it ends with a dictionary between the three languages. In Section~\ref{sec:iris}, we apply the construction to Fisher's Iris data, and in Section~\ref{sec:numerics}, we verify the predictions on synthetic and breast-cancer data. Section~\ref{sec:outlook} collects further consequences for SVMs and kernel methods, stated as conjectures or directions, including cluster expansions, feature correlations and cut-set decompositions. Section~\ref{sec:modern} looks beyond margin classifiers and asks how the same physics applies to overparameterized models, deep networks, and large language models. Finally, we conclude with Section~\ref{sec:conclusions}.

\subsection{Use of generative AI}\label{sec:ai}

The author used Claude (Opus 5.5, Anthropic) as a coding and writing assistant. Claude was used to write the Python scripts that implement the simulations, numerical checks, and figures; to help derive and check the formulas in Sections~\ref{sec:sites}--\ref{sec:limit}, \ref{sec:outlook} and~\ref{sec:modern}; and to draft and edit text. All tables and figures are produced by these scripts from the worked examples of Section~\ref{sec:examples}, from synthetic data with fixed random seeds, and from the public data sets described in Sections~\ref{sec:iris} and~\ref{sec:numerics}; none was generated directly by the AI tool. The author directed the research and reviewed all derivations, code, and text. The scripts are deterministic and are provided in the replication package \url{https://github.com/eugenepinsky1/svm_fermi}, so every reported number can be reproduced without the AI tool.

\section{A Training Point as a Fermi or Bose Site}\label{sec:sites}

The physical picture is built from independent sites in contact with a reservoir. We first treat the two quantum statistics at a single site, without reference to the SVM, and identify the machine-learning object each describes.

\subsection{Fermions and the logistic function}\label{sec:fermisite}

Consider training data $\{(\vx_i,y_i)\}_{i=1}^n$ with $\vx_i\in\R^d$, $y_i\in\{-1,+1\}$, and a linear score $f(\vx)=\vw\cdot\vx+b$. Logistic regression~\cite{Bishop2006,Hastie2009} models
\begin{equation}
P(y=+1\mid\vx)=\frac{e^{f(\vx)}}{1+e^{f(\vx)}}=\frac{1}{e^{-f(\vx)}+1}.\label{eq:logistic}
\end{equation}
A single fermionic level with energy $E$ in contact with a reservoir at chemical potential $\mu$ and temperature $T$ has grand partition function $\mathcal{Z}=1+e^{-(E-\mu)/T}$ and mean occupation
\begin{equation}
\nF(E)=\frac{1}{e^{(E-\mu)/T}+1}.\label{eq:fermi}
\end{equation}
Equation~\eqref{eq:logistic} is~\eqref{eq:fermi} with $-(E-\mu)/T=f(\vx)$; the normalizer $1+e^{f}$ is the single-site partition function, and for independent sites $\mathcal{Z}=\prod_i(1+e^{z_i})$. Writing the label as a spin, $s=2n-1\in\{\pm1\}$, gives the equivalent Ising form $P(s)=e^{sf/2}/[2\cosh(f/2)]$; we use the occupation (fermion) language throughout.

\begin{figure}[htbp]
\centering
\includegraphics[width=\linewidth]{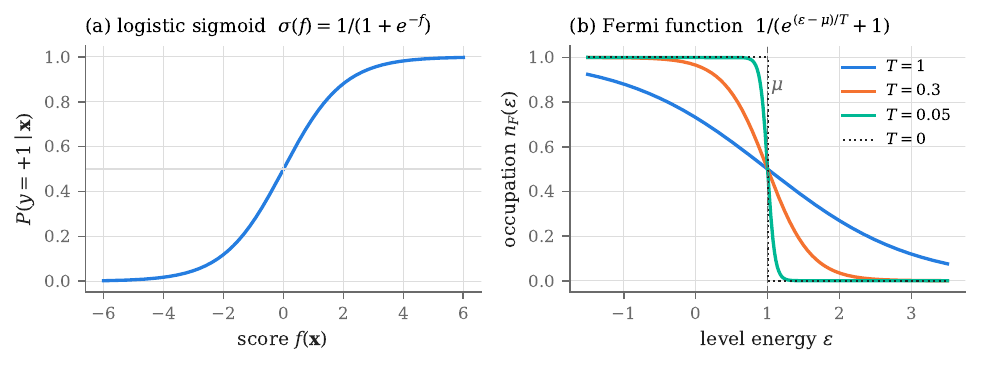}
\caption{The same curve in two languages. (\textbf{a}) The logistic sigmoid of machine learning, the probability of label $+1$ as a function of the score. (\textbf{b}) The Fermi--Dirac occupation of a level of energy $\varepsilon$ at chemical potential $\mu$. As the temperature decreases, the occupation sharpens into the step function (dotted), the zero-temperature limit that will turn out to be the SVM.\label{fig:s2}}
\end{figure}

The overall scale of $\vw$ plays the role of an inverse temperature: writing $f(\vx)=(\hat\vw\cdot\vx+\hat b)/T_{\mathrm{geo}}$ with $\|\hat\vw\|=1$ gives $T_{\mathrm{geo}}=1/\|\vw\|$. On linearly separable data, the unregularized logistic likelihood is maximized only as $\|\vw\|\to\infty$, so logistic regression drives itself to zero temperature, and its direction converges to the maximum-margin separator~\cite{Rosset2004,Soudry2018}. In the SVM normalization $\min_iy_if(\vx_i)=1$ the geometric margin equals $T_{\mathrm{geo}}$. In what follows, we introduce the temperature explicitly, as a smoothing parameter of the loss, which keeps the two roles of $\|\vw\|$ separate.

\subsection{Bosons and the logarithmic barrier}\label{sec:bosesite}

\begin{figure}[htbp]
\centering
\includegraphics[width=\linewidth]{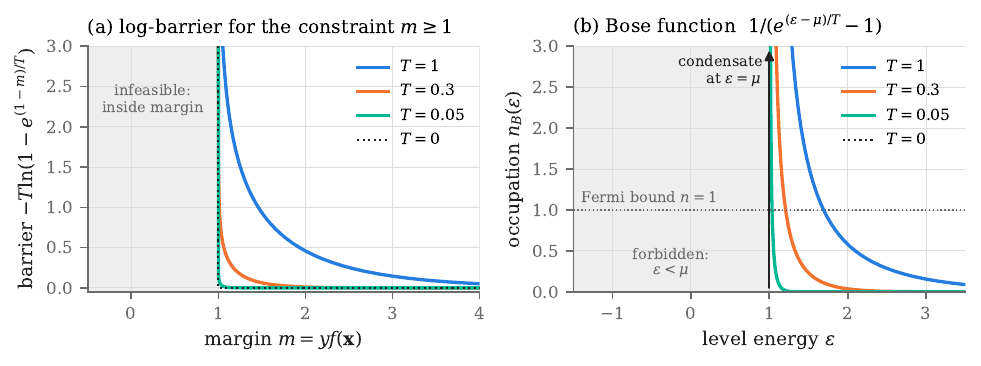}
\caption{The bosonic counterpart of Figure~\ref{fig:s2}. (\textbf{a}) The barrier $-T\ln(1-e^{(1-m)/T})$ as a function of the margin $m=yf(\vx)$: it is infinite inside the margin (shaded) and tends to the hard-margin constraint (dotted) as $T\to0$. (\textbf{b}) The Bose--Einstein occupation of a level of energy $\varepsilon$ at chemical potential $\mu=1$. Levels below $\mu$ are forbidden (shaded), the occupation is not bounded by one, and as $T\to0$ every level above $\mu$ empties while particles can accumulate without limit at $\varepsilon=\mu$ (arrow): Bose--Einstein condensation.\label{fig:s2b}}
\end{figure}

A fermionic site holds at most one particle; a bosonic site may hold any number $k=0,1,2,\dots$. Its grand partition function is a geometric series,
\begin{equation}
\mathcal{Z}_{\mathrm B}=\sum_{k=0}^{\infty}e^{-k(\varepsilon-\mu)/T}=\frac{1}{1-e^{-(\varepsilon-\mu)/T}},\qquad \varepsilon>\mu,\label{eq:boseZ}
\end{equation}
which converges only if the level lies above the chemical potential, and the mean occupation is
\begin{equation}
\nB(\varepsilon)=\frac{1}{e^{(\varepsilon-\mu)/T}-1}.\label{eq:bose}
\end{equation}
The only change from~\eqref{eq:fermi} is a sign, but it changes the behavior in three ways, all visible in Figure~\ref{fig:s2b}b. First, the occupation is unbounded: it exceeds one when $\varepsilon-\mu<T\ln2$ and diverges as $\varepsilon\to\mu^+$. Second, levels below the chemical potential are forbidden; this is the Bose condition $\mu<\varepsilon$. Third, at zero temperature every level strictly above $\mu$ is empty, so a nonzero number of particles can only be held by a level at exactly $\mu$, which may then be occupied by an arbitrary amount. This macroscopic occupation of the lowest level is Bose--Einstein condensation.

The machine-learning counterpart of~\eqref{eq:bose} cannot be a probability, since a bosonic occupation may exceed one. It is a constraint. Anticipating Section~\ref{sec:grand}, assign to a training point the level $\varepsilon=m=yf(\vx)$, its margin, and set $\mu=1$. Then $T\ln\mathcal{Z}_{\mathrm B}=-T\ln\big(1-e^{(1-m)/T}\big)$ is a smooth barrier for the hard-margin constraint $m\ge1$ (Figure~\ref{fig:s2b}a). It is finite only if the point lies strictly outside the margin; it behaves as the logarithmic barrier $-T\ln[(m-1)/T]$ near the margin, and as $T\to0$ it tends to the constraint itself: zero for $m>1$ and $+\infty$ for $m\le1$. Its derivative with respect to $m$ is $-\nB$, so the bosonic occupation is the force with which the barrier pushes the point away from the margin. For a fermionic site the same construction gives the softplus $T\ln(1+e^{(1-m)/T})$, which tends to the hinge loss (Section~\ref{sec:grand}); in both cases the loss of a point is $T$ times the logarithm of its single-site grand partition function.

In this dictionary, the forbidden region $\varepsilon<\mu$ is the set of margin violations, which the hard-margin SVM does not allow, and the condensate is the set of points that end up exactly on the margin, the hard-margin support vectors. Section~\ref{sec:statistics} shows that the bosonic construction reproduces the hard-margin SVM exactly, as an interior-point method, and Section~\ref{sec:limit} shows that its occupations diverge at the separability threshold. The fermionic occupations of the soft-margin SVM are capped at one and cannot do so.

\section{The Soft-Margin SVM as a Fermi Gas}\label{sec:grand}

We now consider the temperature-smoothed SVM. We first write a single primal problem that covers the Fermi and Bose statistics of Section~\ref{sec:sites}, as well as classical (Maxwell--Boltzmann) statistics, and then develop the fermionic case, which is the soft-margin SVM, in this section and the next. The bosonic case, the hard margin, follows in Section~\ref{sec:bose}.

\subsection{One primal problem for all statistics}\label{sec:primal}

Assign to training point $i$ the level $\varepsilon_i=m_i=y_i(\vw\cdot\vx_i+b)$, its margin, and fix the chemical potential at $\mu=1$. For any single-site statistics $X$, let the loss of a point be $T$ times the logarithm of its single-site grand partition function from Section~\ref{sec:sites}, and add the usual regularizer:
\begin{equation}
\ell^X_T(m)=T\ln\mathcal{Z}_X(\varepsilon=m,\mu=1),\qquad P^X_T(\vw,b)=\tfrac12\|\vw\|^2+C\sum_{i=1}^n\ell^X_T(m_i).\label{eq:primalX}
\end{equation}
The primal problem has the same form for all three statistics; only the single-site factor changes. For fermions, $\mathcal{Z}_{\mathrm F}=1+e^{(1-m)/T}$ gives the softplus, which tends to the hinge loss; for bosons,~\eqref{eq:boseZ} gives the barrier $-T\ln(1-e^{(1-m)/T})$, which tends to the hard-margin constraint; and for classical particles, whose single-site grand partition function is $\mathcal{Z}_{\mathrm{MB}}=\sum_kz^k/k!=\exp(z)$ with fugacity factor $z=e^{(1-m)/T}$, it gives the exponential loss $T\,e^{(1-m)/T}$. All three losses are convex, so~\eqref{eq:primalX} is always a convex problem. They differ in three respects: in their domain (the bosonic loss is finite only if every point lies strictly outside the margin, so $P^{\mathrm B}_T$ is finite somewhere if and only if the data are linearly separable, whereas the fermionic and classical primals are finite everywhere); in their zero-temperature limit (hinge loss versus hard constraint); and in the role of $C$, which is a genuine trade-off parameter for fermions but drops out of the bosonic problem as $T\to0$, as it should for the hard margin. We develop the fermionic case in detail in Sections~\ref{sec:grand} and~\ref{sec:spins} and write $\ell_T$ and $P_T$ without superscript for it; the bosonic and classical cases are treated in Section~\ref{sec:bose}.

\subsection{The temperature-smoothed SVM and its dual}\label{sec:smooth}

For $T>0$ the smoothed hinge loss and the corresponding primal problem are
\begin{equation}
\ell_T(m)=T\ln\!\big(1+e^{(1-m)/T}\big),\qquad P_T(\vw,b)=\tfrac12\|\vw\|^2+C\sum_{i=1}^n\ell_T\big(y_i(\vw\cdot\vx_i+b)\big).\label{eq:primalT}
\end{equation}
As $T\to0$, $\ell_T(m)\to\max(0,1-m)$, the hinge loss, and $P_0$ is the soft-margin SVM~\cite{CortesVapnik1995,Vapnik1998}. At $T=1$, $\ell_1$ is the logistic loss with its argument shifted by the unit margin. Write $V(T)=\min_{\vw,b}P_T(\vw,b)$ for the optimal value. Physically, $\ell_T$ is minus the grand potential of one fermionic level with energy $\varepsilon=m$ and chemical potential $\mu=1$:
\begin{equation}
\ell_T(m)=-\Omega_1(m),\qquad \Omega_1(\varepsilon)=-T\ln\!\big(1+e^{(\mu-\varepsilon)/T}\big),\qquad -\frac{\partial\Omega_1}{\partial\mu}=\nF(\varepsilon).\label{eq:onelevel}
\end{equation}

The key identity is the variational (Gibbs) form of the one-level free energy: for $a\in\R$,
\begin{equation}
T\ln\!\big(1+e^{a/T}\big)=\max_{n\in[0,1]}\big[\,n\,a+T\,S(n)\,\big],\qquad S(n)=-n\ln n-(1-n)\ln(1-n),\label{eq:gibbs}
\end{equation}
with the maximum attained at $n=1/(1+e^{-a/T})$. This is the Fermi function, and $S$ is the entropy of a level occupied with probability $n$.

\begin{Theorem}[SVM dual as a grand potential]\label{thm:grand}
For $T>0$, $V(T)=\max_{\bm\alpha\in\mathcal{F}}D_T(\bm\alpha)$, where $\mathcal{F}=\{\bm\alpha:0\le\alpha_i\le C,\ \sum_i\alpha_iy_i=0\}$ and
\begin{equation}
D_T(\bm\alpha)=\sum_i\alpha_i-\frac12\sum_{i,j}\alpha_i\alpha_jy_iy_j\,\vx_i\cdot\vx_j+T\,C\sum_iS(\alpha_i/C)\;=\;-\Omega(\bm\alpha),\label{eq:dualT}
\end{equation}
with $\Omega=U-\mu N-T\Stot$ as in~\eqref{eq:intro}, $K_{ij}=\vx_i\cdot\vx_j$ and $\mu=1$. The maximizer $\bm\alpha(T)$ is unique, the optimal weight vector is the dipole moment $\vw=\sum_iq_i\vx_i$, and the occupations $n_i=\alpha_i/C$ satisfy the self-consistent Fermi--Dirac relation
\begin{equation}
n_i=\frac{1}{e^{(\varepsilon_i-\mu)/T}+1},\qquad \varepsilon_i=y_i\big(\phi_i+b\big),\qquad \phi_i=\sum_jK_{ij}q_j=\vw\cdot\vx_i.\label{eq:scf}
\end{equation}
\end{Theorem}

\begin{proof}
Apply~\eqref{eq:gibbs} to each term of~\eqref{eq:primalT} with $a_i=1-y_i(\vw\cdot\vx_i+b)$:
\[
P_T(\vw,b)=\max_{\bm n\in[0,1]^n}\Big\{\tfrac12\|\vw\|^2+C\sum_i\big[n_i\big(1-y_i(\vw\cdot\vx_i+b)\big)+T\,S(n_i)\big]\Big\}.
\]
The bracket is convex in $(\vw,b)$ and concave in $\bm n$, and $[0,1]^n$ is compact, so Sion's minimax theorem~\cite{Sion1958} allows us to exchange $\min_{\vw,b}$ and $\max_{\bm n}$. Minimizing over $\vw$ gives $\vw=C\sum_in_iy_i\vx_i$; minimizing over $b$ gives $-\infty$ unless $\sum_in_iy_i=0$. Substituting and setting $\alpha_i=Cn_i$ yields~\eqref{eq:dualT}. The entropy term is strictly concave, so the maximizer is unique. Setting the derivative of the Lagrangian $D_T+b\sum_i\alpha_iy_i$ with respect to $\alpha_i$ to zero gives $1-y_i\vw\cdot\vx_i-y_ib+T\ln[(1-n_i)/n_i]=0$, which is~\eqref{eq:scf}. Because $S'(n)\to\pm\infty$ at the endpoints, the maximizer is interior, $0<n_i<1$.
\end{proof}

Equation~\eqref{eq:scf} has the structure of a Hartree self-consistent field: each level sees the potential $\phi_i$ generated by all charges, the occupations determine the charges, and the charges determine the potential. Training is the solution of this self-consistency loop. Note that the dual is an exact reformulation; the mean-field structure is exact here because the interaction $U=\frac12\|\sum_iq_i\vx_i\|^2$ depends on the charges only through the $d$-dimensional order parameter $\vw$.

\subsection{SVM kernels and their physical meaning}\label{sec:kernels}

The data enter the dual~\eqref{eq:dualT} only through the inner products $K_{ij}=\vx_i\cdot\vx_j$. This is the basis of the \emph{kernel method} of SVMs~\cite{Boser1992,ScholkopfSmola2002}: replacing $K_{ij}$ by $k(\vx_i,\vx_j)$, where $k$ is a positive semidefinite kernel function, amounts to running the linear SVM on transformed data $\varphi(\vx)$, with $k(\vx,\vx')=\varphi(\vx)\cdot\varphi(\vx')$, without ever computing $\varphi$. The classifier $f(\vx)=\sum_i\alpha_iy_ik(\vx_i,\vx)+b$ is then linear in the transformed space but nonlinear in the original one. The most common choice is the Gaussian (radial basis function, RBF) kernel $k(\vx,\vx')=\exp(-\|\vx-\vx'\|^2/2\sigma^2)$, whose bandwidth $\sigma$ sets the length scale on which the classifier can bend. The results of Sections~\ref{sec:grand}--\ref{sec:ensembles} use only the dual and hold verbatim for any kernel, with $\vw$ read as a vector in the transformed space. Physically, the kernel is the pair potential between the charges $q_i$. The linear kernel does not decay with distance: every charge interacts with every other through the $d$ components of $\vw$. The RBF kernel is a soft interaction of range $\sigma$, and the distance between two data points becomes the distance between two particles. Section~\ref{sec:cluster} develops the consequences.

\emph{A kernel changes the interaction, not the statistics.} Whether the system is a Fermi or a Bose gas is decided by the constraint on the weights alone: the cap $0\le\alpha_i\le C$ of the soft margin is exclusion and gives Fermi statistics, while the hard margin, with no upper limit, gives Bose statistics (Section~\ref{sec:bose}). The kernel never touches this constraint. It enters $\Omega$ only through the energy $U=\frac12\sum_{ij}q_iq_jK_{ij}$, so that a soft-margin SVM remains a Fermi system and a hard-margin SVM remains a Bose system, whatever the kernel. Choosing a kernel is choosing the gas's force law. The linear kernel is a long-range, unscreened interaction in which every point feels every other. The RBF kernel is a short-range, screened interaction, like a Yukawa potential, whose range is $\sigma$: as $\sigma\to0$ the kernel matrix tends to the identity, the points stop interacting, and the system becomes an ideal gas in which every point is its own level; as $\sigma$ grows the kernel becomes nearly constant over the data, every point interacts with every other and the system behaves as a strongly coupled, mean-field gas. Other kernels encode other geometries; the kernel of a binary tree, for example, couples points through the ancestors they share (Section~\ref{sec:treekernel}).

\emph{A kernel decides which gas exists, and how close it is to condensation.} Although the statistics are fixed, a kernel acts on the system in two ways. First, it decides whether the Bose system exists at all. The hard-margin SVM exists only if the data are separable in the transformed space, and a kernel can make inseparable data separable: when the kernel matrix is positive definite, as it is for the RBF kernel on distinct points, any labeling is separable. Second, it sets how close the Bose system is to condensation, since the total occupation is $N=\|\vw\|^2=4/(\text{width})^2$ with the width measured in the transformed space. The data of Example~\ref{ex:soft} show both effects. They are not linearly separable, so with the linear kernel only the Fermi system exists. With the RBF kernel, the hard-margin SVM exists for every $\sigma$. For $\sigma=0.1$, the points barely interact; all $14$ of them are support vectors and $N=14$: an ideal gas. As $\sigma$ grows, the interaction lengthens, and the classifier approaches the linear one, which cannot separate the data, and the total occupation rises, $N=22$ at $\sigma=0.5$, $165$ at $\sigma=1$ and $5192$ at $\sigma=2$, carried by fewer and fewer support vectors ($8$ and $5$ of the $14$ points at $\sigma=1$ and $2$): the approach to condensation. A kernel is therefore a change of medium. The particles and their statistics stay the same; the force between them, and the effective space in which they live, change. The two representations of the Iris data in Section~\ref{sec:iris}, the petal and the sepal plane, show the same effect without a kernel: the same flowers form a dilute Bose gas in one and a gas close to condensation in the other.

\begin{figure}[tp]
\centering
\includegraphics[width=\linewidth]{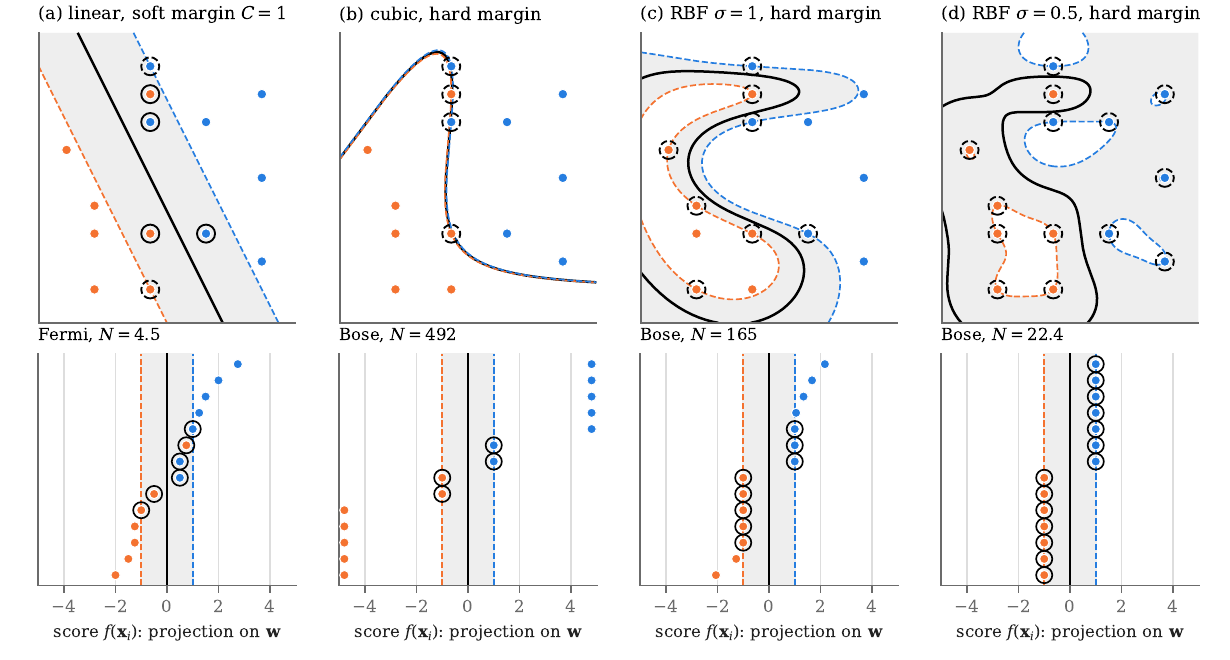}
\caption{The data of Example~\ref{ex:soft} with four kernels. Top row: the decision boundary $f(\vx)=0$ (solid) and the margin $f(\vx)=\pm1$ (dashed) in the original plane, with the band between them shaded; solid circles mark filled levels ($\alpha_i=C$), dashed circles mark support vectors with $0<\alpha_i<C$ or, for the hard margin, $\alpha_i>0$. Bottom row: the same points projected on the direction of $\vw$ in the transformed space, that is, placed at their score $f(\vx_i)$ (scores beyond $\pm5$ are drawn at the edge). (\textbf{a}) Linear kernel: the data are not separable, so only the soft margin exists. Four points lie inside the band with $\alpha_i=C$: a Fermi system, $N=4.5$. (\textbf{b}) Cubic kernel: the data become separable, and the hard-margin SVM exists, but the band is extremely narrow in the original plane, and $N=492$ is carried by four support vectors: a Bose gas close to condensation. (\textbf{c}) RBF kernel, $\sigma=1$: $N=165$ on eight support vectors. (\textbf{d}) RBF kernel, $\sigma=0.5$: the interaction is short-ranged, every point is a support vector and $N=22$, a dilute Bose gas. In all three Bose cases the band of the projection is empty: no level lies below the chemical potential.\label{fig:kernels}}
\end{figure}

Figure~\ref{fig:kernels} follows the data of Example~\ref{ex:soft} through a sequence of kernels. With the linear kernel, and also with the quadratic kernel $(\vx\cdot\vx'+1)^2$, no separating surface exists, and only the Fermi system is available: four points lie inside the band and carry the full weight $\alpha_i=C$. The cubic kernel $(\vx\cdot\vx'+1)^3$ separates the data, but only just: the hard-margin SVM exists with $N=492$, a Bose gas close to condensation, its band so thin that it can hardly be seen. The RBF kernel separates the data more cleanly: $N=165$ for $\sigma=1$ and $N=22$ for $\sigma=0.5$. As $\sigma$ decreases, the weight spreads over more support vectors, from $4$ with the cubic kernel to all $14$ points at $\sigma=0.5$. Changing the kernel thus moves the same data from a Fermi system, through a Bose system on the verge of condensation, to a dilute Bose gas.

Table~\ref{tab:levels} lists the correspondences established so far.
\begin{table}[htbp]
\renewcommand{\arraystretch}{1.35}
\caption{Levels and the grand potential (Theorem~\ref{thm:grand}).\label{tab:levels}}
\begin{tabular}{p{0.46\linewidth}p{0.46\linewidth}}
\toprule
\textbf{Classifier} & \textbf{Physical system}\\
\midrule
training point $i$ & single-particle level (site)\\
functional margin $y_if(\vx_i)$ & level energy $\varepsilon_i$\\
margin target $1$ & chemical potential $\mu$\\
dual variable $\alpha_i/C$ & occupation number $n_i$\\
smoothing parameter $T$ & temperature\\
dual objective $-D_T$ & grand potential $\Omega=U-\mu N-TS$\\
training & Hartree self-consistent field\\
\bottomrule
\end{tabular}
\end{table}

\begin{figure}[htbp]
\centering
\includegraphics[width=\linewidth]{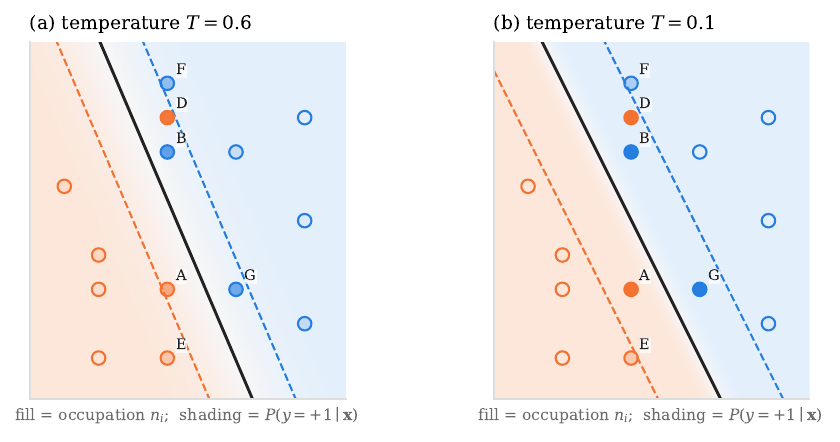}
\caption{The data of Example~\ref{ex:soft} (Figure~\ref{fig:ex2}) at finite temperature, from the exact solution of~\eqref{eq:primalT}. Background shading is the predicted probability of label $+1$; the fill of each point is its occupation $n_i=\alpha_i/C$, given by the self-consistent Fermi--Dirac relation~\eqref{eq:scf}. (\textbf{a}) At $T=0.6$ occupations are smeared over many points, and the probability changes gradually across a wide band: the classifier is uncertain far from the boundary. (\textbf{b}) At $T=0.1$, they concentrate on the few points near the margin, and the transition sharpens; as $T\to0$, the picture becomes the SVM of Figure~\ref{fig:ex2}. Temperature thus measures how many training points contribute to fixing the boundary.\label{fig:s3}}
\end{figure}

\subsection{Maximum-entropy reading}\label{sec:maxent}

Theorem~\ref{thm:grand} is an instance of Jaynes' maximum-entropy principle~\cite{Jaynes1957}, and this gives the temperature a precise inferential meaning. The identity~\eqref{eq:gibbs} is already a one-site maximum-entropy statement: among all occupation probabilities, the Fermi function maximizes entropy at a given expected cost. For each $T>0$, the smoothed solution $\bm\alpha(T)$ maximizes the total entropy $\Stot$ among all feasible allocations of support that have the same grand energy $E=U-\mu N$: if some $\bm\alpha'\in\mathcal{F}$ had $E(\bm\alpha')=E(\bm\alpha(T))$ and larger entropy, it would give a larger value of $D_T=-E+T\Stot$. The temperature is the Lagrange multiplier that trades energy against entropy, exactly as in the derivation of the Gibbs distribution. In the language of classification, $\bm\alpha(T)$ is the least committal way of distributing support among the training points that is consistent with a prescribed fit. The same principle was used in the early statistical-mechanical analyses of telephone and computer systems~\cite{Benes1963,Bard1980}, from which the ensemble methods of Section~\ref{sec:ensembles} grew.

\subsection{Zero temperature: KKT conditions as a Fermi sea}\label{sec:fermisea}

As $T\to0$, $D_T\to D_0$, the standard soft-margin dual~\cite{CortesVapnik1995,Burges1998,ScholkopfSmola2002}, and~\eqref{eq:scf} becomes the step distribution. The KKT conditions of the soft-margin SVM are exactly the zero-temperature Fermi--Dirac distribution with Fermi level $\mu=1$:
\begin{equation}
n_i=\begin{cases}0 & \varepsilon_i>1\quad(\text{empty: non-support vectors}),\\[2pt] 1 & \varepsilon_i<1\quad(\text{filled: bound support vectors}),\\[2pt] \in[0,1] & \varepsilon_i=1\quad(\text{Fermi surface: free support vectors}).\end{cases}\label{eq:kkt}
\end{equation}
Bound support vectors are filled states below the Fermi level, free support vectors are partially occupied states pinned at the Fermi level, and non-support vectors are empty states. The box constraint $\alpha_i\le C$, which distinguishes the soft margin from the hard margin, is the exclusion principle: a site cannot hold more than its capacity $C$. Table~\ref{tab:fermisea} lists these correspondences.

\begin{table}[htbp]
\renewcommand{\arraystretch}{1.35}
\caption{Zero temperature: support vectors and the Fermi sea.\label{tab:fermisea}}
\begin{tabular}{p{0.46\linewidth}p{0.46\linewidth}}
\toprule
\textbf{Classifier} & \textbf{Physical system}\\
\midrule
capacity $C$ of each dual variable & capacity of a site\\
box constraint $0\le\alpha_i\le C$ & Pauli exclusion\\
bound support vectors ($\alpha_i=C$) & filled levels below the Fermi level\\
free support vectors ($0<\alpha_i<C$) & partially filled levels at the Fermi level\\
non-support vectors ($\alpha_i=0$) & empty levels above the Fermi level\\
\bottomrule
\end{tabular}
\end{table}

\begin{figure}[htbp]
\centering
\includegraphics[width=\linewidth]{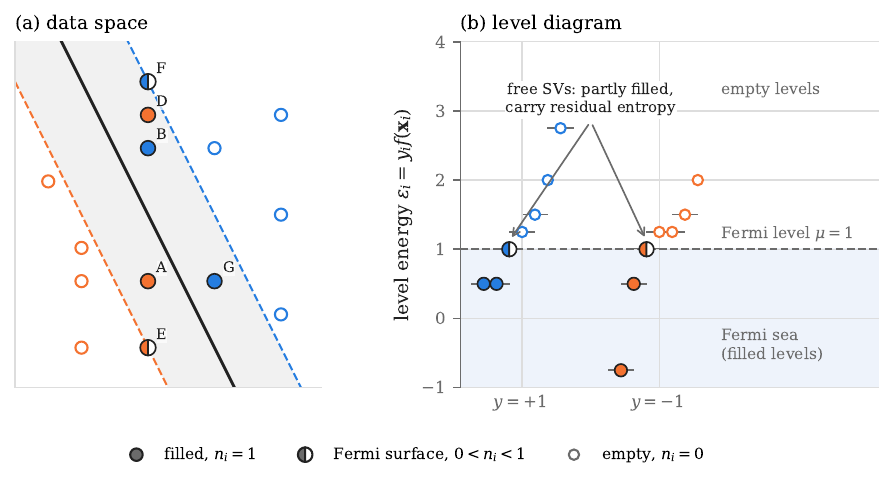}
\caption{The soft-margin SVM of Example~\ref{ex:soft} at $T=0$ as a Fermi sea. (\textbf{a}) Points coded by occupation: filled ($A$, $B$, $D$, $G$, with $\alpha_i=C$), half-filled markers ($E$ and $F$, on the margin, with $\alpha_i=\frac14$) and empty (all other points). (\textbf{b}) The same points as a level diagram, with energy $\varepsilon_i=y_if(\vx_i)$ on the vertical axis. Levels below the Fermi level $\mu=1$ are filled, levels above are empty, and the free support vectors sit exactly at the Fermi level with fractional occupation; they carry the residual entropy of Section~\ref{sec:lowT}.\label{fig:s4}}
\end{figure}

\subsection{The bias as a magnetic field: Pauli paramagnetism}\label{sec:pauli}

The ideal Fermi gas responds to a magnetic field in a characteristic way, and the soft-margin SVM has an exact counterpart of that response. In the level energies $\varepsilon_i=y_i(\vw\cdot\vx_i+b)$, a change $\delta b$ of the bias shifts every level of class $+1$ up by $\delta b$ and every level of class $-1$ down by $\delta b$. This is the Zeeman splitting of a spin-$\frac12$ gas, with the label $y_i$ in the role of the spin and the bias in the role of the magnetic field. The corresponding magnetization is $M=\sum_i\alpha_iy_i$, the charge imbalance between the classes, and the neutrality condition $\sum_i\alpha_iy_i=0$ says that the bias is the field at which the magnetization vanishes. At fixed $\vw$ and temperature $T>0$, the occupations $\alpha_i=C\nF(\varepsilon_i)$ give the susceptibility
\begin{equation}
\chi=\frac{\partial M}{\partial b}\bigg|_{\vw}=-\frac{C}{T}\sum_i n_i(1-n_i),\qquad n_i=\alpha_i/C,\label{eq:pauli}
\end{equation}
whose magnitude is also the curvature $\partial^2P_T/\partial b^2$ of the smoothed objective. Filled and empty levels have $n_i(1-n_i)=0$ and do not respond; only the levels at the Fermi surface do. This is the content of Pauli paramagnetism~\cite[Section~8.2]{Pathria1996}: in a degenerate Fermi gas most spins cannot flip, because the states they would flip into are occupied, and only the particles within about $T$ of the Fermi level contribute.

The machine-learning counterpart is a familiar rule: at zero temperature the bias of an SVM is computed from the free support vectors alone, which satisfy $y_i(\vw\cdot\vx_i+b)=1$ exactly~\cite{ScholkopfSmola2002}. In Example~\ref{ex:soft} it is fixed by $E$ and $F$, each with $n=\frac14$, and~\eqref{eq:pauli} predicts $|\chi|\approx2\cdot\frac14\cdot\frac34\,C/T=0.375/T$ at low temperature. The exact solution of the smoothed problem gives $T|\chi|=0.3801$, $0.3764$ and $0.3751$ at $T=0.03$, $0.01$ and $0.001$. When the solution has no free support vectors, no level sits at the Fermi level, the susceptibility vanishes, and the field is undetermined: the Fermi level lies in a gap in the spectrum. This is the known non-uniqueness of the SVM bias, which is then fixed only to an interval.

Two differences from the textbook case should be noted. In a continuum, the number of levels within $T$ of the Fermi level grows like $T$, and the Pauli susceptibility is independent of temperature; here the free support vectors are pinned exactly at $\mu$, and their contribution grows like $1/T$, a Curie-like law that makes the bias ill-conditioned as $T\to0$. And the companion effect of Pauli paramagnetism, Landau diamagnetism, has no counterpart: it comes from the quantization of orbital motion in the field, and the levels of the SVM are set by the data rather than by a kinetic energy. Table~\ref{tab:pauli} summarizes the analogy.

\begin{table}[htbp]
\renewcommand{\arraystretch}{1.35}
\caption{The bias as a magnetic field.\label{tab:pauli}}
\begin{tabular}{p{0.46\linewidth}p{0.46\linewidth}}
\toprule
\textbf{Classifier} & \textbf{Physical system}\\
\midrule
label $y_i=\pm1$ & spin $\pm\frac12$\\
bias $b$ & magnetic field (Zeeman shift $\pm\delta b$)\\
class imbalance $\sum_i\alpha_iy_i$ & magnetization\\
neutrality $\sum_i\alpha_iy_i=0$ & zero magnetization; fixes the field\\
bias computed from free support vectors & Pauli paramagnetism: only the Fermi surface responds\\
no free support vectors, $b$ not unique & Fermi level in a gap, zero susceptibility\\
\bottomrule
\end{tabular}
\end{table}

\section{Partition Functions, Spins and Logistic Regression}\label{sec:spins}

The soft-margin SVM of Section~\ref{sec:grand} can be viewed from three further angles: through its partition functions, through the Ising spins carried by its labels and occupations, and through logistic regression, which turns out to be the same system at a finite temperature.

\subsection{Partition functions: sites and weights}\label{sec:partition}

Two partition functions appear, one inside the other, and they answer the question of how the loss relates to energy differently. For the training points the loss is the \emph{logarithm} of a partition function; for the weights the loss \emph{is} the energy.

\emph{The sites: a grand partition function.} Fix $(\vw,b)$ and write $x_i=e^{-\varepsilon_i/T}$ and $z=e^{\mu/T}$. The canonical partition function of the sites with exactly $N$ filled levels is the elementary symmetric polynomial
\begin{equation}
Z_N(\vw)=\sum_{|\mathcal{S}|=N}\ \prod_{i\in\mathcal{S}}x_i,\label{eq:ZN}
\end{equation}
a sum over all sets $\mathcal{S}$ of $N$ training points, and the grand partition function is its generating function in the fugacity,
\begin{equation}
\Xi(\vw;z)=\sum_{N=0}^{n}z^NZ_N(\vw)=\prod_{i=1}^n\big(1+z\,x_i\big)=\prod_{i=1}^n\big(1+e^{(\mu-\varepsilon_i)/T}\big).\label{eq:Xi}
\end{equation}
Each set $\mathcal{S}$ is a candidate set of filled points, and its weight is large when it consists of points with small margins. Thus $Z_N$ enumerates candidate support sets of size $N$, and $\Xi$ enumerates support sets of every size, with the fugacity, set by the margin target, pricing each additional point. With $\mu=1$ the data term of~\eqref{eq:primalT} is exactly
\begin{equation}
C\sum_i\ell_T(m_i)=C\,T\ln\Xi(\vw)=-C\,\Omega_{\mathrm{sites}}(\vw),\label{eq:lossXi}
\end{equation}
so the loss is a free energy, not an energy. As $T\to0$, $T\ln(e^0+e^{(\mu-\varepsilon)/T})\to\max(0,\mu-\varepsilon)$: the hinge loss is minus the ground-state energy of one site, the lower of the energies $0$ (empty) and $\varepsilon-\mu$ (filled). The usual identities of the grand ensemble give the quantities used elsewhere in the paper: the mean particle number $z\,\partial\ln\Xi/\partial z=\sum_i\nF(\varepsilon_i)=\sum_i\alpha_i/C$ is the total support, and the particle-number variance $\sum_i\nF(1-\nF)$ supplies the weights of the logistic Hessian (Proposition~\ref{prop:irls}). In this notation, the primal problem is $\min_{\vw,b}\big[\frac12\|\vw\|^2-C\,\Omega_{\mathrm{sites}}(\vw)\big]$, a saddle point rather than a joint minimum: the occupations equilibrate, and the weights act as an external field that lifts levels out of the Fermi sea at a cost $\frac12\|\vw\|^2$. Fixing $N$ instead of $z$ gives the canonical description, which Section~\ref{sec:ensembles} identifies with the $\nu$-SVM. The generating function~\eqref{eq:Xi} is the object $G(t)$ of ensemble averaging~\cite{Pinsky1986,WangPinsky1989}; in the interconnection-network model~\cite{PinskyYemini1984} the sum runs only over independent sets of an interference graph, and with site-independent weights.

\emph{The weights: the loss is the energy.} Now treat $(\vw,b)$ as the thermal degrees of freedom, at a second, learning inverse temperature $\beta$, with a flat prior on $b$:
\begin{equation}
\mathcal{Z}(\beta,T)=\int d\vw\,db\ e^{-\beta P_T(\vw,b)},\qquad \min_{\vw,b}P_T=-\lim_{\beta\to\infty}\frac1\beta\ln\mathcal{Z}(\beta,T).\label{eq:Zweights}
\end{equation}
Here the objective is exactly the energy of a weight configuration, and the training minimum is the ground-state energy, recovered through the logarithm in the limit $\beta\to\infty$. Substituting~\eqref{eq:lossXi},
\begin{equation}
\mathcal{Z}(\beta,T)=\int d\vw\,db\ e^{-\beta\|\vw\|^2/2}\prod_i\big(1+e^{(1-m_i)/T}\big)^{-\beta CT}.\label{eq:Zboth}
\end{equation}
For $\beta=1/(CT)$, each site factor becomes the logistic likelihood $\sigma\big((m_i-1)/T\big)$ and the first factor a Gaussian prior with variance $CT$, so $\mathcal{Z}$ is exactly the Bayesian evidence of logistic regression. As $T\to0$ at fixed $\beta$, it becomes an evidence for the SVM itself, in the spirit of Sollich's probabilistic interpretation of SVMs~\cite{Sollich2002}. A single partition function therefore connects the probabilistic classifier (finite $\beta$ and $T$), the Fermi picture of the sites (the inner level), and the SVM, which is the double zero-temperature limit $\beta\to\infty$, $T\to0$. Throughout the paper, ``temperature'' means $T$; the learning temperature $1/\beta$ enters only here and in Sections~\ref{sec:lowT} and~\ref{sec:outlook}.

Table~\ref{tab:partition} summarizes the two partition functions.
\begin{table}[htbp]
\renewcommand{\arraystretch}{1.35}
\caption{Partition functions: the training points and the weights (Section~\ref{sec:partition}).\label{tab:partition}}
\begin{tabular}{p{0.46\linewidth}p{0.46\linewidth}}
\toprule
\textbf{Classifier} & \textbf{Physical system}\\
\midrule
candidate support sets of size $N$ & canonical partition function $Z_N$\\
sum over support sets of all sizes & grand partition function $\Xi$ of the sites\\
$e^{\mu/T}$, set by the margin target & fugacity $z$\\
data loss $C\sum_i\ell_T(m_i)$ & $C\,T\ln\Xi=-C\,\Omega_{\mathrm{sites}}$ (a free energy)\\
hinge loss $\max(0,1-m_i)$ & minus the ground-state energy of one site\\
total support $\sum_i\alpha_i/C$ & mean particle number $z\,\partial\ln\Xi/\partial z$\\
logistic Hessian weights $n_i(1-n_i)$ & particle-number fluctuations\\
objective $P_T(\vw,b)$ & energy of a weight configuration\\
Bayesian evidence $\mathcal{Z}(\beta,T)$ & partition function of the weights\\
SVM training & double zero-temperature limit $\beta\to\infty$, $T\to0$\\
\bottomrule
\end{tabular}
\end{table}

\subsection{Labels, spins and the Ising model}\label{sec:ising}

Because the labels take values $\pm1$, a reader might ask whether they correspond to Ising spins. They are at prediction time, but not during training, and the variables that do map onto Ising spins are the occupations.

\emph{Labels at prediction time.} With $s=y\in\{\pm1\}$, logistic regression is an Ising spin in the local field $h=f(\vx)/2$: $P(y\mid\vx)=e^{yf/2}/[2\cosh(f/2)]$ and $\langle y\rangle=\tanh(f/2)$. The classifier reports the sign of the magnetization. Given $\vw$, these spins are independent: a paramagnet in a field that varies from point to point (Section~\ref{sec:fermisite}).

\emph{Labels during training.} The labels are fixed data, quenched variables in the language of disordered systems. In the present construction, they set only the species, that is, the sign of each charge. The thermal variables are the occupations $n_i$, which live on the training points. This distinguishes the construction from the statistical mechanics of the perceptron~\cite{Gardner1988,EngelVandenBroeck2001}, where the spins are the weights and the patterns and labels act as quenched disorder: here the thermal variables sit on the dual side.

\emph{Occupations as Ising spins.} The lattice-gas mapping $\sigma_i=2n_i-1\in[-1,1]$ turns the fermionic entropy into the mean-field entropy of an Ising spin with magnetization $\sigma_i$, $S(n_i)=-\frac{1+\sigma_i}{2}\ln\frac{1+\sigma_i}{2}-\frac{1-\sigma_i}{2}\ln\frac{1-\sigma_i}{2}$. Substituting $q_i=Cy_i(1+\sigma_i)/2$ into $U-\mu N$ gives, up to a constant, the Ising energy $-\frac12\sum_{ij}J_{ij}\sigma_i\sigma_j-\sum_ih_i\sigma_i$ evaluated at the mean spins, with
\begin{equation}
J_{ij}=-\frac{C^2}{4}\,y_iy_jK_{ij}=-\frac{C^2}{4}\sum_{k=1}^{d}\xi_i^k\xi_j^k,\qquad \xi_i^k=y_ix_{ik},\qquad h_i=\frac{C\mu}{2}-\frac{C^2}{4}\,y_i\sum_jy_jK_{ij},\label{eq:ising}
\end{equation}
and neutrality becomes the constraint $\sum_iy_i\sigma_i=-\sum_iy_i$. The smoothed SVM dual~\eqref{eq:dualT} is therefore exactly the naive mean-field free energy, at temperature $CT$, of an Ising model with couplings of Hopfield form~\cite{Hopfield1982}, one ``pattern'' $\xi^k$ per feature coordinate. Two features of these couplings matter. First, their sign is opposite to that of the Hopfield associative memory: the Hopfield couplings are ferromagnetic in the pattern overlaps and produce many metastable states, whereas here $-U$ is concave because $K$ is positive semidefinite, so the mean-field functional has a unique maximum. The convexity of SVM training is the absence of the glassy landscape of the Hopfield model. Second, the couplings have rank $d$, which is why a single order parameter $\vw$ captures the interaction completely, and the self-consistent field of Theorem~\ref{thm:grand} is exact for the optimization problem.

This is an identity for the mean-field functional. We do not claim that the partition function of the Ising model with couplings~\eqref{eq:ising} equals the weight-space partition function~\eqref{eq:Zboth}: because the couplings are repulsive, the Hubbard--Stratonovich transformation~\cite{Hubbard1959} that would relate the two introduces an imaginary field, and the two objects are not simply equal. Table~\ref{tab:ising} summarizes the correspondence.

\begin{table}[htbp]
\renewcommand{\arraystretch}{1.35}
\caption{Labels, spins and the Ising model (Section~\ref{sec:ising}).\label{tab:ising}}
\begin{tabular}{p{0.46\linewidth}p{0.46\linewidth}}
\toprule
\textbf{Classifier} & \textbf{Physical system}\\
\midrule
label $y$ at prediction time & Ising spin in the local field $f(\vx)/2$\\
labels during training & quenched variables (species, sign of the charge)\\
occupation $2n_i-1$ & Ising spin $\sigma_i$ (lattice-gas mapping)\\
smoothed SVM dual & naive mean-field free energy with repulsive Hopfield-type couplings $J_{ij}\propto-y_iy_jK_{ij}$\\
convexity of SVM training & absence of the glassy landscape of the Hopfield model\\
\bottomrule
\end{tabular}
\end{table}

\subsection{Logistic regression as the finite-temperature state}\label{sec:logreg}

Logistic regression, the more widely used of the two classifiers, belongs to the same system. Replacing the margin target $1$ in~\eqref{eq:primalT} by a general chemical potential $\mu$, the regularized logistic loss is
\begin{equation}
\ln\!\big(1+e^{-m}\big)=T\ln\!\big(1+e^{(\mu-m)/T}\big)\Big|_{T=1,\ \mu=0},\label{eq:logreg}
\end{equation}
so $L_2$-regularized logistic regression~\cite{Hastie2009} with inverse regularization $C$ is the system of Theorem~\ref{thm:grand} at temperature $T=1$ with the Fermi level at the decision boundary, $\mu=0$, while the SVM is the same system at $T\to0$ with the Fermi level at the margin, $\mu=1$. The proof of Theorem~\ref{thm:grand} carries over with $\mu$ in place of $1$. At $\mu=0$ the linear term of the dual vanishes and~\eqref{eq:dualT} reduces to the dual of kernel logistic regression derived by Jaakkola and Haussler~\cite{JaakkolaHaussler1999}, whose binary-entropy terms are here identified as the entropy of fermionic occupations. Three familiar contrasts between the classifiers then become statements about temperature.

\emph{Sparsity is a zero-temperature phenomenon.} At any $T>0$ the maximizer of Theorem~\ref{thm:grand} is interior, $0<\alpha_i<C$: every level is partially occupied and every training point carries some support. Empty levels, and with them the sparsity of the SVM, appear only at $T=0$.

\emph{Calibration is a finite-temperature property.} At $T>0$ the occupation of a level is a probability, and logistic regression outputs calibrated class probabilities. The ground state yields only a step function, which is why SVM scores must be calibrated after training, for example by fitting a sigmoid~\cite{Platt1999}, that is, by reintroducing a temperature.

\emph{Unregularized logistic regression cools itself.} On separable data and without regularization, the logistic likelihood improves without bound as $\|\vw\|\to\infty$. In the geometric reading of Section~\ref{sec:fermisite} the effective temperature $T/\|\vw\|$ then tends to zero, and the system relaxes towards the zero-temperature state; correspondingly, the direction of $\vw$ converges to the maximum-margin separator~\cite{Rosset2004,Soudry2018}.

\begin{figure}[htbp]
\centering
\includegraphics[width=\linewidth]{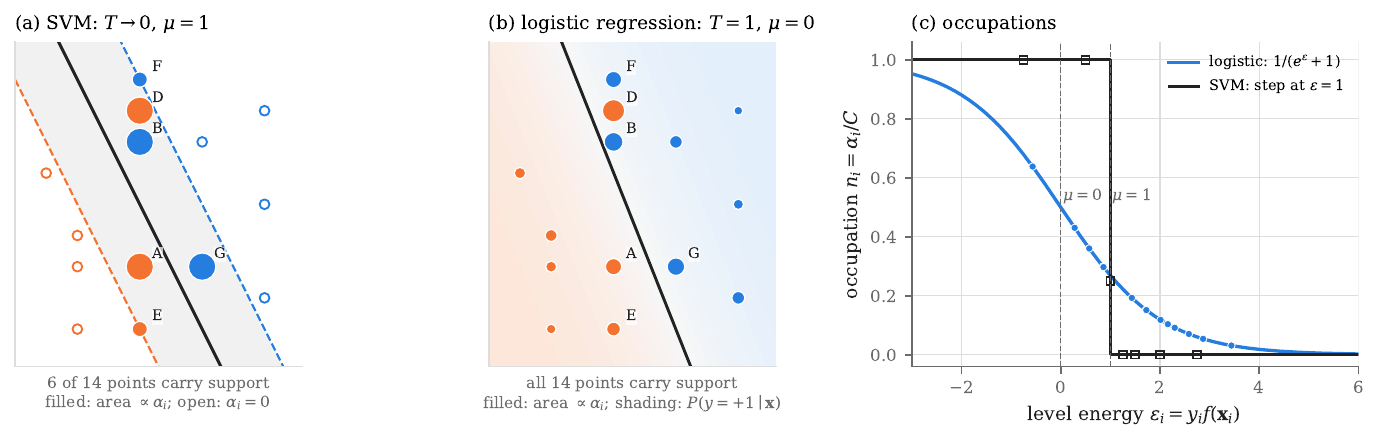}
\caption{The SVM and logistic regression as two states of one system, on the data of Example~\ref{ex:soft} with $C=1$. Filled markers carry support, with area proportional to $\alpha_i$; open markers carry none. (\textbf{a}) The SVM, the ground state with the Fermi level at the margin: only the $6$ support vectors $A$, $B$, $D$, $E$, $F$, $G$ of the $14$ points carry support. (\textbf{b}) Logistic regression, the same system at $T=1$ with the Fermi level at the decision boundary: every point carries support, with occupations between $0.03$ and $0.64$, and the shading shows the calibrated probability of label $+1$. (\textbf{c}) Occupations against level energy: a step at $\varepsilon=1$ for the SVM (squares) and the Fermi function $1/(e^{\varepsilon}+1)$ for logistic regression (circles).\label{fig:s7}}
\end{figure}

Most results of this paper apply to logistic regression directly: the grand-potential form and self-consistent field, the Ising mean-field representation (Section~\ref{sec:ising}), the partition functions and the Bayesian evidence (Section~\ref{sec:partition}), the identification of fitting with computing a fugacity (Section~\ref{sec:ensembles}) and the effective temperature~\eqref{eq:teff}. The residual-entropy law, the Fermi sea, and the condensation picture pertain to the zero-temperature limit and are specific to the SVM. Figure~\ref{fig:s7} shows the contrast on the data of Example~\ref{ex:soft}, and Table~\ref{tab:logreg} summarizes it.

\begin{table}[htbp]
\renewcommand{\arraystretch}{1.35}
\caption{Logistic regression and the SVM as two states of one system (Section~\ref{sec:logreg}).\label{tab:logreg}}
\begin{tabular}{p{0.46\linewidth}p{0.46\linewidth}}
\toprule
\textbf{Classifier} & \textbf{Physical system}\\
\midrule
regularized logistic regression & the system at $T=1$, Fermi level at the decision boundary ($\mu=0$)\\
soft-margin SVM & ground state ($T\to0$), Fermi level at the margin ($\mu=1$)\\
SVM sparsity (most $\alpha_i=0$) & emptying of levels at zero temperature\\
dense logistic-regression dual ($0<\alpha_i<C$) & partial occupation of every level at $T>0$\\
calibrated class probabilities & finite-temperature occupations\\
Platt scaling of SVM scores & reintroducing a temperature\\
unregularized fit on separable data & self-cooling, $T/\|\vw\|\to0$\\
\bottomrule
\end{tabular}
\end{table}

\section{The Hard-Margin SVM as a Bose Gas}\label{sec:bose}

Removing exclusion turns the soft-margin SVM into the hard-margin SVM. This section shows that the result is a Bose gas, places the Fermi, Bose, and classical cases side by side, and collects what the margin means in each.

\subsection{Hard margin: two routes to a system without exclusion}\label{sec:hard}

The hard-margin SVM~\cite{Boser1992} is a system without exclusion, and it can be obtained from the soft-margin SVM in two physically distinct ways. \emph{Fermionic route: lift the cap.} At $T=0$, let $C\to\infty$. The box $0\le\alpha_i\le C$ widens until it no longer binds; for separable data the soft-margin solution coincides with the hard-margin one as soon as $C\ge\max_i\alpha_i^{\mathrm{hard}}$, while for non-separable data $\|\vw\|$ grows without bound. In the language of Section~\ref{sec:fermisite} this is a Fermi gas whose single-site capacity is raised until exclusion is irrelevant, in the spirit of the generalized (Gentile) statistics that interpolate between the two cases~\cite{Gentile1940}; Section~\ref{sec:outlook} makes this precise. \emph{Bosonic route: change the statistics and cool.} At fixed $C$, replace the fermionic site by the bosonic one of Section~\ref{sec:bosesite} and let $T\to0$. The bosonic dual (Theorem~\ref{thm:statistics}) has no upper bound on $\alpha_i$ from the outset, its entropy term vanishes with $T$, and $C$ drops out. If the data are not separable, the bosonic problem is infeasible at every temperature, the Bose condition failing for some level. Both routes arrive at the same dual: the hard-margin SVM minimizes $E(\bm\alpha)=U-\mu N$ over $\alpha_i\ge0$, $\sum_i\alpha_iy_i=0$. The bosonic route has the advantage that the whole path, not only its endpoint, has a physical meaning: an ideal Bose gas~\cite[Chapter~7]{Pathria1996}, in the self-consistent field of its own dipole moment, cooled to its ground state. Unlike the textbook gas, whose condensate occupies a single ground state, the condensate here is shared by the degenerate levels at $\varepsilon=\mu$, the hard-margin support vectors. Three features of that ground state follow directly. First, $\vw=\sum_iq_i\vx_i$ is the electric dipole moment of the charge distribution, and the neutrality condition $\sum_iq_i=0$ is precisely what makes the dipole moment independent of the origin: shifting every $\vx_i$ by a constant leaves $\vw$ unchanged. The bias is the Lagrange multiplier that buys this translation invariance. Second, complementary slackness, $\alpha_i[y_if(\vx_i)-1]=0$, summed over $i$ gives
\begin{equation}
N=\sum_i\alpha_i=\|\vw\|^2=\frac{1}{\gamma^2},\label{eq:Nmargin}
\end{equation}
where $\gamma=1/\|\vw\|$ is the geometric margin. A narrower margin requires more total charge to hold the boundary in place. Third, the energy favors putting charge on the closest pairs of opposite labels: for a single $\pm$ pair at distance $\delta$, $E=\frac12\alpha^2\delta^2-2\alpha$ is minimized at $\alpha=2/\delta^2$ with $E=-2/\delta^2$, so the support vectors are the most strongly bound states. As $\delta\to 0$, the occupation diverges. Without exclusion, nothing limits the charge one pair can absorb, a point we return to in Section~\ref{sec:limit}.

\begin{figure}[htbp]
\centering
\includegraphics[width=8.2cm]{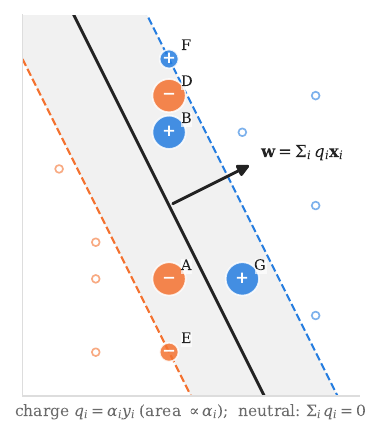}
\caption{The soft-margin SVM of Example~\ref{ex:soft} as a system of charges. Each support vector carries charge $q_i=\alpha_iy_i$ (marker area proportional to $\alpha_i$); the remaining points are uncharged. The charges are $+1$ on $B$ and $G$, $-1$ on $A$ and $D$, $+\frac14$ on $F$ and $-\frac14$ on $E$; they are neutral, $\sum_iq_i=0$, and their dipole moment is the weight vector $\vw$, normal to the decision boundary.\label{fig:s5}}
\end{figure}

Table~\ref{tab:charges} collects the electrostatic part of the dictionary.

\begin{table}[htbp]
\renewcommand{\arraystretch}{1.35}
\caption{Charges and the dipole moment.\label{tab:charges}}
\begin{tabular}{p{0.46\linewidth}p{0.46\linewidth}}
\toprule
\textbf{Classifier} & \textbf{Physical system}\\
\midrule
label $y_i$ & species ($+$ or $-$)\\
$\alpha_iy_i$ & charge $q_i$\\
$\vw=\sum_i\alpha_iy_i\vx_i$ & dipole moment\\
constraint $\sum_i\alpha_iy_i=0$ & charge neutrality\\
bias $b$ & potential enforcing neutrality\\
kernel $K_{ij}$ & pairwise interaction\\
regularizer $\tfrac12\|\vw\|^2=1/(2\gamma^2)$ & interaction (dipole) energy $U$\\
hard-margin SVM (no upper bound on $\alpha_i$) & system without exclusion\\
\bottomrule
\end{tabular}
\end{table}

\subsection{Three statistics, three losses}\label{sec:statistics}

The fermionic entropy in~\eqref{eq:gibbs} is one of three standard choices. Bosons may occupy a level any number of times (Section~\ref{sec:bosesite}) and have entropy $S_{\mathrm B}(n)=(1+n)\ln(1+n)-n\ln n$ for $n\ge0$; classical (Maxwell--Boltzmann) particles have $S_{\mathrm{MB}}(n)=n-n\ln n$ for $n\ge0$. Repeating the construction of Theorem~\ref{thm:grand} with each entropy produces a different loss, and with it a different classifier.

\begin{Theorem}[Three statistics]\label{thm:statistics}
For $X\in\{\mathrm F,\mathrm{MB},\mathrm B\}$ let $D_{\mathrm F}=[0,1]$, $D_{\mathrm{MB}}=D_{\mathrm B}=[0,\infty)$, and define $\ell^X_T(m)=\sup_{n\in D_X}\big[n(1-m)+T\,S_X(n)\big]$. Then, with $x=(m-1)/T$,
\begin{align}
\ell^{\mathrm F}_T(m)&=T\ln\!\big(1+e^{(1-m)/T}\big), & n_{\mathrm F}&=\frac{1}{e^x+1},\nonumber\\
\ell^{\mathrm{MB}}_T(m)&=T\,e^{(1-m)/T}, & n_{\mathrm{MB}}&=e^{-x},\label{eq:threelosses}\\
\ell^{\mathrm B}_T(m)&=-T\ln\!\big(1-e^{(1-m)/T}\big)\ \ (m>1),\quad +\infty\ \ (m\le1), & n_{\mathrm B}&=\frac{1}{e^x-1},\nonumber
\end{align}
where $n_X$ is the maximizing occupation. Equivalently, $\ell^X_T(m)=T\ln\mathcal{Z}_X$ is the single-site loss of~\eqref{eq:primalX}, with $\mathcal{Z}_{\mathrm F}=1+z$, $\mathcal{Z}_{\mathrm{MB}}=e^{z}$ and $\mathcal{Z}_{\mathrm B}=(1-z)^{-1}$, $z=e^{(1-m)/T}$. The problem $\min_{\vw,b}\frac12\|\vw\|^2+C\sum_i\ell^X_T(m_i)$ has the dual
\begin{equation}
\max_{\bm\alpha\in(C D_X)^n,\ \sum_i\alpha_iy_i=0}\ \sum_i\alpha_i-\frac12\Big\|\sum_i\alpha_iy_i\vx_i\Big\|^2+T\,C\sum_iS_X(\alpha_i/C),\label{eq:dualX}
\end{equation}
with no duality gap (for $X=\mathrm B$, provided the data are linearly separable), and at the optimum $\alpha_i/C=n_X\big((\varepsilon_i-1)/T\big)$. As $T\to0$, $\ell^{\mathrm F}_T$ tends to the hinge loss, while $\ell^{\mathrm{MB}}_T$ and $\ell^{\mathrm B}_T$ tend to the hard-margin constraint ($0$ for $m>1$, $+\infty$ for $m<1$).
\end{Theorem}

\begin{proof}
The suprema are elementary: setting the derivative in $n$ to zero gives $1-m+T\ln[(1-n)/n]=0$, $1-m-T\ln n=0$ and $1-m+T\ln[(1+n)/n]=0$ respectively, whose solutions are the three occupations; the last has a solution only for $m>1$, and for $m\le1$ the supremum is $+\infty$. Substituting gives~\eqref{eq:threelosses}. Each $\ell^X_T$ is the convex conjugate of the closed convex function $-TS_X$ on $D_X$, so~\eqref{eq:dualX} follows as in the proof of Theorem~\ref{thm:grand}, with Fenchel--Rockafellar duality~\cite{Bertsekas1999} in place of Sion's theorem because $D_X$ is unbounded for $\mathrm{MB}$ and $\mathrm B$; the constraint qualification holds automatically for $\mathrm F$ and $\mathrm{MB}$, whose losses are finite everywhere, and for $\mathrm B$ it requires a point with all $m_i>1$, which exists if and only if the data are linearly separable. The limits as $T\to0$ follow directly from~\eqref{eq:threelosses}.
\end{proof}

\begin{figure}[htbp]
\centering
\includegraphics[width=\linewidth]{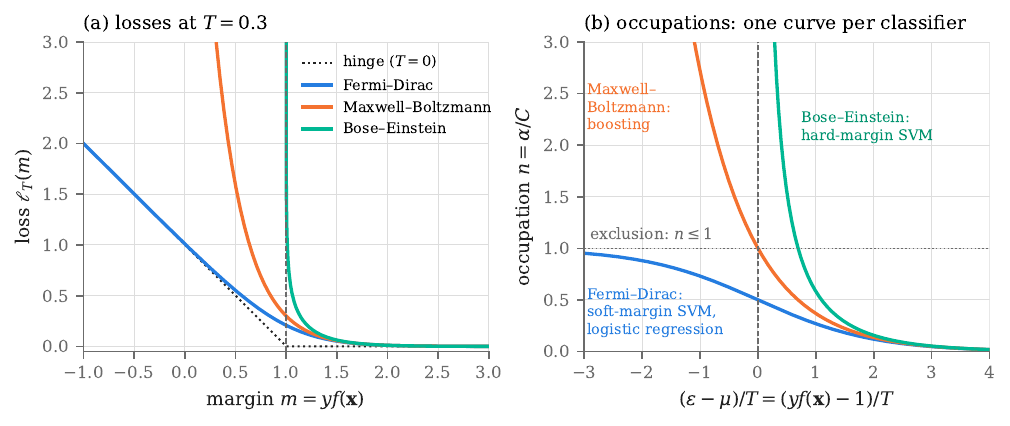}
\caption{Three statistics, three classifiers. (\textbf{a}) The losses~\eqref{eq:threelosses} at $T=0.3$: the Fermi--Dirac softplus approaches the hinge, the Maxwell--Boltzmann loss is exponential, and the Bose--Einstein loss is a barrier at the margin $m=1$. (\textbf{b}) The corresponding occupations, the classifier counterpart of the standard comparison of the three statistics: Fermi--Dirac occupations are bounded by exclusion, the classical and bosonic ones are not, and all three coincide in the Boltzmann tail of well-classified points.\label{fig:s8}}
\end{figure}

The three statistics therefore correspond to three familiar classifiers (Figure~\ref{fig:s8}, Table~\ref{tab:statistics}). Fermi--Dirac statistics gives the soft-margin SVM and, at $T=1$, logistic regression (Section~\ref{sec:logreg}). Maxwell--Boltzmann statistics gives the exponential loss, which up to the margin shift is the loss minimized by AdaBoost~\cite{FreundSchapire1997,Friedman2000}. Bose--Einstein statistics gives a barrier: the loss is finite only if every point lies strictly outside the margin, and near the margin it behaves as the logarithmic barrier $-T\ln[(m-1)/T]$. The temperature is the barrier parameter, decreasing $T$ traces the central path of an interior-point method~\cite{BoydVandenberghe2004}, and the dual~\eqref{eq:dualX} is the hard-margin dual, with no upper bound on $\alpha_i$. The difference between the soft and the hard margin is thus precisely the difference between Fermi--Dirac and Bose--Einstein statistics. On the separable data of Example~\ref{ex:hard} the bosonic solution approaches the hard-margin SVM in proportion to $T$: at $T=0.003$ the weight vector differs from $\vw=(2,1)$ by $3.1\times10^{-3}$, and the total occupation is $5.007$ against $\sum_i\alpha_i=\|\vw\|^2=5$ for the hard margin.

Two consequences are worth stating. First, for well-classified points, $x\gg1$, all three occupations reduce to the Boltzmann tail $e^{-x}$, the nondegenerate limit of statistical mechanics. Far from the margin, every classifier behaves classically, which is why the logistic and exponential losses share the same maximum-margin limit on separable data~\cite{Rosset2004,Soudry2018}. Second, the statistics differ exactly where quantum effects matter, near and inside the margin. Fermionic occupations saturate at one, so a misclassified point has bounded influence, the physical reason for the robustness of the soft margin. Classical occupations grow exponentially, so a single outlier can dominate, consistent with the known sensitivity of the exponential loss to mislabelled data~\cite{Hastie2009}. Bosonic occupations diverge as a level approaches the chemical potential: the bosonic problem requires every level to lie above $\mu$, which is the Bose condition $\mu<\min_i\varepsilon_i$, and as the data approach the separability threshold, the lowest levels approach $\mu$ and the occupation diverges. This is Bose--Einstein condensation in the literal sense, and Section~\ref{sec:limit} computes its rate.

\begin{table}[htbp]
\renewcommand{\arraystretch}{1.35}
\caption{Three statistics, three losses, three classifiers (Theorem~\ref{thm:statistics}).\label{tab:statistics}}
\begin{tabular}{lp{0.23\linewidth}p{0.23\linewidth}p{0.23\linewidth}}
\toprule
\textbf{Statistics} & \textbf{Loss $\ell_T(m)$} & \textbf{Limit $T\to0$} & \textbf{Classifier}\\
\midrule
Fermi--Dirac ($0\le n\le1$) & softplus $T\ln(1+e^{(1-m)/T})$ & hinge $\max(0,1-m)$ & soft-margin SVM; logistic regression at $T=1$, $\mu=0$\\
Maxwell--Boltzmann ($n\ge0$) & exponential $T\,e^{(1-m)/T}$ & constraint $m\ge1$ & boosting (exponential loss)\\
Bose--Einstein ($n\ge0$) & barrier $-T\ln(1-e^{(1-m)/T})$ & constraint $m\ge1$ & hard-margin SVM (interior-point method)\\
\bottomrule
\end{tabular}
\end{table}

\subsection{The two meanings of the margin}\label{sec:margin}

The word \emph{margin} is used in two senses, and the dictionary gives each a different physical meaning.

\emph{The margin of a point is an energy level.} The functional margin $m_i=y_if(\vx_i)$ is the energy $\varepsilon_i$ of site $i$, and the margin target $1$ is the chemical potential (Fermi level) $\mu$; Section~\ref{sec:energy} makes the second identification explicit by replacing the target by $\mu$, so that $\partial V/\partial\mu=N$. The position of a level relative to $\mu$ fixes its occupation $n_i=\alpha_i/C$, in both statistics (Table~\ref{tab:margin}). Training pushes points beyond the margin; physically, it pushes levels above the chemical potential. The support vectors are precisely the levels at the Fermi level and, for fermions, below it.

\begin{table}[htbp]
\renewcommand{\arraystretch}{1.35}
\caption{The margin of a point as an energy level, $\varepsilon_i=m_i$, $\mu=1$.\label{tab:margin}}
\begin{tabular}{lp{0.36\linewidth}p{0.36\linewidth}}
\toprule
\textbf{Point} & \textbf{Fermi--Dirac (soft margin)} & \textbf{Bose--Einstein (hard margin)}\\
\midrule
margin violated, $m_i<1$ & below the Fermi level: filled, $\alpha_i=C$ & forbidden: the Bose condition $\varepsilon_i>\mu$ fails\\
on the margin, $m_i=1$ & Fermi surface: free support vector, $0<\alpha_i<C$ & condensate: hard-margin support vector, $\alpha_i>0$ unbounded\\
beyond the margin, $m_i>1$ & above the Fermi level: empty, $\alpha_i=0$ & thermal tail $n_i\approx e^{-(m_i-1)/T}$, empty at $T=0$\\
\bottomrule
\end{tabular}
\end{table}

\emph{The geometric margin measures charge, pressure and the distance to condensation.} The geometric margin $\gamma=1/\|\vw\|$ enters in three ways. (i)~In the logistic reading of Section~\ref{sec:fermisite} it is a temperature: $f=(\hat\vw\cdot\vx+\hat b)/T_{\mathrm{geo}}$ with $T_{\mathrm{geo}}=1/\|\vw\|$, equal to $\gamma$ in the SVM normalization. A wide margin is a hot, soft decision boundary and a narrow one a cold, sharp boundary, which is why unregularized logistic regression on separable data cools itself (Section~\ref{sec:logreg}). (ii)~In the hard-margin reading of Section~\ref{sec:hard} it sets the interaction energy and the total charge: $U=\frac12\|\vw\|^2=1/(2\gamma^2)$ and, by~\eqref{eq:Nmargin}, $N=\sum_i\alpha_i=1/\gamma^2$. A narrower margin needs more charge on the support vectors to hold the boundary in place; for a single opposite-label pair at distance $\delta$, the charge is $2/\delta^2$. (iii)~In the thermodynamics of Sections~\ref{sec:energy} and~\ref{sec:limit} it sets the pressure, $P=1/(2n\gamma^2)$, and measures the distance to condensation: on random data the margin (denoted $\kappa$ in Section~\ref{sec:limit}) closes linearly at the separability threshold, $\kappa\approx\sqrt{\pi/32}\,(2-\alpha)$, and $N=1/\kappa^2$ diverges. A wide margin is a dilute, low-pressure gas; a closing margin is the approach to Bose--Einstein condensation.

One reading should be avoided. The margin band is not an energy gap in the sense of an insulator: in the soft-margin case the Fermi level is occupied by the free support vectors, so there is no gap there, and in the hard-margin case the interior of the band is not a gap but the forbidden region of the bosonic problem.

\section{Low-Temperature Thermodynamics of the SVM}\label{sec:lowT}

\subsection{The residual-entropy law}

Smoothing the hinge loss is common in practice, for example, to make the objective differentiable. How much does it change the optimum? The thermodynamic picture gives an exact answer to first order.

\begin{Theorem}[Residual entropy]\label{thm:resid}
Let $V(T)=\max_{\mathcal{F}}D_T$ and $\Stot(T)=C\sum_iS(\alpha_i(T)/C)$. Then:
\begin{enumerate}
\item[(i)] $V$ is convex and nondecreasing on $[0,\infty)$, differentiable for $T>0$, and satisfies the thermodynamic identity
\begin{equation}
\frac{dV}{dT}=\Stot(T),\qquad T>0;\label{eq:identity}
\end{equation}
\item[(ii)] if the $T=0$ dual maximizer $\bm\alpha^*$ is unique, then
\begin{equation}
V(T)=V(0)+T\,\Sres+o(T),\qquad \Sres=C\sum_{i:\,0<\alpha^*_i<C}S(\alpha^*_i/C)\le C\,\kfree\ln2,\label{eq:resid}
\end{equation}
where $\kfree$ is the number of free support vectors, and $\Stot(T)\downarrow\Sres$ as $T\downarrow0$.
\end{enumerate}
\end{Theorem}

\begin{proof}
For each $\bm\alpha$, $D_T(\bm\alpha)=D_0(\bm\alpha)+T\,C\sum_iS(\alpha_i/C)$ is affine in $T$ with nonnegative slope. A pointwise maximum of affine nondecreasing functions is convex and nondecreasing. The feasible set $\mathcal{F}$ is compact and $D_T$ is jointly continuous, so Danskin's theorem~\cite{Danskin1967,Bertsekas1999} gives the right derivative $V'(T^+)=\max_{\bm\alpha\in A^*(T)}C\sum_iS(\alpha_i/C)$, with $A^*(T)$ the set of maximizers. For $T>0$ the maximizer is unique (Theorem~\ref{thm:grand}), which gives~\eqref{eq:identity} and differentiability. At $T=0$, uniqueness of $\bm\alpha^*$ gives $V'(0^+)=C\sum_iS(\alpha^*_i/C)$. Since $S(0)=S(1)=0$, only free support vectors contribute, and $S\le\ln2$ gives the bound. Convexity makes $V'$ nondecreasing and right-continuous, so $\Stot(T)\downarrow\Sres$.
\end{proof}

In physical terms,~\eqref{eq:identity} is $\partial\Omega/\partial T=-S$, and~\eqref{eq:resid} says the SVM ground state is \emph{degenerate}: the free support vectors are partially occupied levels pinned exactly at the Fermi level, and they carry a residual entropy that survives as $T\to0$. This is the analog of Pauling's residual entropy of ice~\cite{Pauling1935}. The law has a practical reading as well. The first-order cost of smoothing the hinge loss is set entirely by the occupations of the free support vectors. It is largest, $C\ln2$ per free support vector, when they sit at half filling, and it vanishes when no free support vectors exist.

\subsection{Maximum-entropy selection of degenerate solutions}

The maximum-entropy reading of Section~\ref{sec:maxent} also settles what happens when the SVM itself is not unique.

\begin{Corollary}[Maximum-entropy selection]\label{cor:maxent}
Let $A^*=\argmax_{\mathcal{F}}D_0$ be the (convex, compact) set of zero-temperature dual solutions. As $T\downarrow0$, $\bm\alpha(T)$ converges to the unique maximizer of $\Stot$ on $A^*$, and $V'(0^+)=\max_{\bm\alpha\in A^*}\Stot(\bm\alpha)$.
\end{Corollary}

\begin{proof}
For any $\bm\alpha^*\in A^*$, optimality of $\bm\alpha(T)$ gives $D_0(\bm\alpha(T))+T\Stot(\bm\alpha(T))\ge D_0(\bm\alpha^*)+T\Stot(\bm\alpha^*)\ge D_0(\bm\alpha(T))+T\Stot(\bm\alpha^*)$, so $\Stot(\bm\alpha(T))\ge\Stot(\bm\alpha^*)$. By continuity, every limit point of $\bm\alpha(T)$ lies in $A^*$, and by the inequality its entropy is at least $\max_{A^*}\Stot$; strict concavity of $\Stot$ makes the maximizer unique, so the whole family converges to it. The derivative formula is Danskin's theorem, as in the proof of Theorem~\ref{thm:resid}.
\end{proof}

Thus the zero-temperature limit of the smoothed SVM selects, among degenerate SVM solutions, the one with maximal residual entropy, in the same way as the third-law limit of a degenerate physical system selects the most disordered ground state. This removes the uniqueness assumption from Theorem~\ref{thm:resid}(ii): in general $\Sres=\max_{A^*}\Stot$.

\subsection{The bosonic residual-entropy law}\label{sec:boseresid}

The same argument applies to the bosonic system of Theorem~\ref{thm:statistics}, whose zero-temperature limit is the hard-margin SVM. Write $V_{\mathrm B}(T)$ for the optimal value of~\eqref{eq:dualX} with $X=\mathrm B$, and $V_{\mathrm{hard}}=\frac12\|\vw_{\mathrm{hard}}\|^2=1/(2\gamma^2)$ for the hard-margin optimum.

\begin{Proposition}[Bosonic residual entropy]\label{prop:boseresid}
Let the data be linearly separable. Then $V_{\mathrm B}$ is convex and nondecreasing, $dV_{\mathrm B}/dT=C\sum_iS_{\mathrm B}(\alpha_i(T)/C)$ for $T>0$, and
\begin{equation}
V_{\mathrm B}(T)=V_{\mathrm{hard}}+T\,\Sres^{\mathrm B}+o(T),\qquad \Sres^{\mathrm B}=\max_{\bm\alpha\in A^*_{\mathrm{hard}}}C\sum_iS_{\mathrm B}(\alpha_i/C),\label{eq:boseresid}
\end{equation}
where $A^*_{\mathrm{hard}}$ is the set of hard-margin dual solutions; $\bm\alpha(T)$ converges to the unique maximizer in~\eqref{eq:boseresid}.
\end{Proposition}

\begin{proof}
The feasible set $\{\bm\alpha\ge0,\ \sum_i\alpha_iy_i=0\}$ is unbounded, so we first show that the superlevel sets of the dual objective $D^{\mathrm B}_T$ are bounded. Let $(\bar\vw,\bar b)$ separate the data with $y_i(\bar\vw\cdot\vx_i+\bar b)\ge1$. For feasible $\bm\alpha$, $\sum_i\alpha_i\le\sum_i\alpha_iy_i(\bar\vw\cdot\vx_i+\bar b)=\bar\vw\cdot\vw(\bm\alpha)\le\|\bar\vw\|\,\|\vw(\bm\alpha)\|$, using $\sum_i\alpha_iy_i=0$. Since $S_{\mathrm B}(n)\le1+\ln(1+n)$, this gives $D^{\mathrm B}_T(\bm\alpha)\le\|\bar\vw\|\|\vw\|-\frac12\|\vw\|^2+TCn\,[1+\ln(1+\|\bar\vw\|\|\vw\|/C)]$, which tends to $-\infty$ as $\|\vw\|\to\infty$. Hence $\|\vw\|$, and with it $\sum_i\alpha_i$, is bounded on every superlevel set, uniformly for $T$ in a bounded interval. On the resulting compact set, the proofs of Theorem~\ref{thm:resid} and Corollary~\ref{cor:maxent} apply verbatim with $S$ replaced by $S_{\mathrm B}$, which is strictly concave; at $T=0$ the objective is the hard-margin dual, whose optimal value is $V_{\mathrm{hard}}$.
\end{proof}

The bosonic law differs from the fermionic one in two ways. First, every hard-margin support vector contributes, because $S_{\mathrm B}(n)>0$ for all $n>0$; there is no analog of the filled states, whose entropy vanishes. Second, the contribution per site is not bounded: $S_{\mathrm B}(n)=1+\ln n+O(1/n)$ for large $n$. As the data approach the separability threshold, the total occupation $N=1/\gamma^2$ diverges (Section~\ref{sec:limit}), and the first-order cost of smoothing grows with it, logarithmically in the occupations. The fermionic cost is capped at $C\ln2$ per free support vector; the bosonic cost is uncapped. The selection statement is the classifier form of a classical fact about interior-point methods, the convergence of the central path to the analytic center of the optimal face~\cite{GulerYe1993}, with the bosonic entropy in place of the logarithmic barrier. In Example~\ref{ex:hard} the hard-margin weights are $\alpha_A=\frac52$, $\alpha_B=\frac12$ and $\alpha_G=2$; with $C=1$, $\Sres^{\mathrm B}=S_{\mathrm B}(\frac52)+S_{\mathrm B}(\frac12)+S_{\mathrm B}(2)=2.0939+0.9548+1.9095=4.9583$. The measured $(V_{\mathrm B}(T)-V_{\mathrm{hard}})/T$ is $4.9636$, $4.9588$ and $4.9584$ at $T=10^{-2}$, $10^{-3}$ and $3\times10^{-4}$.

\subsection{Energy and pressure}\label{sec:energy}

The remaining thermodynamic quantities follow from the optimal value. To expose the dependence on the chemical potential, replace the margin target $1$ in~\eqref{eq:primalT} by $\mu$, so that the dual objective contains $\mu\sum_i\alpha_i$, and write $V(T,\mu)$ for the optimal value. Since the equilibrium grand potential is $\Omega^*=-V$, the mean energy is $E=\Omega^*+T\Stot$, and taking the number of sites $n$ as the volume, $\Omega^*=-Pn$ defines the pressure.

\begin{Proposition}[Energy, pressure and Gibbs--Duhem relations]\label{prop:pressure}
For $T>0$,
\begin{equation}
E=U-\mu N=-V+T\,\frac{\partial V}{\partial T},\qquad P=\frac{V}{n},\qquad \frac{\partial P}{\partial T}=\frac{\Stot}{n},\qquad \frac{\partial P}{\partial\mu}=\frac{N}{n},\label{eq:pressure}
\end{equation}
where $U=\frac12\|\vw\|^2$ and $N=\sum_i\alpha_i$ are evaluated at the optimum.
\end{Proposition}

\begin{proof}
At the maximizer, $V=-U+\mu N+T\Stot$, so $E=U-\mu N=-V+T\Stot$, and $\Stot=\partial V/\partial T$ by Theorem~\ref{thm:resid}. The dual objective is affine in $\mu$ with coefficient $N$ and its maximizer is unique for $T>0$, so Danskin's theorem gives $\partial V/\partial\mu=N$. Dividing by $n$ gives the last two relations.
\end{proof}

The regularizer $\frac12\|\vw\|^2$ is therefore the interaction energy, and at $T=0$ the energy is minus the optimal SVM objective: training is the search for the ground state. The pressure is the optimal objective per training point. For the hard margin at $T=0$, where the optimal value is $\frac12\|\vw\|^2$, it is $P=1/(2n\gamma^2)$: the pressure grows as the margin narrows and diverges at the capacity limit of Section~\ref{sec:limit}. This is the pressure of the Bose ground state of Section~\ref{sec:hard}, and its divergence is the pressure counterpart of condensation. The same quantity has a counterpart in the interpretation of pressure as blocking in the statistical mechanics of interconnection networks~\cite{Yemini1983,PinskyYemini1984}, where pressure rises with congestion; the total occupation $N$, the derivative of the pressure with respect to the chemical potential, is the counterpart of their concurrency. Taking the feature dimension $d$ as the volume instead is equally consistent; the density is then the load $\alpha=n/d$ of Section~\ref{sec:limit}, and Gardner's formula~\eqref{eq:gardner} plays the role of the equation of state. Table~\ref{tab:thermo} collects these quantities.

\begin{table}[htbp]
\renewcommand{\arraystretch}{1.35}
\caption{Energy and pressure (Proposition~\ref{prop:pressure}).\label{tab:thermo}}
\begin{tabular}{p{0.46\linewidth}p{0.46\linewidth}}
\toprule
\textbf{Classifier} & \textbf{Physical system}\\
\midrule
$-V(T)+T\,\Stot(T)$; at $T=0$, minus the SVM objective & mean energy $E=U-\mu N$\\
number of training points $n$ & volume (number of sites)\\
optimal objective per training point, $V(T)/n$ & pressure $P$\\
sensitivity of the objective to $T$, per point & entropy per site, $\partial P/\partial T$\\
support per training point & density, $\partial P/\partial\mu$\\
\bottomrule
\end{tabular}
\end{table}

\subsection{A fixed-weight bound and the Sommerfeld correction}

This subsection and the next concern the fermionic system only: both use the smooth behavior of the softplus on both sides of the Fermi level, where the bosonic loss has a wall.

At fixed $(\vw,b)$, the effect of smoothing is explicit. Using $T\ln(1+e^{a/T})-\max(0,a)=T\ln(1+e^{-|a|/T})$,
\begin{equation}
P_T(\vw,b)-P_0(\vw,b)=C\,T\sum_i\ln\!\big(1+e^{-|1-m_i|/T}\big),\qquad m_i=y_i(\vw\cdot\vx_i+b).\label{eq:fixedw}
\end{equation}
Two regimes follow. A point exactly at the Fermi level contributes $C\,T\ln2$. Points whose margins have a smooth density $g(m)$ near $m=1$ contribute, by the Sommerfeld expansion~\cite{AshcroftMermin1976} and $\int_{-\infty}^{\infty}T\ln(1+e^{-|a|/T})\,da=\pi^2T^2/6$,
\begin{equation}
C\,\frac{\pi^2}{6}\,g(1)\,T^2+O(T^4).\label{eq:sommerfeld}
\end{equation}
Evaluated at the $T=0$ optimum, where the free support vectors sit exactly at $m=1$,~\eqref{eq:fixedw} gives the upper bound $V(T)\le V(0)+C\,\kfree T\ln2+O(T^2)$, which is consistent with Theorem~\ref{thm:resid}: relaxing the weights lowers the slope from $C\,\kfree\ln2$ to $\Sres$, with equality exactly when every free support vector is at half filling.

\subsection{Fluctuations raise the temperature}

The occupations above are at fixed parameters. In a Bayesian treatment, the score at a test point is uncertain; suppose that under the posterior $f(\vx)$ is approximately Gaussian with mean $\bar f$ and variance $s^2$. The predictive probability is the thermal occupation averaged over this uncertainty, $\mathbb{E}[\sigma(f/T)]$ with $\sigma(u)=1/(1+e^{-u})$. Using the standard probit approximation $\sigma(u)\approx\Phi(\sqrt{\pi/8}\,u)$~\cite{MacKay1992} and the Gaussian identity $\mathbb{E}[\Phi(\lambda f/T)]=\Phi\big(\lambda\bar f/\sqrt{T^2+\lambda^2s^2}\big)$,
\begin{equation}
\mathbb{E}\big[\sigma(f/T)\big]\approx\sigma\!\left(\frac{\bar f}{\Teff}\right),\qquad \Teff^2=T^2+\frac{\pi}{8}\,s^2.\label{eq:teff}
\end{equation}
Thermal smoothing and parameter uncertainty therefore add in quadrature: points whose score is uncertain behave as if they were hotter. At $T=1$ this is MacKay's moderated output~\cite{MacKay1992}; the SVM is the double limit $T\to0$, $s\to0$. Equation~\eqref{eq:teff} is also the classifier counterpart of the covariance (second-order) correction to grand-canonical averages used in ensemble averaging~\cite{WangPinsky1989}.

\section{Ensembles: the $C$-SVM, the $\nu$-SVM and Logistic Fitting}\label{sec:ensembles}

Throughout this section, the sites are fermionic.

\subsection{Ensemble averaging}

In the performance analysis of loss networks, databases with locking and interconnection networks, equilibrium distributions often take a product or Gibbs form $\pi(\bm k\mid N)=F(\bm k)/Z(N)$ on a state space constrained by capacity~\cite{Kelly1979,Kaufman1981,MitraWeinberger1984,Kelly1986,Whittle1986}. In the simplest case of non-interfering two-state agents with load $\rho$, the partition function is $(1+\rho)^n$~\cite{PinskyYemini1984}, the same product of single-site factors as in Section~\ref{sec:fermisite}; interference graphs turn it into the hard-core lattice gas~\cite{Yemini1983,PinskyYemini1984}. Because $Z(N)$ is generally hard to compute, the method of ensemble averaging~\cite{WangPinsky1989} works instead with the generating function $G(t)=\sum_NZ(N)t^N$, the grand partition function, chooses the fugacity $s$ so that the grand-canonical mean equals the prescribed size,
\begin{equation}
\mathbb{E}_s[\xi]=\frac{\partial\log G(t)}{\partial\log t}\Big|_{t=s}=N,\label{eq:fugacity}
\end{equation}
and approximates canonical averages by grand-canonical ones. The fugacity is the saddle point of $h(N,r)=\log G(e^r)-\langle N,r\rangle$, which is strictly convex because its Hessian is the covariance of $\xi$; it is computed by Newton's method at a cost independent of $N$, and the error is controlled by the relative fluctuations of $\xi$, which vanish in the thermodynamic limit~\cite{WangPinsky1989}. The same idea, applied to the contour integral for $Z(N)$, underlies the earlier canonical approximation~\cite{Pinsky1986}.

\subsection{Fitting a classifier is computing a fugacity}

\begin{Proposition}\label{prop:irls}
Determining the fugacity from~\eqref{eq:fugacity} and fitting logistic regression by maximum likelihood are both instances of minimizing a convex function of the form \textup{log-partition minus a linear term}, whose gradient is \textup{model mean minus target} and whose Hessian is a covariance. Newton's method applied to either is Fisher scoring; for logistic regression it is iteratively reweighted least squares, with weights $\nF(1-\nF)$.
\end{Proposition}

\begin{proof}
For the fugacity, $\nabla_rh=\mathbb{E}_{e^r}[\xi]-N$ and $\nabla^2_rh=\mathrm{Cov}_{e^r}(\xi)$. For logistic regression with targets $t_i\in\{0,1\}$ and $\theta=(\vw,b)$, the negative log-likelihood is $L(\theta)=\sum_i[\log(1+e^{\theta\cdot\tilde\vx_i})-t_i\,\theta\cdot\tilde\vx_i]$ with $\tilde\vx_i=(\vx_i,1)$, so $\nabla L=\sum_i(\sigma_i-t_i)\tilde\vx_i$ and $\nabla^2L=\sum_i\sigma_i(1-\sigma_i)\tilde\vx_i\tilde\vx_i^{\top}$.
\end{proof}

The weights $\sigma_i(1-\sigma_i)=\nF(1-\nF)$ are the number fluctuations of fermionic levels, $-T\,\partial\nF/\partial\mu$. They vanish deep inside the Fermi sea and far above it, so the curvature of the classification objective is carried by the states near the Fermi surface. This is the finite-temperature form of the statement that only support vectors matter.

For the intercept, the correspondence is an identity, not an analogy. The grand-canonical distribution $P_t(\xi=N)=Z(N)t^N/G(t)$ of a single two-state agent with load $\rho$ gives the probability $\rho t/(1+\rho t)=\sigma(\ln\rho+\ln t)$ that it is active: the logistic probability with score $\ln\rho$ and intercept $\ln t$. Give training point $i$ the load $\rho_i=e^{\vw\cdot\vx_i}$. The grand partition function of these non-interfering agents is $G(t)=\prod_i(1+\rho_it)$, and the fugacity condition~\eqref{eq:fugacity} becomes $\sum_i\rho_is/(1+\rho_is)=N$. The maximum-likelihood equation for the intercept of logistic regression is $\sum_i\sigma(\vw\cdot\vx_i+b)=n_+$, the number of positive examples. The two coincide, with $s=e^b$ and $N=n_+$: for fixed weights, fitting the intercept is computing the fugacity. On the breast-cancer data of Section~\ref{sec:numerics} the two agree to $2\times10^{-16}$. With several fugacities, one for each class, the same equations determine the per-class intercepts of multinomial logistic regression, with each class count serving as a prescribed particle number.

\subsection{$C$-SVM and $\nu$-SVM as grand-canonical and canonical ensembles}

The $C$-SVM fixes the chemical potential ($\mu=1$) and lets the particle number $N=\sum_i\alpha_i$ come out of the optimization. The $\nu$-SVM~\cite{Scholkopf2000} does the reverse. Its dual has no linear term; instead, it constrains $\sum_i\alpha_i\ge\nu$ with capacities $1/n$, and the margin parameter $\rho$ of its primal is the Lagrange multiplier of that constraint. In our terms, the $\nu$-SVM is the \emph{canonical} ensemble, and its margin is the chemical potential conjugate to a fixed particle number. Two rescalings make the correspondence explicit. (i) At $T=0$, substituting $\bm\alpha=\mu\bm\alpha''$ in $\max_{\bm\alpha}[\mu\sum_i\alpha_i-U(\bm\alpha)]$ subject to $0\le\alpha_i\le C$ gives $\mu^2\max_{\bm\alpha''}[\sum_i\alpha''_i-U(\bm\alpha'')]$ subject to $0\le\alpha''_i\le C/\mu$; changing the chemical potential is therefore the same as changing the capacity, $C\mapsto C/\mu$. (ii) Substituting $\bm\alpha=nC\,\bm\alpha'$ maps the capacity $C$ to the $\nu$-SVM capacity $1/n$, the particle number $N$ to $\sum_i\alpha'_i=N/(nC)$, and the interaction to $U(\bm\alpha)=(nC)^2U(\bm\alpha')$. Hence the canonical problem at particle number $N$ is the $\nu$-SVM dual at $\nu=N/(nC)$, with the constraint $\sum_i\alpha'_i\ge\nu$ active at the optimum whenever the $\nu$-SVM solution is nontrivial~\cite{ChangLin2001}. The $C$-family and the $\nu$-family are thus the grand-canonical and canonical descriptions of one system.

\begin{Proposition}[Ensemble equivalence]\label{prop:ens}
For fixed capacity $C$, let $F(N)=\min\{U(\bm\alpha):\bm\alpha\in\mathcal{F},\ \sum_i\alpha_i=N\}$, which by rescaling (ii) is the optimal value of the $\nu$-SVM dual at $\nu=N/(nC)$, multiplied by $(nC)^2$. Then $F$ is convex, and the zero-temperature grand potential is its Legendre transform, $\Omega^*(\mu)=\min_N[F(N)-\mu N]$. Every grand-canonical ($C$-SVM) solution is a canonical ($\nu$-SVM) solution at $N=N(\mu)$, and conversely wherever $F$ is differentiable and strictly convex.
\end{Proposition}

\begin{proof}
$F$ is the value function of a convex program whose constraint depends linearly on $N$, hence convex. Minimizing $U-\mu N$ first over $\{\sum\alpha_i=N\}$ and then over $N$ gives the Legendre transform. Inversion holds at points of strict convexity and differentiability.
\end{proof}

In statistical mechanics, ensemble equivalence is usually a large-system statement. Here it holds at finite $n$ because $F$ is convex. What can fail is only the one-to-one correspondence, in two dual ways: on a linear piece of $F$ a single $\mu$ corresponds to a whole interval of $N$, and at a kink of $F$ a whole interval of $\mu$ gives the same $N$. Both occur already in Example~\ref{ex:soft}, as illustrated in Section~\ref{sec:erlang}. There $D$ is the midpoint of $B$ and $F$, so charges $+\tfrac12,-1,+\tfrac12$ on $B$, $D$, $F$ give $\sum_iq_i=0$ and $\sum_iq_i\vx_i=0$: up to $N=2$ the weight can sit on this neutral cluster at no cost in energy, and $F(N)=0$ for $N\le2$. These are the $\nu$-SVMs with $\nu\le2/(nC)$, which return $\vw=0$ and are reached by no $C$-SVM with $\mu>0$. A zero-energy level that absorbs particles at no cost is also what makes the Erlang system of Section~\ref{sec:erlang} condense. At the kinks of $F$, at $N=8$ and $N=10$, a whole range of $\mu$ gives the same $N$. This gives a thermodynamic explanation of the equivalence between $C$- and $\nu$-SVMs established by Chang and Lin~\cite{ChangLin2001}, including the parameter ranges where the correspondence is not one-to-one. The resulting dictionary between the two families of classifiers and the two ensembles is shown in Table~\ref{tab:ensembles}.

\begin{table}[htbp]
\renewcommand{\arraystretch}{1.35}
\caption{Ensembles (Proposition~\ref{prop:ens}).\label{tab:ensembles}}
\begin{tabular}{p{0.46\linewidth}p{0.46\linewidth}}
\toprule
\textbf{Classifier} & \textbf{Physical system}\\
\midrule
$C$-SVM (margin target fixed) & grand canonical ensemble ($\mu$ fixed)\\
$\nu$-SVM (total support fixed) & canonical ensemble ($N$ fixed)\\
$\nu$-SVM margin parameter $\rho$ & chemical potential conjugate to $N$\\
$C\leftrightarrow\nu$ equivalence (Chang--Lin) & ensemble equivalence (Legendre transform)\\
fitting logistic regression by Newton/IRLS & computing the fugacity (ensemble averaging)\\
\bottomrule
\end{tabular}
\end{table}

\section{SVMs on Large Random Data: Thermodynamic Limit and Condensation}\label{sec:limit}

In statistical mechanics, the thermodynamic limit takes the number of particles and the volume to infinity at fixed density; only in this limit can the free energy develop the singularities that mark a phase transition (Section~\ref{sec:phase}). For a classifier, the analogous limit takes the number of training points $n$ and the dimension $d$ to infinity at fixed load $\alpha=n/d$, the density of points per dimension, with the data drawn at random from a fixed distribution. Intensive quantities such as the margin, the fraction of support vectors and the occupation per site then become self-averaging: they no longer depend on the particular sample. This proportional regime is the natural model of high-dimensional data, in which the number of examples and the number of features are comparable. The classical statistical limit $n\to\infty$ at fixed $d$, that is $\alpha\to\infty$, is a different limit and has no transition.

Take patterns with i.i.d.\ standard Gaussian components, random labels, no bias, and load $\alpha=n/d$ with $n,d\to\infty$. For the hard-margin SVM, the maximal stability $\kappa=\max_{\vw}\min_iy_i\hat\vw\cdot\vx_i$ is the geometric margin, and~\eqref{eq:Nmargin} gives $N=1/\kappa^2$. Gardner's capacity formula~\cite{Gardner1988,GardnerDerrida1988},
\begin{equation}
\alpha_c(\kappa)=\left[\int_{-\kappa}^{\infty}\!Dt\,(t+\kappa)^2\right]^{-1}=\frac{1}{(1+\kappa^2)\Phi(\kappa)+\kappa\,\varphi(\kappa)},\label{eq:gardner}
\end{equation}
with $Dt$ the Gaussian measure, then supplies the \emph{equation of state} of the hard-margin system: the relation between the density $\alpha$ and the total occupation $N$. Expanding~\eqref{eq:gardner} for small $\kappa$, using $\Phi(\kappa)\approx\tfrac12+\varphi(0)\kappa$, gives $\alpha_c\approx2-8\varphi(0)\kappa$ with $8\varphi(0)=4\sqrt{2/\pi}$. Inverting, $\kappa(\alpha)\approx\sqrt{\pi/32}\,(2-\alpha)$, and hence
\begin{equation}
N(\alpha)=\frac{1}{\kappa(\alpha)^2}\approx\frac{32}{\pi\,(2-\alpha)^2},\qquad\alpha\to2^-.\label{eq:condense}
\end{equation}
The total occupation diverges at Cover's separability threshold $\alpha=2$~\cite{Cover1965}, with exponent two. By Theorem~\ref{thm:statistics} the hard-margin SVM is the zero-temperature limit of a Bose gas, so this divergence is Bose--Einstein condensation in the literal sense: as the margin closes, an ever larger amount of charge is concentrated on the few nearly colliding opposite-label pairs, as in the two-point example of Section~\ref{sec:hard}.

The soft-margin SVM cannot condense: each occupation is bounded by $C$, so $N\le nC$ and the per-site occupation is at most one. Exclusion converts the divergence into a smooth crossover in which the Fermi sea fills up. Points that cannot be separated are absorbed as filled states below the Fermi level rather than as an unbounded charge at the Fermi surface. The contrast between bounded and unbounded occupations is the contrast between fermions and bosons, and it gives a physical reason for the empirical robustness of the soft margin.

\begin{figure}[htbp]
\centering
\includegraphics[width=\linewidth]{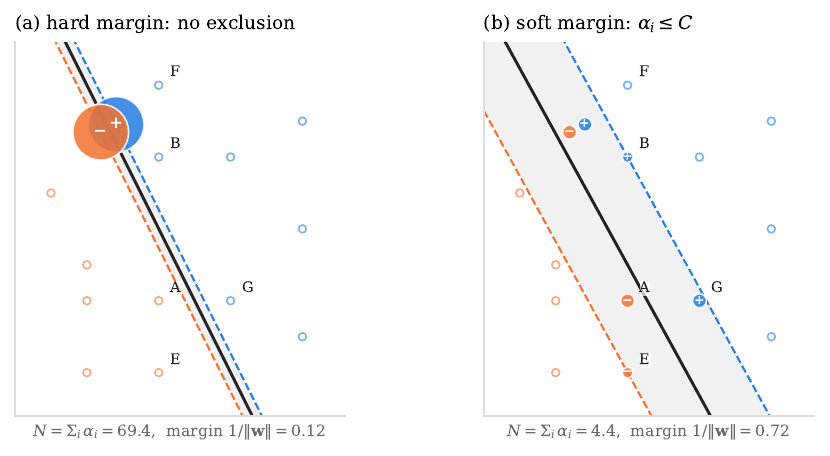}
\caption{Condensation and exclusion on the separable data of Example~\ref{ex:hard} with one added pair of nearly coincident points of opposite labels, placed on the decision boundary $2x_1+x_2=4$ at distance $0.24$ from each other. Marker area is proportional to $\alpha_i$ on the same scale in both panels. (\textbf{a}) Hard margin: the margin $1/\|\vw\|$ collapses from $1/\sqrt5\approx0.45$ to $0.12$, the total occupation grows to $N=\|\vw\|^2=69.4$, all of it on the pair ($34.7$ each), and $A$, $B$, $G$ lose their support, as in the two-point example of Section~\ref{sec:hard}. (\textbf{b}) Soft margin with $C=1$: exclusion caps each occupation, the margin stays wide ($0.72$) and $N=4.4$.\label{fig:s6}}
\end{figure}

\subsection{Phase transitions and singularities}\label{sec:phase}

In statistical mechanics, a phase transition is a point at which the free energy, $\ln\Xi$, fails to be analytic as a function of temperature, field, or fugacity. For a finite system, $\Xi$ is a finite sum of positive exponentials and is analytic, so true transitions occur only in the thermodynamic limit. Lee and Yang made this precise~\cite{YangLee1952,LeeYang1952}: the zeros of the grand partition function in the complex fugacity plane stay away from the positive real axis for finite systems, and a transition occurs where they pinch onto it as the system grows. The same framework organizes the singular behavior of margin classifiers at three levels.
\begin{itemize}
\item \emph{Finite data, $T>0$: no transitions.} For $T>0$ the dual~\eqref{eq:dualT} is strictly concave with an interior maximizer, so by the implicit function theorem the solution and the optimal value are analytic in $T$ and $C$. Every quantity in Sections~\ref{sec:grand}--\ref{sec:lowT} is smooth, as it must be for a finite system.
\item \emph{Finite data, $T=0$: level crossings.} At zero temperature the SVM solution is piecewise linear in $1/C$, with breakpoints where a training point changes status, entering or leaving the margin or switching between free and bound~\cite{Hastie2004Path}. The derivative of the ground-state energy, $dV/dC=\sum_i\max(0,1-m_i)$ by the envelope theorem, is continuous but has kinks at the breakpoints, so the ground-state energy is non-analytic there. In physical language, the regularization path is a sequence of level crossings of the ground state, the finite-system precursor of a quantum phase transition, and any $T>0$ rounds them off.
\item \emph{The thermodynamic limit: the separability transition.} With $n,d\to\infty$ at fixed load $\alpha=n/d$, the separability threshold $\alpha=2$ is a genuine critical point, and the two partition functions of Section~\ref{sec:partition} show where its singularity comes from. For fixed weights, the fermionic grand partition function $\Xi_{\mathrm F}=\prod_i(1+z\,x_i)$ is a polynomial whose zeros $z=-1/x_i$ all lie on the negative real axis, so the site statistics alone never produce a singularity at the physical fugacity; this is the analytic reason why the soft margin crosses $\alpha=2$ smoothly, as the experiments of Section~\ref{sec:numerics} confirm. The bosonic counterpart $\Xi_{\mathrm B}=\prod_i(1-z\,x_i)^{-1}$ instead has poles at $z=e^{\varepsilon_i/T}$. The bosonic problem exists only while the physical fugacity $e^{\mu/T}$ lies below all of them, which is the Bose condition $\mu<\min_i\varepsilon_i$ of Section~\ref{sec:statistics}, that is, linear separability. As the load approaches $\alpha=2$, the lowest levels approach $\mu$, a pole reaches the physical fugacity, and the total occupation diverges with critical exponent two,~\eqref{eq:condense}. This is the mechanism of Bose--Einstein condensation, and it is also the mechanism behind the dominant-pole asymptotics of the canonical approximation~\cite{Pinsky1986} and the pole at $t=1$ of the Erlang generating function in loss networks~\cite{WangPinsky1989,Pinsky1992} (Section~\ref{sec:erlang}). The capacity $C$ plays a role analogous to the inverse of an ordering field: for finite $C$, exclusion rounds the transition into a crossover, and the transition sharpens as $C\to\infty$, and the soft margin becomes the hard margin.
\item \emph{Order parameters and spontaneous ordering.} The order parameter of the separability transition is the margin $\kappa$, which vanishes at $\alpha=2$; the total occupation $N=\sum_i\alpha_i=1/\kappa^2$ is the corresponding divergent susceptibility (Section~\ref{sec:critical}). The closest analog of spontaneous magnetization arises instead in teacher--student learning, where the ``magnetization'' is the overlap between the learned and the true weight vector. In some models this overlap appears abruptly at a critical load, as in the first-order transition to perfect generalization of perceptrons with binary weights~\cite{Gyorgyi1990,Seung1992} and the onset of alignment in unsupervised learning~\cite{WatkinNadal1994,EngelVandenBroeck2001}. In the setting of linear classifiers with continuous weights, the overlap grows smoothly with the load, and the separability transition is the relevant critical point.
\end{itemize}

\subsection{Criticality, universality and scaling}\label{sec:critical}

The separability threshold is a critical point in the sense of the theory of phase transitions~\cite[Chapter~11]{Pathria1996}, and the standard vocabulary applies to it directly.

\emph{Criticality.} The control parameter is the load $\alpha$, and the critical point is $\alpha_c=2$. The order parameter is the margin, which vanishes linearly, $\kappa\approx\sqrt{\pi/32}\,(2-\alpha)$, so that the exponent of the order parameter is $\beta=1$. The total occupation plays the role of a susceptibility: it diverges as $N\approx32/[\pi(2-\alpha)^2]$, with exponent $\gamma=2$. The scaling relation $\gamma=2\beta$ holds exactly, because $N=1/\kappa^2$ is an identity (Section~\ref{sec:hard}). The cost $C$ plays the role of an ordering field: for finite $C$, exclusion caps every occupation, and the divergence is rounded into a crossover.

\emph{Universality.} Three features of the transition do not depend on the details of the data. First, the critical point is distribution-free: Cover's counting argument~\cite{Cover1965} gives $\alpha_c=2$ for any points in general position with random labels. Second, the margin curve $\kappa(\alpha)$, which Gardner derived for Gaussian patterns, is itself universal: for high-dimensional data with independent non-Gaussian entries, the max-margin classifier has the same asymptotics as for Gaussian data with the same covariance~\cite{MontanariUniversality2023,MontanariSaeed2022}. Third, the exponents are those of a mean-field transition. The problem is convex, so the replica-symmetric calculation behind~\eqref{eq:gardner} is exact, and the interaction acts through the single collective variable $\vw$, as in an infinite-range model. Learning problems that are not convex, such as perceptrons with binary weights, belong to a different class, exhibiting discontinuous transitions and glassy states~\cite{Gyorgyi1990}; convexity is what keeps the SVM phase diagram simple.

\emph{Scaling.} Two scaling statements can be made precise. The first is exact and concerns finite size.

\begin{Proposition}[Finite-size scaling of separability]\label{prop:fss}
Let $n$ points in general position in $\R^d$ carry independent uniformly random labels. The probability that they are separable by a hyperplane through the origin is $P_{\mathrm{sep}}(n,d)=\Pr[\mathrm{Bin}(n-1,\frac12)\le d-1]$. With $\alpha=n/d$ and $d\to\infty$,
\begin{equation}
P_{\mathrm{sep}}\to\Phi\big((2-\alpha)\sqrt{d/2}\big)\qquad\text{for fixed }(2-\alpha)\sqrt d.\label{eq:fss}
\end{equation}
\end{Proposition}

\begin{proof}
Cover's function-counting theorem~\cite{Cover1965} gives $2\sum_{k=0}^{d-1}\binom{n-1}{k}$ separable dichotomies out of $2^n$, which is the stated binomial probability. By the central limit theorem it tends to $\Phi\big((2d-n)/\sqrt n\big)=\Phi\big((2-\alpha)\sqrt{d/\alpha}\big)$, and $\alpha\to2$ in the stated window.
\end{proof}

\begin{figure}[htbp]
\centering
\includegraphics[width=\linewidth]{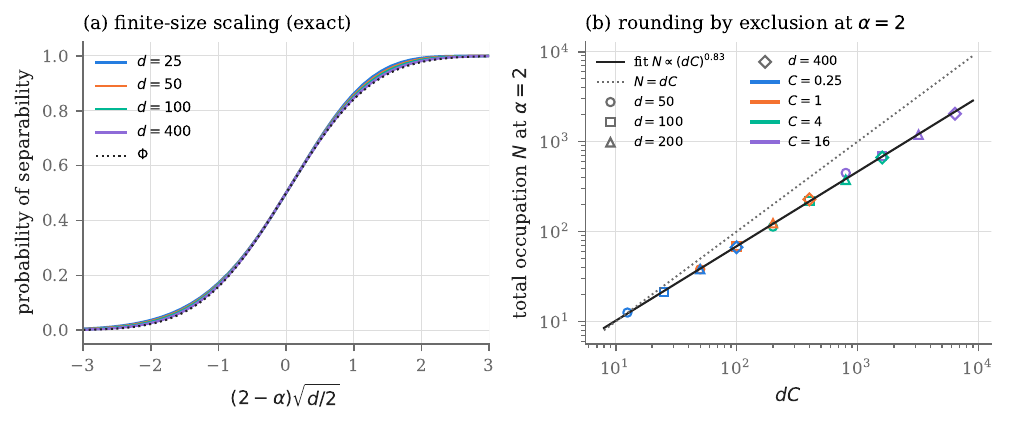}
\caption{Scaling at the separability transition. (\textbf{a}) Exact finite-size scaling (Proposition~\ref{prop:fss}): the probability that $n=\alpha d$ random points are separable, for four dimensions, collapses onto the normal distribution function when plotted against $(2-\alpha)\sqrt{d/2}$. (\textbf{b}) Rounding by exclusion: total occupation of the soft-margin SVM at the critical load $\alpha=2$ (random Gaussian patterns, random labels, no bias). Markers distinguish $d$, colors distinguish $C$; points with the same $dC$ coincide, and all lie close to $N\approx1.5\,(dC)^{0.83}$ (solid), below the naive estimate $N=dC$ (dotted).\label{fig:scaling}}
\end{figure}

The width of the transition therefore shrinks like $d^{-1/2}$, the behavior of a mean-field transition in a system of size $d$, and all curves collapse when plotted against $(2-\alpha)\sqrt{d/2}$ (Figure~\ref{fig:scaling}a).

The same scaling window appears in the Erlang loss system of telephone engineering (Section~\ref{sec:erlang}).

The second statement concerns the rounding by exclusion, and here we report a numerical finding rather than a theorem. Exactly at $\alpha=2$, the hard-margin occupation is infinite, while the soft-margin occupation is finite. A simple argument suggests its size: near capacity, about $d$ points are support vectors, and if each carried the maximal occupation $C$, the total would be $N\approx dC$. We computed $N$ at $\alpha=2$ for $d\in\{50,100,200,400\}$ and $C\in\{0.25,1,4,16\}$ (Figure~\ref{fig:scaling}b; 10 random instances per point, 5 for $d=400$). The number of free support vectors indeed approaches $d$, from $0.85d$ to $0.98d$ as $dC$ grows. Fitting $\ln N$ separately in $\ln d$ and $\ln C$ gives exponents $0.81$ and $0.83$, so the size and the field enter through the single combination $dC$, as in a scaling theory. The dependence is not linear, however: $N\approx1.5\,(dC)^{0.83}$ fits all sixteen points within $17\%$ over $12\le dC\le6400$. The caps therefore bind only partially, and the effective exponent may reflect a true power law or a slowly varying correction; a replica calculation of the soft-margin SVM at capacity, along the lines of~\cite{RisauGusman2001,CohenSompolinsky2022}, would settle the question. Matching this value to the hard-margin divergence locates the crossover at $2-\alpha\sim(dC)^{-0.42}$: closer to the threshold, the system is a Fermi gas rounded by exclusion; farther from it, a Bose gas approaching condensation.

\section{The SVM Among Other Fermi and Bose Systems: Switching Networks and Loss Systems}\label{sec:others}

\subsection{Why the same statistics}\label{sec:same}

The Fermi and Bose descriptions of the SVM rest on counting alone, not on any property of electrons or photons. A system has Fermi statistics when each of its units can hold at most one object: a unit with weight $z$ then contributes a factor $1+z$ to the partition function, and its mean occupation is $z/(1+z)$. It has Bose statistics when a unit can hold any number of objects: the factor is $1+z+z^2+\dots=1/(1-z)$, which exists only for $z<1$ and diverges as $z\to1$. In the SVM, the units are the training points. The cap $\alpha_i\le C$ of the soft margin allows each level to be at most filled, and the hard margin, with no cap, allows any weight on a level. Any other system with the same counting has the same statistics, and many familiar ones do (Table~\ref{tab:analogies}). A parking space or a hotel room holds at most one occupant; a link of a telephone network carries at most one call; an electron orbital holds at most one electron of each spin. A queue with unlimited waiting room, a pool of idle circuits and a mode of the electromagnetic field can hold any number.

\begin{table}[htbp]
\renewcommand{\arraystretch}{1.35}
\caption{The same two statistics in different systems. In each row the left entry has capacity one (Fermi) and the right entry unlimited capacity (Bose).\label{tab:analogies}}
\begin{tabular}{lp{0.36\linewidth}p{0.36\linewidth}}
\toprule
\textbf{System} & \textbf{Capacity one (Fermi)} & \textbf{Unlimited capacity (Bose)}\\
\midrule
SVM & training point, weight capped at $C$ (soft margin) & training point, weight without cap (hard margin)\\
communication networks & a link carries one call & the pool of idle circuits of an exchange\\
everyday & a parking space, a hotel room & a queue with unlimited waiting room\\
physics & an electron orbital (Pauli exclusion) & a photon mode\\
\bottomrule
\end{tabular}
\end{table}

Among all such systems, we take switching networks and the Erlang loss system for three reasons. First, their partition functions are known exactly~\cite{PinskyYemini1984,Pinsky1992}, so every statement can be checked. Second, they contain both cases: networks whose resources obey exclusion and have no transition (Section~\ref{sec:switching}), and a loss system that condenses (Section~\ref{sec:erlang}). Third, their limits of large size raise the same questions that Section~\ref{sec:limit} asks of the SVM: where a transition becomes sharp, and how wide its window is at finite size.

\subsection{Switching networks as Fermi systems}\label{sec:switching}

\begin{figure}[htbp]
\centering
\includegraphics[width=\linewidth]{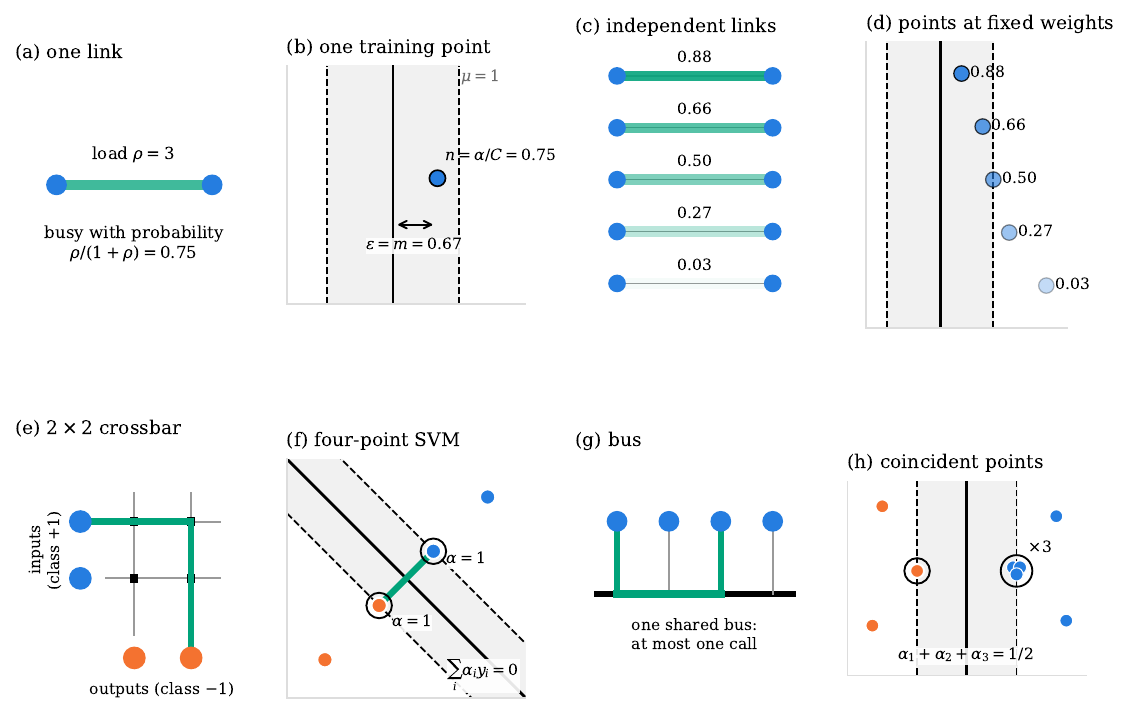}
\caption{Four switches and the SVMs they correspond to; each pair shows the same idea twice. Green marks busy links and active connections; blue and orange mark the classes $+1$ and $-1$. (\textbf{a},\textbf{b}) One link and one training point. A link carries at most one call; with load $\rho=3$ it is busy with probability $\rho/(1+\rho)=0.75$. A training point at fixed weights is a single level with energy equal to its margin, $\varepsilon=m$. At temperature $T=0.3$ the point with $m=0.67$, inside the margin, has occupation $n=\alpha/C=0.75$, because its fugacity is $e^{(\mu-\varepsilon)/T}=3$. Busy is filled, idle is empty, and the rule of at most one call per link is Pauli exclusion: $\alpha_i\le C$. (\textbf{c},\textbf{d}) A non-blocking network and points at fixed weights. Independent links with different loads are independent levels with different energies, $Z=\prod_i(1+\rho_i)$: an ideal Fermi gas. Points inside the margin ($m<1$) are heavily loaded links, nearly always busy; the point on the margin ($m=1$) is busy half the time; points far beyond it are idle links. The numbers are the same in both panels. (\textbf{e},\textbf{f}) A $2\times2$ crossbar and a four-point SVM. Inputs are the class $+1$, outputs the class $-1$, and a connection pairs one input with one output. In the SVM, the bias enforces neutrality, $\sum_i\alpha_iy_i=0$, so support comes in $\pm$ pairs: the closest pair carries the weight $\alpha=1$ each, and the other two points carry none, just as one active connection occupies one input and one output and leaves the rest idle. (\textbf{g},\textbf{h}) A bus and coincident points. A bus carries at most one call at a time, however many processors share it. Three coincident points ($\times3$) on the margin share between them the weight $\alpha=\frac12$ that a single point would carry; the SVM fixes only the sum, not the split (Corollary~\ref{cor:maxent}). Requiring $\sum_{i\in g}\alpha_i\le C$ for such a group is the generalized exclusion of Section~\ref{sec:genexcl}: the group, like the bus, can carry at most one unit.\label{fig:switches}}
\end{figure}

Switching networks obey exclusion and behave as Fermi systems, while the Erlang loss system condenses like a Bose gas (Section~\ref{sec:erlang}). The simplest example is a single link, which carries at most one call at a time: with offered load $\rho$, it has partition function $Z=1+\rho$ and is busy with probability $\rho/(1+\rho)$, the Fermi--Dirac occupation of one level with fugacity $\rho=e^{(\mu-\varepsilon)/T}$. The rule of at most one call per link is Pauli exclusion, and it is the cap $\alpha_i\le C$ on the weight of a training point. In the model of~\cite{Yemini1983,PinskyYemini1984}, agents request a shared interconnection network at exponentially distributed times, hold it for exponentially distributed periods, and are rejected when the resources they need are busy. With load $\rho$ per agent the equilibrium probability of a set $A$ of simultaneous transmissions is $\rho^{|A|}/Z$ when $A$ is admissible and zero otherwise, with partition function
\begin{equation}
Z(\rho)=\sum_{i\ge0}a_i\,\rho^{i},\label{eq:Zswitch}
\end{equation}
where $a_i$ is the number of admissible configurations of $i$ transmissions. The load is a fugacity: $\rho=0$ corresponds to zero temperature and $\rho=1$ to infinite temperature, when all admissible configurations are equally likely~\cite{PinskyYemini1984}. The throughput is the mean particle number $\rho\,d\ln Z/d\rho$, and the blocking rate is the pressure, as in Section~\ref{sec:energy}. Figure~\ref{fig:switches} shows a single link and three of the eight networks analyzed in~\cite{PinskyYemini1984}, the non-blocking network, the crossbar and the bus, each next to the SVM it corresponds to. Table~\ref{tab:switches} lists the partition functions of all eight; drawings of the remaining five (the linear array, the circuit-switched array, the ring, the binary tree and the permutation network) are in the code repository. We verified every coefficient $a_i$ by enumerating the admissible configurations of each network ($n=8$, $m=4$).

\begin{table}[htbp]
\renewcommand{\arraystretch}{1.35}
\caption{Switching networks~\cite{PinskyYemini1984} and the Erlang loss system~\cite{Pinsky1992} as Fermi and Bose systems, and the SVM each corresponds to. $a_i$ is the number of admissible configurations with $i$ transmissions, $Z$ the partition function~\eqref{eq:Zswitch}; $n$ processors, $m$ inputs and $m$ outputs, $P_m$ and $L_m$ the Legendre and Laguerre polynomials. The large-network limit is the throughput per node (per input for the crossbar and the permutation network; fraction of busy circuits for the Erlang system) as $n,m,N\to\infty$ at fixed load, except for the permutation network, where the load must scale as $\rho=c/m$. For the ring the coefficients are $a_0=1$ and $a_i=2\binom n{2i}$ for $i\ge1$.\label{tab:switches}}
\footnotesize
\begin{tabular}{llllp{0.33\linewidth}}
\toprule
\textbf{Network} & $\bm{a_i}$ & $\bm Z$ & \textbf{Large-network limit} & \textbf{SVM counterpart}\\
\midrule
non-blocking & $\binom ni$ & $(1+\rho)^n$ & $\rho/(1+\rho)$ & points at fixed weights: independent levels (Figure~\ref{fig:switches}c,d)\\
bus & $1,\ n$ & $1+n\rho$ & $0$ (total $\to1$) & coincident points sharing one budget (Figure~\ref{fig:switches}g,h)\\
linear array & matchings & $Z_{n+1}=Z_n+\rho Z_{n-1}$ & $2\rho/\big[\sqrt{1+4\rho}\,(1+\sqrt{1+4\rho})\big]$ & a contrast: short-range exclusion in one dimension has no transition, whereas $\vw$ couples all training points\\
circuit-switched array & $\binom n{2i}$ & $\frac12\big[(1+\sqrt\rho)^n+(1-\sqrt\rho)^n\big]$ & $\sqrt\rho/\big[2(1+\sqrt\rho)\big]$ & support in $\pm$ pairs: the bias imposes $\sum_iy_i\alpha_i=0$\\
ring & $2\binom n{2i}$ & $(1+\sqrt\rho)^n+(1-\sqrt\rho)^n-1$ & as circuit-switched & as circuit-switched\\
binary tree & $\binom n{2i}$ & as circuit-switched & as circuit-switched & same counting as circuit-switched; natural kernel: shared ancestors~\eqref{eq:treekernel}\\
crossbar & $\binom mi^2$ & $(1-\rho)^mP_m\big(\frac{1+\rho}{1-\rho}\big)$ & $\sqrt\rho/(1+\sqrt\rho)$ & two-class SVM with neutrality (Figure~\ref{fig:switches}e,f)\\
permutation network & $\binom mi^2i!$ & $m!\,\rho^mL_m(-1/\rho)$ & $x=c(1-x)^2$, $\rho=c/m$ & any $+$ point may pair with any $-$ point; a limit only at scaled load, as at fixed $\alpha=n/d$\\
\midrule
Erlang loss system & $\rho^n/n!$ & $\sum_{n\le N}\rho^n/n!$ & $\min(\rho/N,1)$ & hard-margin SVM: the margin width is the spare capacity (Figure~\ref{fig:erlang_model}c,d)\\
\bottomrule
\end{tabular}
\end{table}

\emph{Exclusion and the absence of transitions.} In every network a resource (a link, a processor, a switch or a crosspoint) carries at most one transmission, which is the exclusion of Section~\ref{sec:fermisite} applied to resources rather than to training points. The consequence is the one found for the soft margin in Section~\ref{sec:phase}: all zeros of $Z(\rho)$ lie on the negative real axis, so no network has a singularity at positive load, however large it is. For the linear array, this is the theorem of Heilmann and Lieb on monomer--dimer systems~\cite{HeilmannLieb1972}, whose zeros accumulate at $\rho=-\frac14$, away from the physical axis; for the crossbar and the permutation network it follows from the reality of the zeros of the Legendre and Laguerre polynomials; we confirmed it numerically for all eight networks with $n=24$. A one-dimensional system with short-range exclusion cannot order. The SVM interaction acts on every point through $\vw$, as in a mean-field model, and this is why the separability threshold is a true critical point. At $\rho=1$, infinite temperature, the non-blocking network and the crossbar are half filled, with throughput $\frac12$ per node or input, as the smoothed SVM is at $T\to\infty$, where every occupation is $\frac12$.

\emph{Pairing and neutrality.} In the circuit-switched array, the ring and the tree a transmission has two ends, and choosing $2i$ processors fixes the $i$ transmissions~\cite{PinskyYemini1984}. With $\Xi(z)=(1+z)^n$, the partition function is $Z=\frac12[\Xi(\sqrt\rho)+\Xi(-\sqrt\rho)]$: a Fermi gas with fugacity $\sqrt\rho$ per endpoint, projected onto an even number of particles. The crossbar is the clearest case. Its partition function is the constant term in $z$ of $(1+\sqrt\rho\,z)^m(1+\sqrt\rho/z)^m$, the neutral sector of a two-component Fermi gas in which each input carries charge $+1$ and each output charge $-1$. This is the soft-margin SVM with all levels equal: the classes are the two components, a connection is a pair of opposite charges, and the projection onto the neutral sector serves as the bias. The smallest case, a $1\times1$ crossbar, is an SVM with one point in each class: neutrality forces the two weights to be equal, so the points carry support together, just as a connection occupies an input and an output together. Two networks with different layouts but the same counting, the array and the tree, have the same thermodynamics, just as two data sets with the same kernel matrix have the same SVM.

\subsection{A kernel for the binary tree}\label{sec:treekernel}

The tree network has a natural counterpart in SVM kernels, with kernels serving as force laws (Section~\ref{sec:kernels}). Place the training points at the leaves of the tree and let
\begin{equation}
K(i,j)=\bigl|\operatorname{anc}(i)\cap\operatorname{anc}(j)\bigr|,\label{eq:treekernel}
\end{equation}
the number of tree nodes that are ancestors of both $i$ and $j$, counting the root, and counting the leaf itself when $i=j$. For the tree with eight leaves of the network in~\cite{PinskyYemini1984}, $K(i,i)=4$ (the root, two internal levels and the leaf), $K=3$ for siblings, $K=2$ for leaves that share only a node of the first level, and $K=1$ for leaves in opposite halves of the tree, which share only the root. This is a valid kernel. Its feature map $\phi(i)$ is the $0/1$ indicator vector, over the nodes of the tree, of the path from the root down to leaf $i$, so that $K(i,j)=\phi(i)\cdot\phi(j)$ and the Gram matrix is positive semidefinite. Equivalently, for a tree of depth $\ell$, $K(i,j)=\ell+1-d_{\mathrm{tree}}(i,j)/2$, where $d_{\mathrm{tree}}$ is the length of the path between the leaves. Kernels built from the tree distance in other ways, such as $e^{-t\,d_{\mathrm{tree}}}$, are also valid for every $t>0$, because tree metrics embed in $L^1$. The SVM with this kernel is a hierarchical classifier. The weight vector $\vw=\sum_iq_i\phi(i)$ places one number on each node of the tree, and the score of a point is the sum of the weights along its path from the root: coarse decisions near the root, finer ones near the leaves.

\begin{figure}[htbp]
\centering
\includegraphics[width=\linewidth]{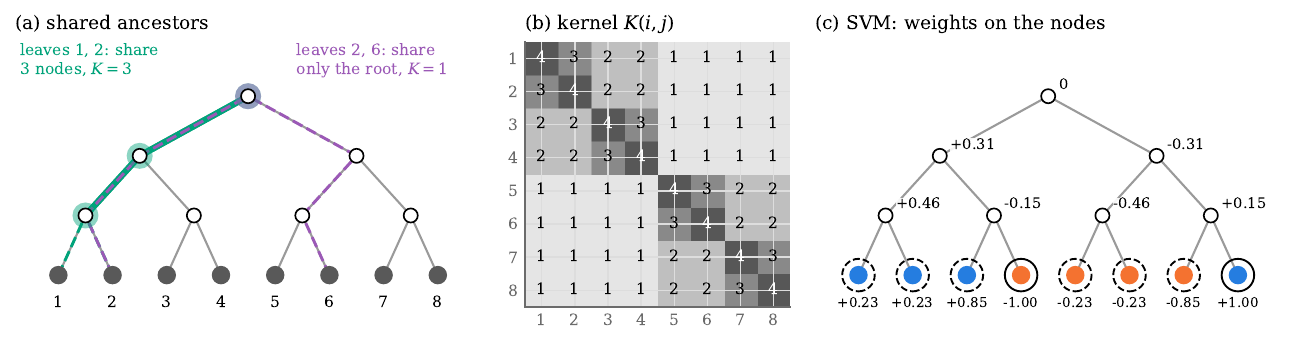}
\caption{The ancestor kernel~\eqref{eq:treekernel} on a binary tree with eight leaves. (\textbf{a}) Shared ancestors. Leaves $1$ and $2$ are siblings and share three nodes (green), so $K(1,2)=3$; leaves $2$ and $6$ lie in opposite halves of the tree and share only the root (purple), so $K(2,6)=1$. In the tree network, the same overlap decides whether two transmissions interfere. (\textbf{b}) The kernel matrix. Its nested blocks follow the tree: $4$ on the diagonal, $3$ within a pair of siblings, $2$ within a half, and $1$ across the halves. Points in the same small subtree interact strongly; points in opposite halves interact only through the root. (\textbf{c}) A soft-margin SVM ($C=1$) trained with this kernel, with labels $+1$ (blue) and $-1$ (orange). The left half is mostly $+1$ and the right half mostly $-1$, each with one exception (leaves $4$ and $8$). The weight vector places one number on each node, $w_v=\sum_{i\text{ below }v}q_i$, and the score of a leaf is the sum of the weights along its path from the root, plus $b=0$. The first-level nodes carry the coarse decision ($+0.31$ on the left, $-0.31$ on the right); deeper nodes refine it, and the two exceptions are corrected at the leaves ($-1.00$ and $+1.00$). The exceptions carry the full weight $\alpha=C$ (solid circles, filled levels); the other six leaves lie on the margin with $0<\alpha<C$ (dashed circles). Every leaf is classified correctly.\label{fig:treekernel}}
\end{figure}

The kernel also mirrors the network's interference. In the tree network two transmissions interfere when their paths share a switch; in the SVM with kernel~\eqref{eq:treekernel} two points interact through $K(i,j)$, the number of nodes their paths to the root share. In both cases, the strength of the coupling is set by how much of the tree two elements have in common. Points in the same small subtree are strongly coupled; charges of the same label repel there, which is why nearly coincident points split their support (Figure~\ref{fig:switches}h). Points in opposite halves of the tree interact only through the root, the one node they share, which then plays the role that the bias plays for the clusters of Section~\ref{sec:cutset}. The correspondence is not exact: the exclusion of the network is a hard rule, while the kernel gives a smooth interaction energy. We checked numerically that the Gram matrices of~\eqref{eq:treekernel} and of $e^{-t\,d_{\mathrm{tree}}}$ ($t=0.1$, $0.5$, $1$, $3$) on the eight leaves are positive definite, and that $K=4-d_{\mathrm{tree}}/2$. Figure~\ref{fig:treekernel} shows the kernel and an SVM trained with it.

\subsection{Large networks}\label{sec:largenets}

The fourth column of Table~\ref{tab:switches} gives the throughput per node of large networks; each limit agrees with the exact sums for networks of $50$, $500$ and $5000$ nodes (code repository), and all are analytic for $\rho>0$, as the location of the zeros requires. Two features bear on the SVM. First, global constraints disappear from local occupations. The throughput per input of the crossbar tends to $\sqrt\rho/(1+\sqrt\rho)$, the occupation of a free Fermi gas with fugacity $\sqrt\rho$ ($0.4133$ at $m=50$ and $0.4142$ at $m=5000$, for $\rho=\frac12$): requiring every connection to pair an input with an output fixes one global variable and leaves individual sites unchanged. This is the equivalence of ensembles of Section~\ref{sec:ensembles}, and in a large training set the bias and the constraint $\sum_iy_i\alpha_i=0$ likewise fix the chemical potential without changing the statistics of individual points. Second, networks in which every element interacts with every other have a limit only after the load is scaled with their size. In the permutation network the $i!$ pairings dominate, and the throughput per input tends to one at fixed $\rho$ but has a proper limit, the root of $x=c(1-x)^2$, when $\rho=c/m$; the Erlang system needs $\rho\propto N$ in the same way. This is the Kac prescription of mean-field models, and it is the scaling under which the SVM has a thermodynamic limit: $n$ and $d$ grow together at fixed $\alpha=n/d$ (Section~\ref{sec:limit}), which keeps the free energy extensive although every point interacts with every other through $\vw$.

\subsection{The Erlang Loss System as Bose Condensation}\label{sec:erlang}

\begin{figure}[htbp]
\centering
\includegraphics[width=\linewidth]{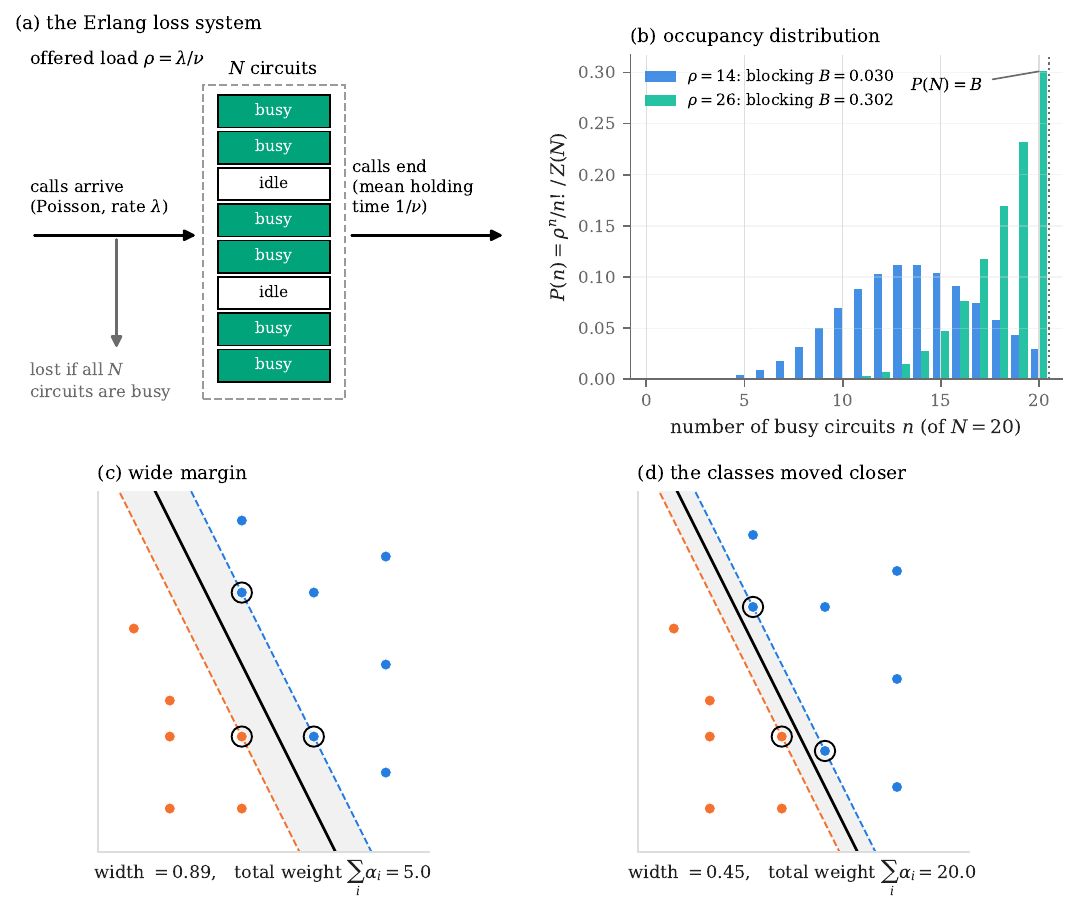}
\caption{The Erlang loss system and the hard-margin SVM, two Bose systems. (\textbf{a}) Calls arrive at rate $\lambda$, occupy one of $N$ circuits for a holding time of mean $1/\nu$, and are lost if all circuits are busy; the offered load is $\rho=\lambda/\nu$. (\textbf{b}) The equilibrium number of busy circuits follows the truncated Poisson distribution~\eqref{eq:erlangP}, shown for $N=20$. In underload ($\rho=14$), the distribution is a Poisson bump well inside the capacity; many circuits are idle, and only $3\%$ of calls are lost. In overload ($\rho=26$), the mass piles up against the capacity $n=N$; few circuits are idle, and the probability $P(N)$ that all circuits are busy, which is the blocking probability $B$, rises to $30\%$. (\textbf{c}) The hard-margin SVM of Example~\ref{ex:hard}: width $0.89$, total weight $\sum_i\alpha_i=5$ on the three support vectors (circled). (\textbf{d}) The same data, with the class $+1$ moved closer: the width halves to $0.45$ and the total weight quadruples to $20$, carried by the same three points. The width of the margin plays the role of the spare capacity of the exchange: as it closes, the weight on the support vectors grows without bound, the condensation of the hard-margin SVM (Section~\ref{sec:hard}).\label{fig:erlang_model}}
\end{figure}

The switching networks of Section~\ref{sec:switching} obey exclusion; the Erlang loss system is the corresponding Bose system. It is the oldest model of a telephone exchange (Figure~\ref{fig:erlang_model}a). It has $N$ circuits. Calls arrive as a Poisson stream of rate $\lambda$; a call that finds a free circuit occupies it for an exponentially distributed holding time of mean $1/\nu$, and a call that finds all $N$ circuits busy is lost. The offered load $\rho=\lambda/\nu$ is the mean number of calls that would be in progress if no call were ever lost. In equilibrium, the number $n$ of busy circuits has the truncated Poisson distribution
\begin{equation}
P(n)=\frac{\rho^n/n!}{Z(N)},\quad n=0,1,\dots,N,\qquad Z(N)=\sum_{k=0}^{N}\frac{\rho^k}{k!},\label{eq:erlangP}
\end{equation}
and an arriving call is lost with probability $B(N,\rho)=P(N)$, the Erlang loss formula (Figure~\ref{fig:erlang_model}b). In the language of this paper, $Z(N)$ is a canonical partition function: the $N$ circuits are divided into $n$ busy and $N-n$ idle ones, each busy circuit carries the weight $\rho$, and the busy circuits are counted as indistinguishable, which gives the factor $1/n!$. The grand partition function is the generating function over the number of circuits, with fugacity $t$~\cite{Pinsky1992}:
\begin{equation}
G(t)=\sum_{N\ge0}Z(N)\,t^N=\sum_{n\ge0}\frac{\rho^n}{n!}\sum_{N\ge n}t^N=\sum_{n\ge0}\frac{(\rho t)^n}{n!}\cdot\frac{1}{1-t}=\frac{e^{\rho t}}{1-t},\qquad|t|<1.\label{eq:erlangG}
\end{equation}
Each factor has a physical meaning. The factor $e^{\rho t}$ is a classical (Maxwell--Boltzmann) gas of busy circuits. The factor $1/(1-t)=\sum_{k\ge0}t^k$ is a single Bose level of zero energy, which can hold any number $k=N-n$ of idle circuits. On the classification side the corresponding Bose system is the hard-margin SVM (Figure~\ref{fig:erlang_model}c,d). Both are controlled by a gap that closes at a threshold: the spare capacity $N-\rho$ of the exchange, and the width of the margin. When the classes of Example~\ref{ex:hard} are moved closer so that the width halves, the total weight on the support vectors, $\sum_i\alpha_i=\|\vw\|^2=4/(\text{width})^2$, quadruples from $5$ to $20$, and it diverges as the width closes (Section~\ref{sec:hard}), just as the exchange changes character when its spare capacity is used up.

How the properties of an exchange of fixed size $N$ follow from $G$ is worth spelling out, since it is the same passage between the grand-canonical and the canonical ensembles that relates the $C$-SVM to the $\nu$-SVM (Section~\ref{sec:ensembles}). The mean number of busy circuits, the carried load, plays the role of the energy. Since $\partial Z(N)/\partial\rho=Z(N-1)$, it is the logarithmic derivative
\begin{equation}
\langle n\rangle_N=\rho\,\frac{\partial\ln Z(N)}{\partial\rho}=\rho\,\frac{Z(N-1)}{Z(N)}=\rho\,\big[1-B(N,\rho)\big].\label{eq:erlangcarried}
\end{equation}
The truncated sums in $Z(N)$ make such expressions awkward for large $N$, while $G(t)$ has the closed form~\eqref{eq:erlangG}. We therefore apply the ensemble averaging of Section~\ref{sec:ensembles} and replace the fixed size by a random size $\xi$ with
\begin{equation}
P_t(\xi=n)=\frac{Z(n)\,t^n}{G(t)},\qquad n=0,1,2,\dots,\quad 0<t<1.\label{eq:erlangxi}
\end{equation}
With $G$ from~\eqref{eq:erlangG}, the fugacity condition~\eqref{eq:fugacity}, $E_s[\xi]=s\,\partial\ln G/\partial t|_{t=s}=N$, becomes
\begin{equation}
\frac{s}{1-s}+\rho s=N.\label{eq:erlangsaddle}
\end{equation}
This is the number equation of a Bose gas: $\rho s$ busy circuits in the classical part and $s/(1-s)$ idle circuits in the Bose level. Geometrically, $s$ is the saddle point of the contour integral $Z(N)=\frac{1}{2\pi i}\oint G(t)\,t^{-N-1}\,dt$~\cite{Pinsky1992}, to leading order in $N$, and it makes the bound $Z(N)\le G(t)/t^N$ tightest.

\begin{figure}[htbp]
\centering
\includegraphics[width=\linewidth]{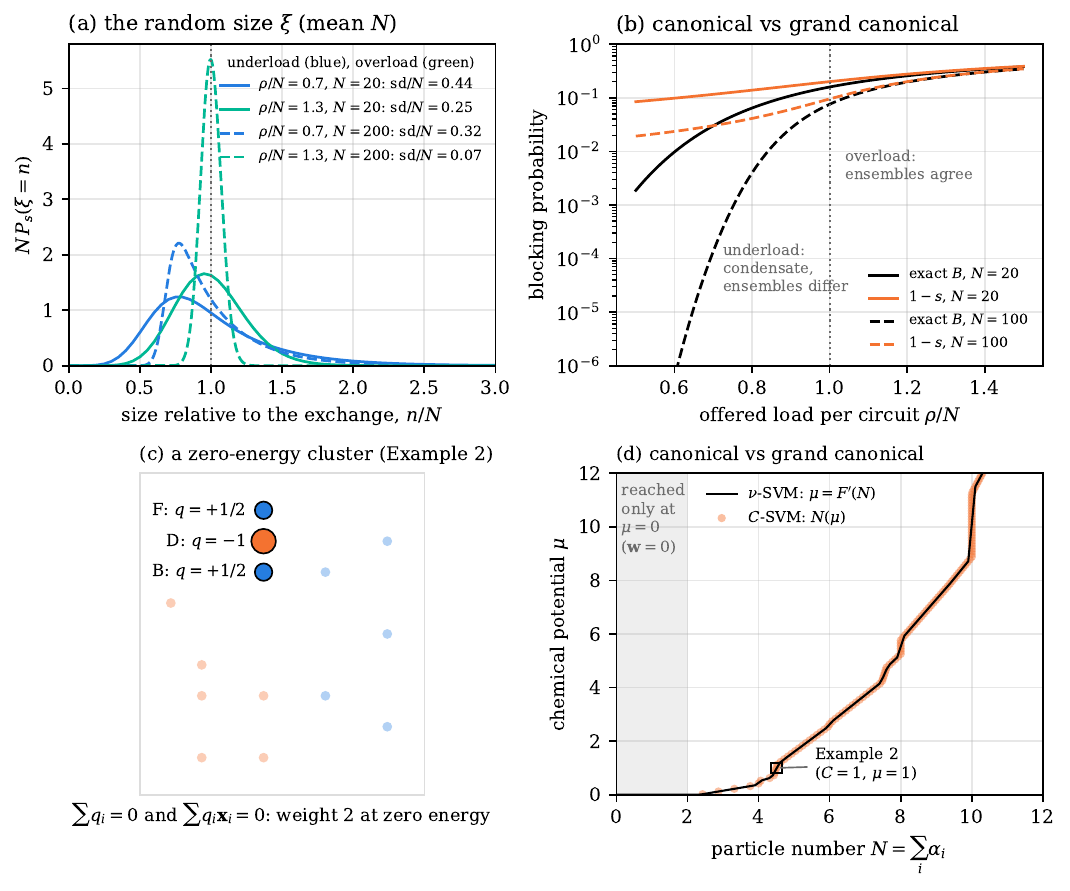}
\caption{Canonical and grand-canonical descriptions of the Erlang system (top) and of the SVM (bottom). (\textbf{a}) The distribution~\eqref{eq:erlangxi} of the random size $\xi$, with the fugacity $s$ chosen by~\eqref{eq:erlangsaddle} so that its mean is $N$, plotted against $n/N$. In overload (green, $\rho/N=1.3$) it narrows as $N$ grows, with standard deviation $0.25N$ at $N=20$ and $0.07N$ at $N=200$, so averages over $\xi$ approach those of the exchange of size $N$. In underload (blue, $\rho/N=0.7$) the zero-energy level of idle circuits gives it a long tail, and its standard deviation stays a fixed fraction of $N$ ($0.44N$ and $0.32N$, tending to $(1-\rho/N)N$): the two ensembles remain different however large the system. (\textbf{b}) The exact blocking probability $B(N,\rho)$ (black) and its grand-canonical estimate $1-s$ (orange) for $N=20$ (solid) and $N=100$ (dashed). They agree in overload; in underload, the exact blocking is exponentially small, while the estimate is not, and the gap grows with $N$. (\textbf{c}) The SVM counterpart of the zero-energy level: in the data of Example~\ref{ex:soft} the points $B$, $D$, $F$ carry charges $q=+\frac12,-1,+\frac12$ with zero total charge and zero dipole moment, so total weight $\sum_i\alpha_i=2$ can be placed on them without creating any $\vw$. (\textbf{d}) Chemical potential against particle number for the same data, with $C=1$. The black curve is the canonical description, the $\nu$-SVM at fixed $N$, with $\mu=F'(N)$; the orange points are the grand-canonical description, the $C$-SVM at fixed $\mu$. The two coincide wherever $F$ is strictly convex. On the flat piece $F=0$ for $N\le2$ (shaded) the canonical solutions have $\vw=0$ and are reached by no $\mu>0$: these are the $\nu$-SVMs with $\nu\le2/(nC)=1/7$, which return the trivial classifier. At the kinks of $F$ at $N=8$ and $N=10$, a whole range of $\mu$ gives the same $N$. The square is the soft-margin SVM of Example~\ref{ex:soft}, with $N=4.5$ at $\mu=1$.\label{fig:ensembles}}
\end{figure}

Averages for the exchange of size $N$ are then approximated by averages over $\xi$, $f(N)\approx E_s[f(\xi)]$. For the carried load~\eqref{eq:erlangcarried} the canonical partition functions cancel:
\[
E_s\Big[\rho\,\frac{\partial\ln Z(\xi)}{\partial\rho}\Big]=\sum_{n\ge0}\frac{\rho}{Z(n)}\,\frac{\partial Z(n)}{\partial\rho}\cdot\frac{Z(n)\,s^n}{G(s)}=\frac{\rho}{G(s)}\,\frac{\partial G(s)}{\partial\rho}=\rho s,
\]
so the carried load is approximately $\rho s$, the blocking probability approximately $1-s$, and the number of idle circuits approximately $N-\rho s=s/(1-s)$. As noted in Section~\ref{sec:ensembles}, the approximation is controlled by the fluctuations of $\xi$, here $\operatorname{Var}_s(\xi)=s/(1-s)^2+\rho s$. In overload, $\rho>N$, the fugacity $s\approx N/\rho$ stays away from $1$, the relative fluctuation is of order $N^{-1/2}$, and the ensembles agree: for $N=20$ and $\rho=26$ the estimate $1-s=0.31$ is close to the exact blocking $0.30$, and for $N=100$, $\rho=120$ it gives $0.200$ against $0.196$. In underload, the Bose term dominates; the standard deviation of $\xi$ is about $N-\rho$, of the same order as $N$, and the ensembles differ: for $N=20$ and $\rho=14$ the estimate $1-s=0.12$ is four times the exact $0.03$. This is the familiar failure of the grand-canonical ensemble for a Bose condensate, whose occupation fluctuates as much as its mean~\cite{Pathria1996}; in the condensed phase $Z(N)$ is dominated by the pole at $t=1$ and tends to $e^\rho$. Figure~\ref{fig:ensembles} shows both regimes, next to the same comparison for the SVM, where the $C$-SVM and the $\nu$-SVM are the two ensembles (Section~\ref{sec:ensembles}) and a neutral cluster of zero energy plays the role of the idle level.

\begin{figure}[htbp]
\centering
\includegraphics[width=\linewidth]{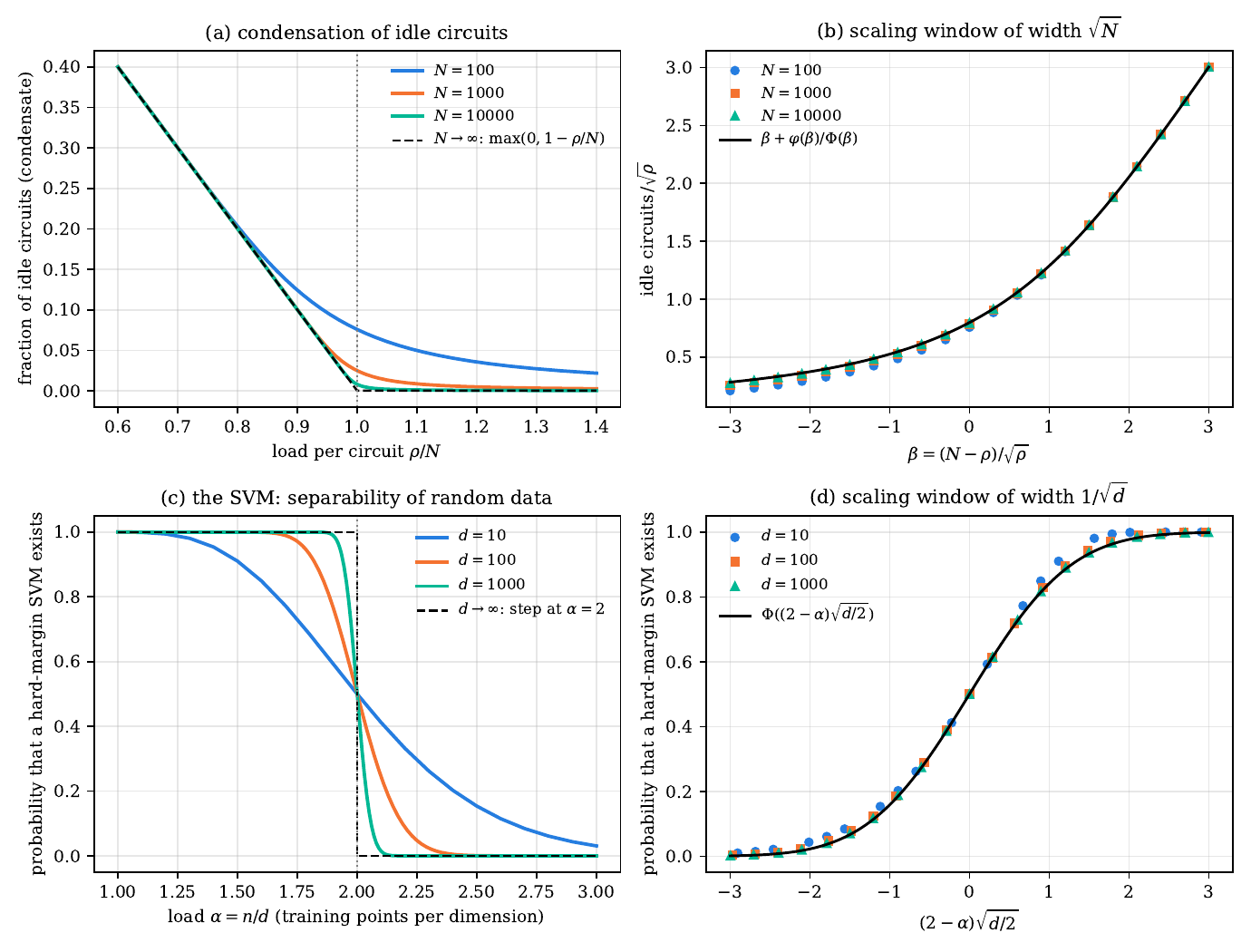}
\caption{The Erlang loss system and the hard-margin SVM: a sharp transition only in large systems. (\textbf{a}) Fraction of idle circuits, the condensate, against the load per circuit, for $N=100$, $1000$ and $10000$ circuits. As $N$ grows, the curves approach $\max(0,1-\rho/N)$, with a kink at $\rho=N$: in underload, a macroscopic fraction of circuits is idle, and blocking is negligible; in overload, the condensate is gone. (\textbf{b}) The rounding of the kink: the number of idle circuits divided by $\sqrt\rho$, plotted against $\beta=(N-\rho)/\sqrt\rho$, collapses onto $\beta+\varphi(\beta)/\Phi(\beta)$ for all $N$. (\textbf{c}) The SVM counterpart: the probability that $n=\alpha d$ random points in $d$ dimensions with random labels are linearly separable, so that a hard-margin SVM exists, for $d=10$, $100$ and $1000$. As $d$ grows, the curves approach a step at the capacity $\alpha=2$, the analog of the kink at $\rho=N$. (\textbf{d}) The rounding of the step: plotted against $(2-\alpha)\sqrt{d/2}$, the counterpart of $\beta$, the curves collapse onto the normal distribution function $\Phi$ (Proposition~\ref{prop:fss}). In both systems, the transition is sharp only in the limit of large systems, and its finite-size window comes from the central limit theorem.\label{fig:erlang}}
\end{figure}

In the limit of large size, the two phases separate sharply. In underload, $\rho<N$, the saddle point is pushed onto the pole at $t=1$ as $N\to\infty$ and a macroscopic fraction $1-\rho/N$ of circuits is idle: the condensate. Blocking is then exponentially small. In overload, $\rho>N$, the saddle point stays at $s\approx N/\rho<1$, the condensate disappears, and the blocking probability tends to $1-N/\rho$ (Figure~\ref{fig:erlang}a). At finite size, the kink is rounded over a window of width $\sqrt N$. Writing $N=\rho+\beta\sqrt\rho$, the blocking probability behaves as $\varphi(\beta)/[\sqrt\rho\,\Phi(\beta)]$~\cite{Jagerman1974}, so the number of idle circuits divided by $\sqrt\rho$ tends to $\beta+\varphi(\beta)/\Phi(\beta)$, a function of the scaling variable $\beta$ of the many-server heavy-traffic regime~\cite{HalfinWhitt1981} alone (Figure~\ref{fig:erlang}b). Exactly at $\rho=N$ the idle fraction times $\sqrt N$ is $0.757$, $0.785$ and $0.794$ for $N=10^2$, $10^3$ and $10^4$, approaching $\varphi(0)/\Phi(0)=0.798$. The construction extends to the multi-facility models of Section~\ref{sec:genexcl}. With one fugacity $t_i$ for each facility, the product form~\cite{Kelly1986} gives
\begin{equation}
G(\bm t)=\prod_i\frac{1}{1-t_i}\,\exp\Big(\sum_r\rho_r\prod_jt_j^{a_{jr}}\Big),\label{eq:Gmulti}
\end{equation}
so that the idle servers of each facility occupy their own Bose level: a multi-facility loss network is a multi-component Bose gas. At the saddle point $\bm s$, an activity of type $r$ is accepted with probability $\prod_js_j^{a_{jr}}$, the product of the availabilities of the facilities it uses: once the fugacities are fixed, the facilities are independent. This is the grand-canonical treatment of a cut-set described in Section~\ref{sec:cutset}, and it becomes exact in the limit of large networks, where blocking probabilities take this product form~\cite{Kelly1986}.

This is the counterpart of Proposition~\ref{prop:fss}: $\beta$ plays the role of $(2-\alpha)\sqrt{d/2}$, and in both cases the window comes from the central limit theorem, applied to the number of busy circuits in one case and to the binomial count of Cover's theorem in the other. The mechanism is also the same as for the hard margin: condensation occurs when the saddle point, or the physical fugacity, reaches the pole of a bosonic factor, and in the SVM the distance from the pole is the margin. One difference is instructive. In the Erlang system, the condensate exists on the underloaded side and disappears at the threshold; in the hard-margin SVM, the total occupation diverges as the threshold is approached from the separable side. A small switch and a small data set show smooth curves; a large switch and a large data set show a sharp transition.

\subsection{A Three-Way Dictionary}\label{sec:dictionary}

The correspondences established so far are spread over several tables, each next to the result that justifies it. Table~\ref{tab:dictionary} collects the main ones in a single place, with the SVM, the physical system, and the interconnection network or loss system side by side. The last column indicates the table or section from which each row is derived; the dictionary adds no new claims. Two rows have no exact counterpart. A network has no temperature separate from its load: the load $\rho$ is a fugacity that combines the two. A network also has no energy for an individual call, so the energy of a level corresponds to the load offered to a route.

\begin{table}[htbp]
\renewcommand{\arraystretch}{1.35}
\caption{A three-way dictionary: the SVM, the physical system, and interconnection networks and the Erlang loss system. The last column points to where each row is derived.\label{tab:dictionary}}
\small
\begin{tabular}{p{0.25\linewidth}p{0.25\linewidth}p{0.25\linewidth}l}
\toprule
\textbf{SVM} & \textbf{Physical system} & \textbf{Interconnection network / loss system} & \textbf{Where}\\
\midrule
training point & single-particle level (site) & link, or input--output circuit & Table~\ref{tab:levels}, Section~\ref{sec:switching}\\
functional margin $y_if(\vx_i)$ & level energy $\varepsilon_i$ & load of a route, $\ln\rho_i=(\mu-\varepsilon_i)/T$ & Table~\ref{tab:levels}, Section~\ref{sec:ensembles}\\
margin target $1$ & chemical potential $\mu$ & fugacity $t=e^{\mu/T}$ of the generating function $G(t)$ & Section~\ref{sec:ensembles}, eq.~\eqref{eq:erlangG}\\
smoothing parameter $T$ & temperature & no separate counterpart: $\rho\to0$ is $T\to0$, $\rho=1$ is $T\to\infty$ & Section~\ref{sec:switching}\\
weight $\alpha_i/C$ & occupation $n_i$ & link busy ($0$ or $1$) & Table~\ref{tab:levels}\\
cap $C$ (soft margin) & Pauli exclusion (Fermi) & one call per link & Table~\ref{tab:pauli}, Section~\ref{sec:switching}\\
no cap (hard margin) & unlimited occupation (Bose) & the pool of idle circuits (Erlang) & Table~\ref{tab:analogies}, Section~\ref{sec:erlang}\\
total support $\sum_i\alpha_i$ & particle number $N$ & concurrent calls (carried load) & eq.~\eqref{eq:erlangcarried}\\
constraint $\sum_iy_i\alpha_i=0$ & charge neutrality & each connection occupies an input and an output & Table~\ref{tab:charges}, Figure~\ref{fig:switches}\\
number of training points $n$ & volume & size of the network & Table~\ref{tab:thermo}\\
objective per training point & pressure & $\ln Z$ per node & Table~\ref{tab:thermo}\\
support per training point & density & throughput per node & Table~\ref{tab:thermo}, Section~\ref{sec:largenets}\\
$C$-SVM\,/\,$\nu$-SVM & grand canonical\,/\,canonical ensemble & $G(t)$\,/\,$Z(N)$ at fixed size & Table~\ref{tab:ensembles}, Section~\ref{sec:erlang}\\
separability threshold $\alpha=2$ & onset of Bose--Einstein condensation & critical load $\rho=N$ & Figure~\ref{fig:erlang}\\
\bottomrule
\end{tabular}
\end{table}

\section{The Iris Data: Bose and Fermi Systems in Practice}\label{sec:iris}

The two worked examples in Section~\ref{sec:examples} were constructed with simple numbers. We now apply the same reading to a real and widely known data set, Fisher's Iris data~\cite{Fisher1936,Anderson1935}. It is small enough to be shown in full, it contains both separable and inseparable pairs of classes, and it therefore exhibits the Bose and the Fermi system side by side.

A practical remark is in order. The SVM is not invariant under a rescaling of the features, since the margin is measured in the units of $\vx$, and in applications the features are standardized before training, as in the breast-cancer experiment of Section~\ref{sec:numerics}. Here we keep the original units: all four Iris features are lengths in centimeters of comparable size, the solutions remain meaningful, and the figures can be read directly in the units of the measurements.

\subsection{The data}

\begin{figure}[htbp]
\centering
\begin{minipage}[t]{0.31\textwidth}\centering
\IfFileExists{figures/iris_setosa.jpg}{\includegraphics[width=\linewidth,height=4.2cm,keepaspectratio]{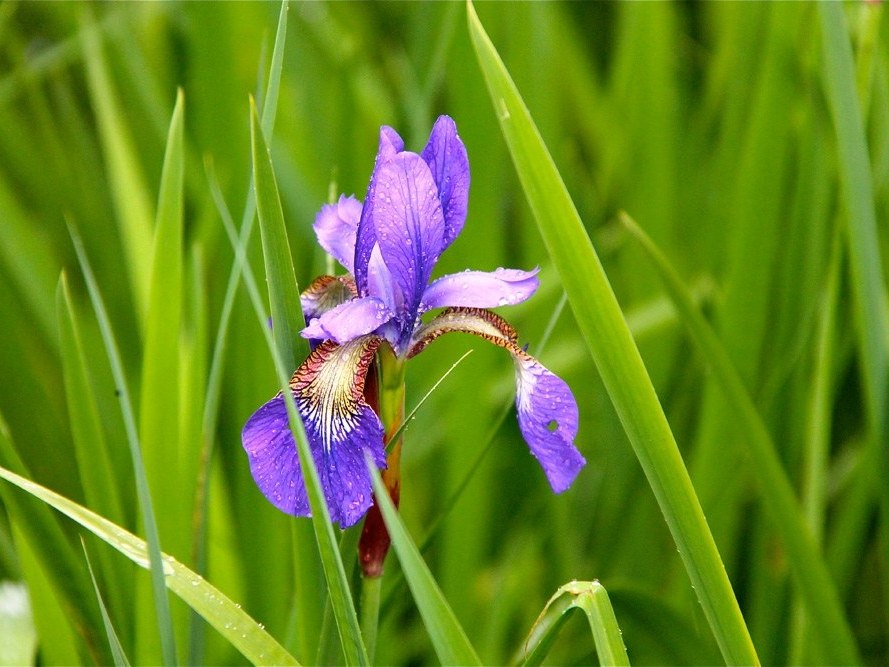}}{\fbox{\parbox[c][3.6cm][c]{0.85\linewidth}{\centering\footnotesize photograph}}}\\[2pt]\small\emph{Iris setosa}
\end{minipage}\hfill
\begin{minipage}[t]{0.31\textwidth}\centering
\IfFileExists{figures/iris_versicolor.jpg}{\includegraphics[width=\linewidth,height=4.2cm,keepaspectratio]{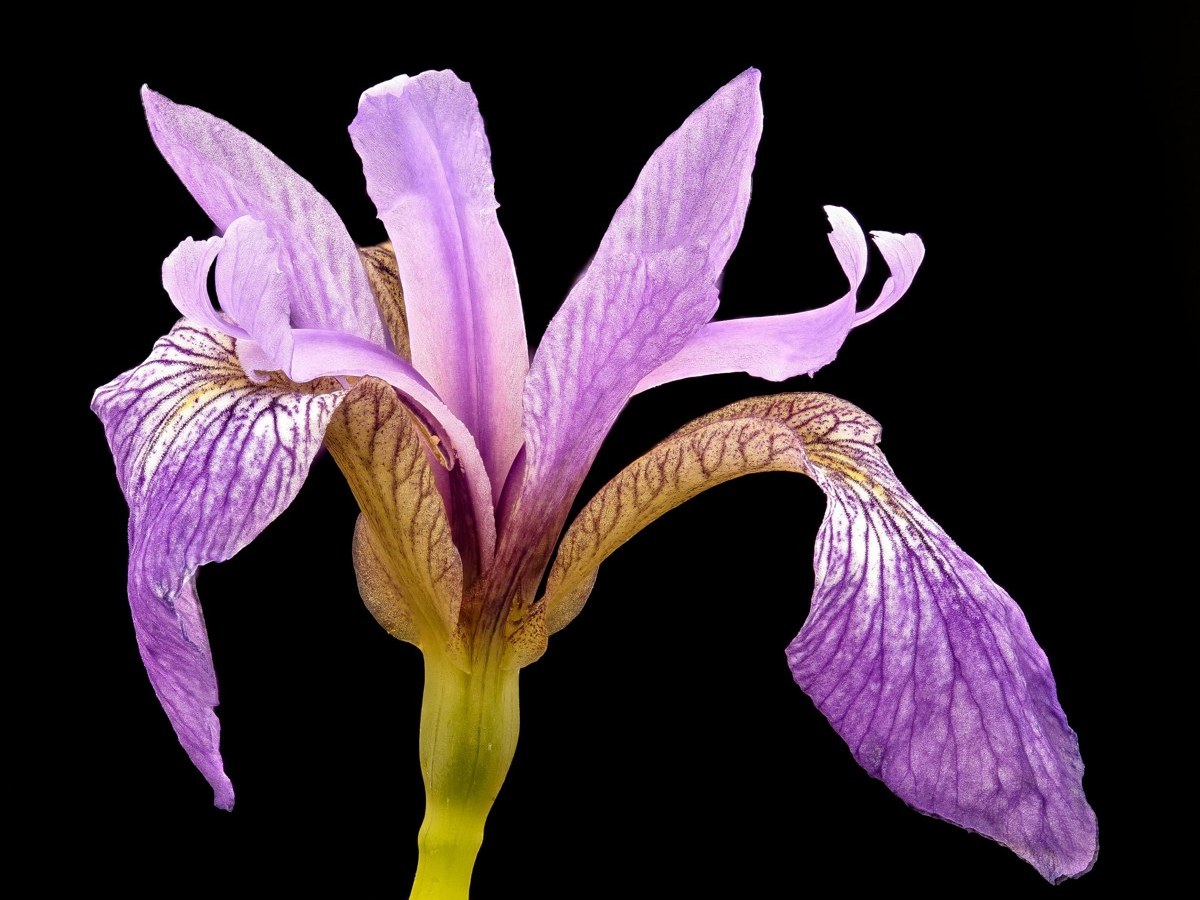}}{\fbox{\parbox[c][3.6cm][c]{0.85\linewidth}{\centering\footnotesize photograph}}}\\[2pt]\small\emph{Iris versicolor}
\end{minipage}\hfill
\begin{minipage}[t]{0.31\textwidth}\centering
\IfFileExists{figures/iris_virginica.jpg}{\includegraphics[width=\linewidth,height=4.2cm,keepaspectratio]{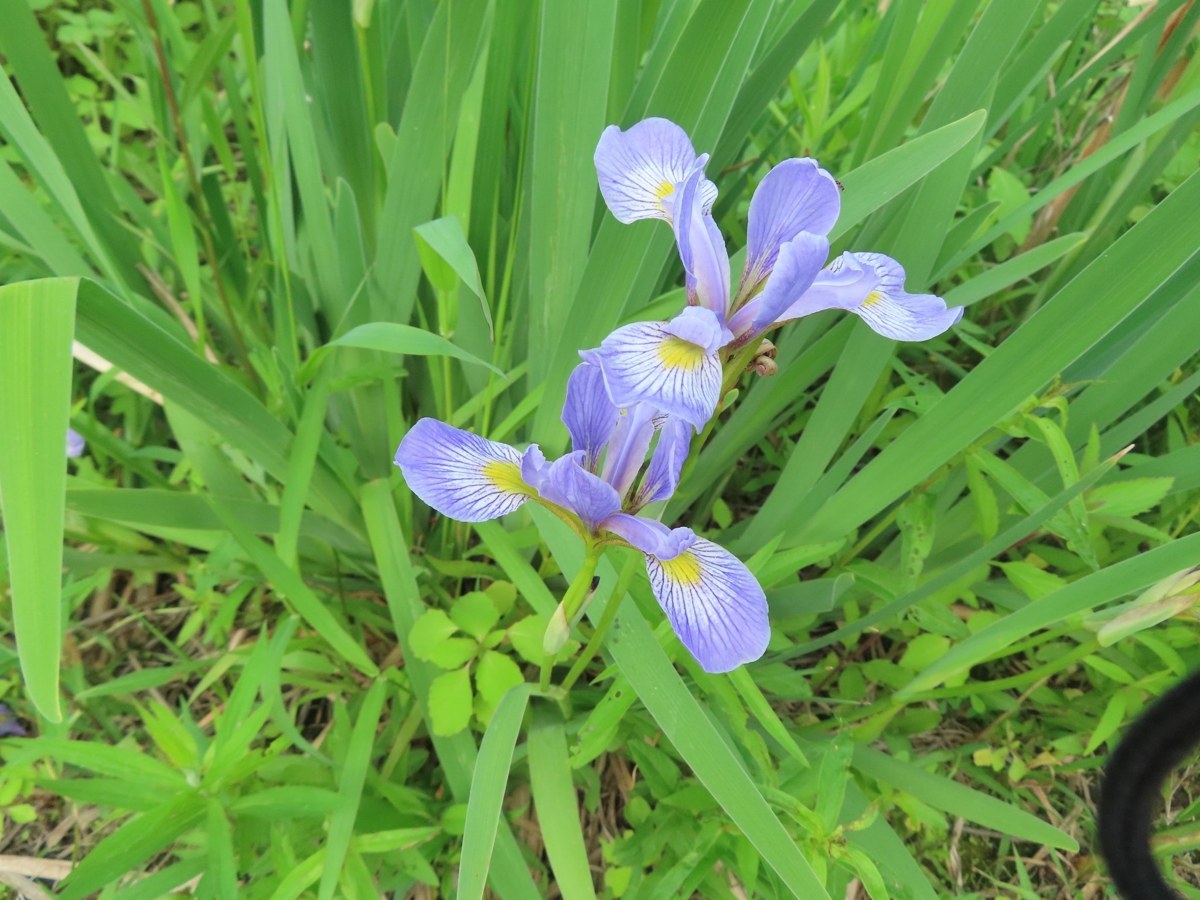}}{\fbox{\parbox[c][3.6cm][c]{0.85\linewidth}{\centering\footnotesize photograph}}}\\[2pt]\small\emph{Iris virginica}
\end{minipage}
\caption{The three species of the Iris data. Setosa has short, narrow petals; versicolor and virginica look alike, with virginica being, on average, larger, which is why only these two overlap in the measurements. In the SVM analysis, each flower is a training point, and each species a class; setosa against either of the other species is separable (a hard-margin, Bose system), versicolor against virginica is not (a soft-margin, Fermi system). Photographs: \emph{I.~setosa}, U.S. National Park Service (NPGallery); \emph{I.~versicolor}, H.L.~Metzman, U.S. Geological Survey, public domain; \emph{I.~virginica}, Eric Schmidt, via bplant.org (photo 2475, from iNaturalist), public domain (CC0~1.0). All three photographs are in the public domain and are reproduced without restriction.\label{fig:iris_photos}}
\end{figure}

\begin{figure}[htbp]
\centering
\includegraphics[width=6cm]{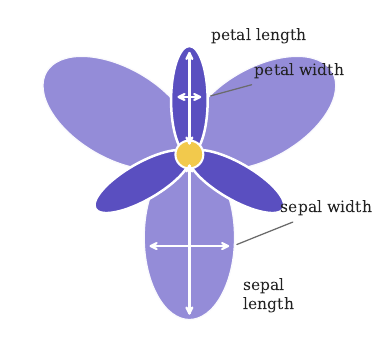}
\caption{The four measured features of an Iris flower: the length and width of a sepal (the large outer segments) and of a petal (the narrow inner segments). Lengths are measured along the segment from its base, widths across it at the widest point. Each pair of features gives the two coordinates $\vx_i$ of a training point in the SVMs of Figures~\ref{fig:iris_hard} and~\ref{fig:iris_soft}. Schematic drawing.\label{fig:iris_flower}}
\end{figure}

\begin{figure}[htbp]
\centering
\includegraphics[width=\linewidth]{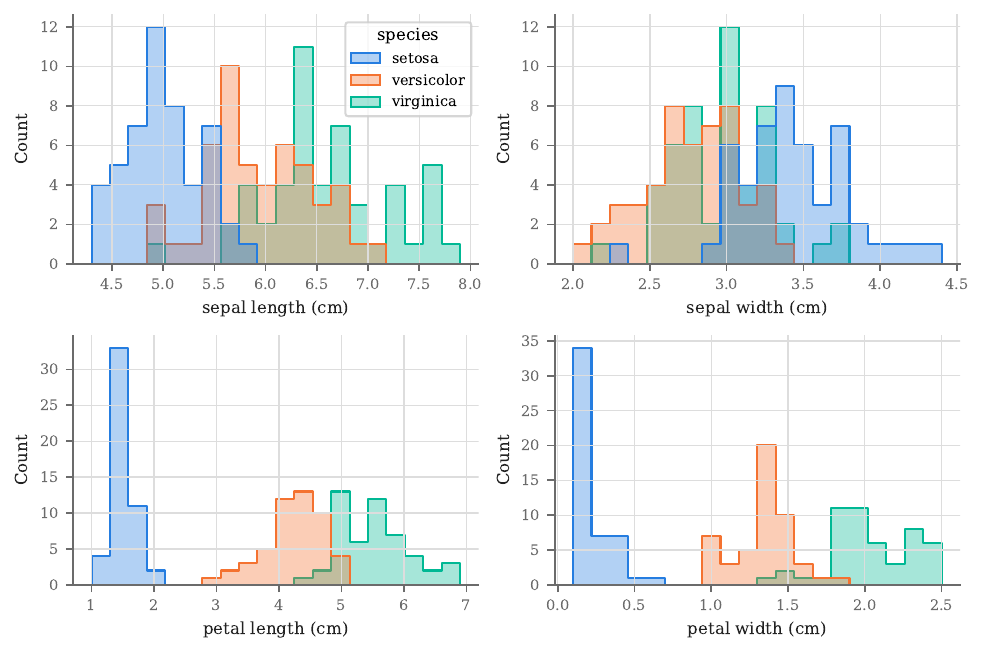}
\caption{Histograms of the four Iris features by species (Listing~\ref{lst:iris_hist}). Bottom row, petal features: setosa (petal length $1.0$--$1.9$~cm, width $0.1$--$0.6$~cm) is separated from the other species by a wide gap, and virginica lies farther from it than versicolor; versicolor and virginica overlap only slightly. Top row, sepal features: all three species overlap. Setosa has the shortest but widest sepals, so it is distinguished only by the combination of the two, and versicolor and virginica overlap strongly in both. A gap between two species in some feature means that a hard-margin SVM exists for that pair; overlap means that only the soft margin does.\label{fig:iris_hist}}
\end{figure}

\begin{figure}[htbp]
\centering
\includegraphics[width=\linewidth]{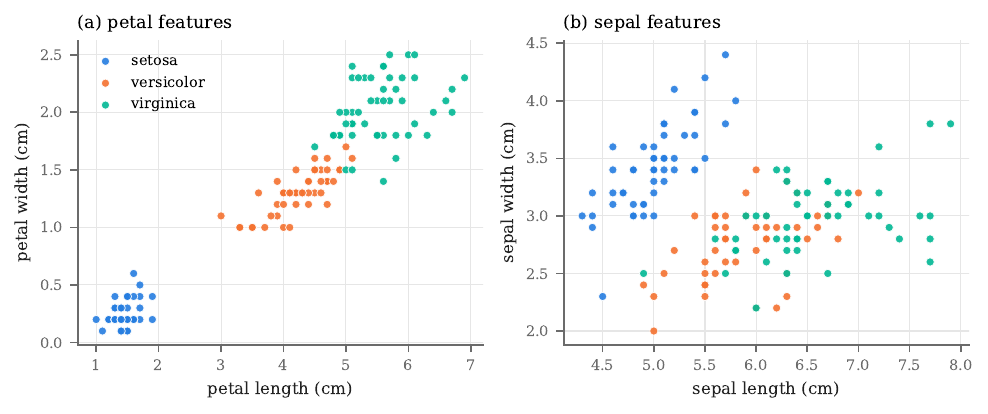}
\caption{All $150$ flowers in the petal plane (\textbf{a}) and the sepal plane (\textbf{b}). (\textbf{a}) Setosa forms a compact group far from the other two species and is clearly separable from both; versicolor and virginica touch, with a few flowers in the region of the other species. (\textbf{b}) Setosa is still separable from both other species, but by a much smaller gap, since one setosa flower at $(4.5,2.3)$ lies close to the others; versicolor and virginica overlap significantly. Many flowers coincide, because the measurements are recorded to $0.1$~cm. These are the training sets of the SVMs that follow: setosa against the other species in both planes (hard margin, Bose; Figure~\ref{fig:iris_hard}), versicolor against virginica in both planes (soft margin, Fermi; Figure~\ref{fig:iris_soft}).\label{fig:iris_scatter}}
\end{figure}

The data consist of $150$ flowers, $50$ from each of three species, \emph{Iris setosa}, \emph{Iris versicolor} and \emph{Iris virginica} (Figure~\ref{fig:iris_photos}). Each flower is described by four measurements in centimeters: the length and width of its sepals, the large outer segments of the flower, and of its petals, the narrower inner segments (Figure~\ref{fig:iris_flower}). Figure~\ref{fig:iris_hist} shows the distribution of each feature by species; it is produced by the short script of Listing~\ref{lst:iris_hist}, which uses the \texttt{seaborn} library~\cite{Waskom2021} and the copy of the data distributed with \texttt{scikit-learn}. The petal features separate setosa from the other two species by a wide gap, with virginica farther away than versicolor, while versicolor and virginica overlap slightly. The sepal features overlap much more. Figure~\ref{fig:iris_scatter} shows all $150$ flowers in the two planes used below.

\begin{lstlisting}[caption={Python script producing the histograms of Figure~\ref{fig:iris_hist}.},label={lst:iris_hist}]
import matplotlib.pyplot as plt
import seaborn as sns
from sklearn.datasets import load_iris

iris = load_iris(as_frame=True)
df = iris.frame.rename(columns={"target": "species"})
df["species"] = df["species"].map(dict(enumerate(iris.target_names)))
colors = {"setosa": "#257de0", "versicolor": "#f47230", "virginica": "#00b894"}

fig, axes = plt.subplots(2, 2, figsize=(6.6, 4.4))
for i, (ax, feature) in enumerate(zip(axes.ravel(), iris.feature_names)):
    sns.histplot(data=df, x=feature, hue="species", bins=20, element="step",
                 alpha=0.35, palette=colors, ax=ax, legend=(i == 0))
fig.tight_layout()
fig.savefig("iris_histograms.pdf")
\end{lstlisting}

\subsection{Hard margins: setosa and the Bose gas}

\begin{figure}[htbp]
\centering
\includegraphics[width=\linewidth]{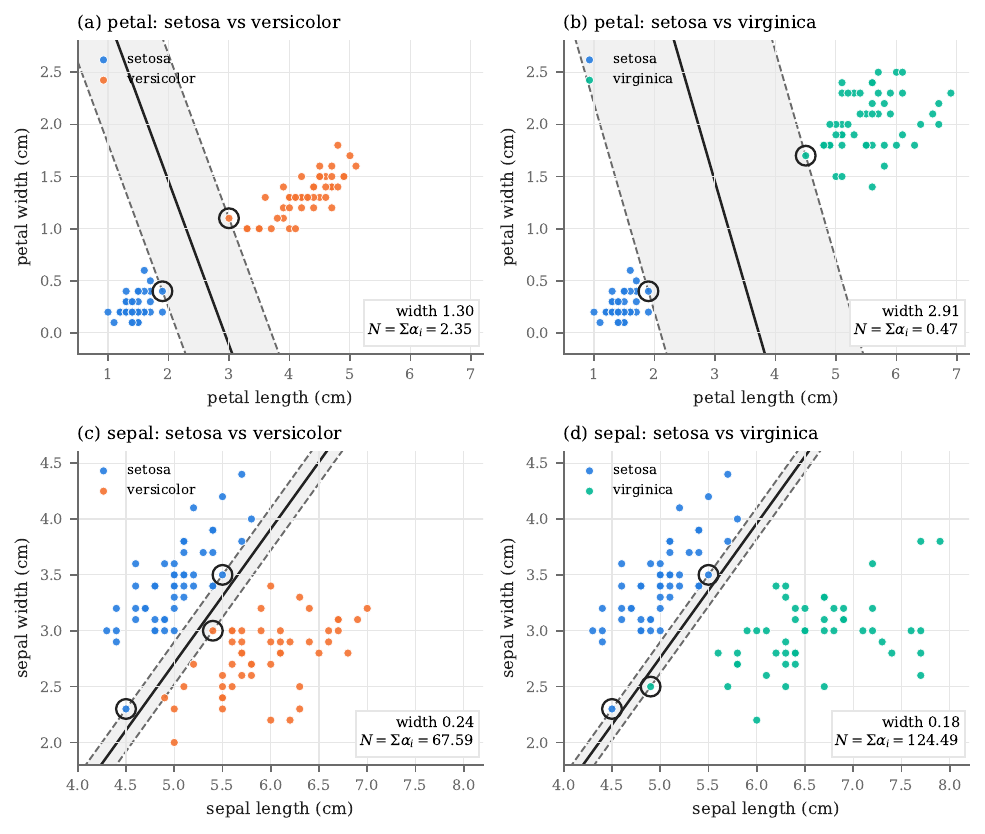}
\caption{Hard-margin SVMs separating setosa from versicolor and from virginica, in the petal plane (\textbf{a},\textbf{b}) and the sepal plane (\textbf{c},\textbf{d}). The margin is shaded, and support vectors are circled. (\textbf{a},\textbf{b}) In the petal plane, the margins are wide ($1.30$ and $2.91$~cm), and two flowers hold each boundary; the setosa support vector $(1.9,0.4)$ is the same in both. The wider gap to virginica gives a total occupation five times smaller: a more dilute Bose gas. (\textbf{c},\textbf{d}) In the sepal plane, the margins are narrow ($0.24$ and $0.18$~cm), three flowers hold each boundary, the order of the two species is reversed, and the total occupation is large ($N=67.6$ and $124.5$): the system is close to condensation.\label{fig:iris_hard}}
\end{figure}

Setosa can be separated from each of the other species by a straight line, in both planes, so the hard-margin SVM exists and, by Section~\ref{sec:hard}, it is the ground state of a Bose system. Figure~\ref{fig:iris_hard} shows the four solutions, and Table~\ref{tab:iris} collects their thermodynamic quantities.

In the petal plane each solution is held by just two support vectors, one flower of each species, and the setosa flower $(1.9,0.4)$ is the same in both. With two support vectors at distance $\delta$ the solution is the pair of Section~\ref{sec:hard}: $\vw$ points along the line joining them, the width of the margin is $\delta$, each carries the charge $2/\delta^2$, and the total occupation is $N=4/\delta^2$. For setosa and versicolor the support vectors are $(1.9,0.4)$ and $(3.0,1.1)$, so $\delta^2=1.70$, the width is $1.30$ and $N=40/17=2.35$. For setosa and virginica the second support vector is $(4.5,1.7)$, $\delta^2=8.45$, the width is $2.91$ and $N=80/169=0.47$. This is what it means, physically, for virginica to lie farther from setosa than versicolor does: the gap is $2.2$ times wider, so the Bose gas holding the boundary is five times more dilute, and its pressure $P=\frac12\|\vw\|^2/n$ is five times lower. Both systems are far from condensation.

The sepal plane gives the opposite picture. The classes are still separable, but only barely: the widths are $0.24$ and $0.18$, and the total occupations jump to $N=67.6$ and $N=124.5$. The order is reversed, with virginica now being the closer species, and in both cases a single setosa flower, $(4.5,2.3)$, which lies far from the rest of its species, carries a large share of the charge. The same three species thus appear as a dilute Bose gas in one pair of features and as a gas close to condensation in the other.

\begin{table}[htbp]
\renewcommand{\arraystretch}{1.35}
\caption{The Iris data as Bose and Fermi systems: width of the margin $2/\|\vw\|$, total occupation $N=\sum_i\alpha_i$ and, for the hard margins, the pressure $P=\frac12\|\vw\|^2/n$ (Section~\ref{sec:energy}); for the soft margins ($C=1$), the numbers of filled, free and empty levels.\label{tab:iris}}
\begin{tabular}{llp{0.15\linewidth}p{0.15\linewidth}p{0.15\linewidth}p{0.15\linewidth}}
\toprule
\textbf{Pair} & \textbf{Features} & \textbf{Statistics} & \textbf{Width} & $\bm N$ & \textbf{Pressure or levels}\\
\midrule
setosa--versicolor & petal & Bose & $1.30$ & 2.35 & $P=0.0118$\\
setosa--virginica & petal & Bose & $2.91$ & 0.47 & $P=0.0024$\\
setosa--versicolor & sepal & Bose & $0.24$ & 67.6 & $P=0.338$\\
setosa--virginica & sepal & Bose & $0.18$ & 124.5 & $P=0.622$\\
versicolor--virginica & petal & Fermi & $0.64$ & $23.4$ & $21$ / $4$ / $75$\\
versicolor--virginica & sepal & Fermi & $1.12$ & $67.9$ & $61$ / $8$ / $31$\\
\bottomrule
\end{tabular}
\end{table}

\subsection{Soft margin: versicolor, virginica and the Fermi sea}

\begin{figure}[htbp]
\centering
\includegraphics[width=\linewidth]{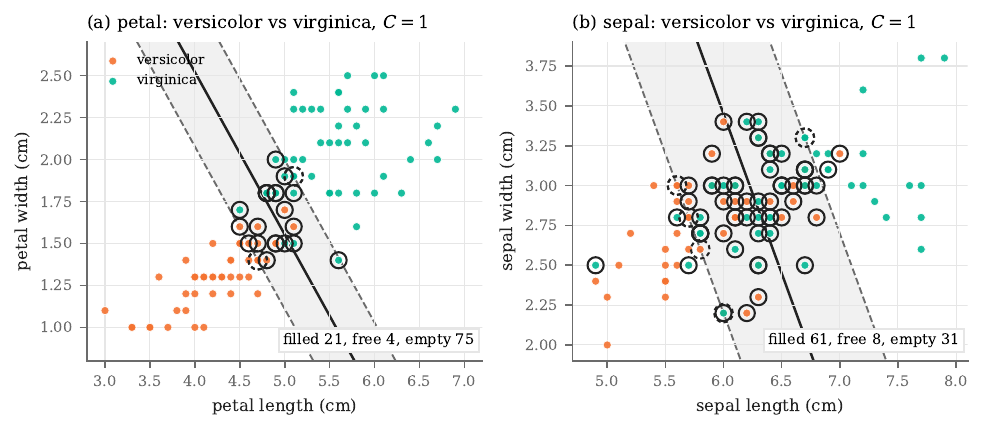}
\caption{Soft-margin SVMs ($C=1$) separating versicolor from virginica in the petal plane (\textbf{a}) and the sepal plane (\textbf{b}). The margin is shaded. Solid circles mark filled levels ($\alpha_i=C$: inside the margin or misclassified), dashed circles levels at the Fermi surface ($0<\alpha_i<C$, on the margin); all other flowers are empty. (\textbf{a}) In the petal plane, the overlap is small: $21$ filled levels, $5$ of which are misclassified flowers, and $75$ empty. (\textbf{b}) In the sepal plane, the overlap is large: the margin is wider, $61$ levels are filled, $27$ of them misclassified, and only $31$ are empty. The more the classes overlap, the deeper the Fermi sea.\label{fig:iris_soft}}
\end{figure}

Versicolor and virginica cannot be separated in either plane, so only the soft margin exists, and with $C=1$ it is a Fermi system (Figure~\ref{fig:iris_soft}). In the petal plane, $21$ flowers fill their levels ($\alpha_i=C$), $5$ of them are misclassified, $4$ sit at the Fermi level, and the remaining $75$ are empty. In the sepal plane, the overlap is much larger: $61$ levels are filled, $27$ of them misclassified, $8$ lie at the Fermi level, and only $31$ are empty. The more the classes overlap, the deeper the Fermi sea.

The Iris measurements are recorded to $0.1$~cm, so many flowers coincide, and several lie exactly on the margin. The solution of the dual is then not unique: this is the degenerate case of Corollary~\ref{cor:maxent}. In the petal plane, two versicolor flowers share the point $(4.7,1.4)$ on the margin. A standard solver (LIBSVM, called through \texttt{scikit-learn}) assigns them $\alpha=0.707$ and $\alpha=1.000$, an arbitrary split, whereas the zero-temperature limit of the smoothed problem assigns equal weights, $\alpha=0.854$ each. In the sepal plane, eight flowers lie on the margin, and the set of optimal solutions is larger still. The entropy of the free levels is $1.21$ for the LIBSVM solution and $2.13$ for the maximum-entropy solution in the petal plane, and $0.78$ and $2.58$ in the sepal plane. The residual-entropy law decides between them.

\subsection{Thermodynamics on the Iris data}

\begin{figure}[htbp]
\centering
\includegraphics[width=\linewidth]{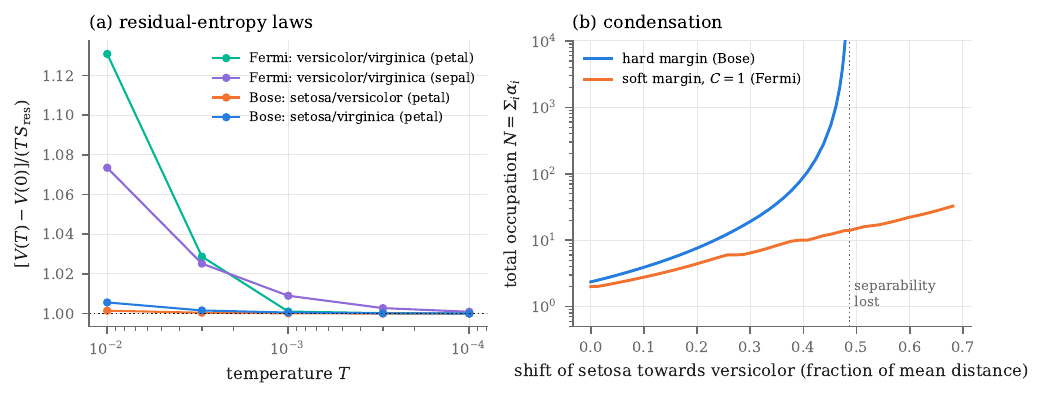}
\caption{Thermodynamics on the Iris data. (\textbf{a}) Residual-entropy laws: $[V(T)-V(0)]/T$ divided by the predicted residual entropy, for the Fermi systems (versicolor against virginica, maximum-entropy prediction) and for the Bose systems (setosa against the other species, petal plane). All four ratios tend to 1 as $T\to0$, confirming both laws in real data; for the Fermi systems, the agreement holds only with the maximum-entropy solution, not with the solution returned by LIBSVM. (\textbf{b}) Condensation: total occupation as setosa is moved towards versicolor by a fraction $s$ of the distance between the class means. The hard margin diverges as $(s_c-s)^{-2}$ at $s_c=0.487$, where separability is lost, the same law as for random data (Figure~\ref{fig:cond}); the soft margin ($C=1$) remains finite and continues smoothly beyond $s_c$.\label{fig:iris_thermo}}
\end{figure}

Figure~\ref{fig:iris_thermo}a tests the two residual-entropy laws. For the Fermi systems, the prediction is the maximum-entropy residual entropy, $\Sres=2.1320$ (petal) and $2.5791$ (sepal); the measured $[V(T)-V(0)]/T$ at $T=10^{-4}$ is $2.1321$ and $2.5815$, approached linearly in $T$. The values $1.21$ and $0.78$ of the LIBSVM solutions are clearly excluded. For the Bose systems of the petal plane, Proposition~\ref{prop:boseresid} predicts $\Sres^{\mathrm B}=3.0029$ (setosa--versicolor) and $1.2076$ (setosa--virginica); the measured slopes are $3.0029$ and $1.2076$.

Figure~\ref{fig:iris_thermo}b shows condensation on real data. We move every setosa flower towards versicolor in the petal plane by a fraction $s$ of the vector joining the two class means, and follow the total occupation. Separability is lost at $s_c=0.487$. As $s\to s_c$ the hard-margin occupation diverges as $N\propto(s_c-s)^{-2}$ (fitted exponent $-2.000$), because the margin closes linearly and $N=\|\vw\|^2$ is the inverse square of the half-width: the same exponent as for the condensation of random patterns,~\eqref{eq:condense}. The soft margin, which obeys exclusion, passes through $s_c$ with a finite occupation ($N=14$ at $s_c$) and continues smoothly beyond it.

\section{Numerical Experiments}\label{sec:numerics}

All experiments use Python (version 3.15) with NumPy, SciPy, and scikit-learn; the code is available in the repository listed in the Data Availability Statement. The use of generative AI is described in Section~\ref{sec:ai}.

\subsection{Occupations and the Fermi sea}

\begin{figure}[htbp]
\centering
\includegraphics[width=10.5cm]{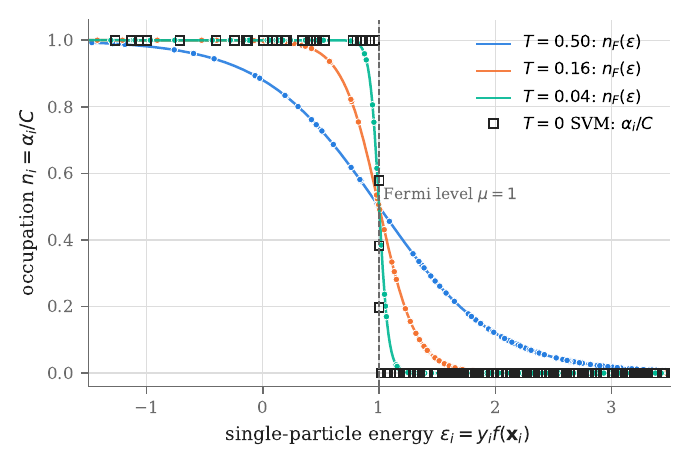}
\caption{Occupations $n_i=\alpha_i/C$ versus level energy $\varepsilon_i=y_if(\vx_i)$ for the smoothed SVM at three temperatures (filled circles, with the Fermi function as solid curves) and for the exact soft-margin SVM at $T=0$ (open squares), on the synthetic two-Gaussian data of Section~\ref{sec:numerics}. Every point lies on the Fermi function: the occupation of a training point depends only on its energy, exactly as for a level in a Fermi gas. As $T$ decreases, the curve sharpens into a step: points well inside their class ($\varepsilon>1$) empty, points inside the margin or misclassified ($\varepsilon<1$) fill. At $T=0$ the free support vectors are partially occupied states pinned at the Fermi level $\mu=1$.\label{fig:occ}}
\end{figure}

We drew $n=200$ points from two isotropic Gaussians in $\R^2$ with means $\pm(1,1)$ and standard deviation $0.9$, and set $C=1$. For $T>0$ we minimized~\eqref{eq:primalT} by Newton's method with exact Hessian to gradient norm below $10^{-9}$, continuing from high to low temperature; at $T=0$ we used LIBSVM through scikit-learn with tolerance $10^{-12}$ (primal--dual gap $1.2\times10^{-7}$). Figure~\ref{fig:occ} shows the occupations $\alpha_i/C$ against the level energies $\varepsilon_i$. At $T>0$ they lie on the Fermi function, as~\eqref{eq:scf} requires; at $T=0$ the distribution is a step, with $30$ filled states and $\kfree=3$ free support vectors at the Fermi level with occupations $0.382$, $0.197$ and $0.579$.

\subsection{Residual entropy}

\begin{figure}[htbp]
\centering
\includegraphics[width=\linewidth]{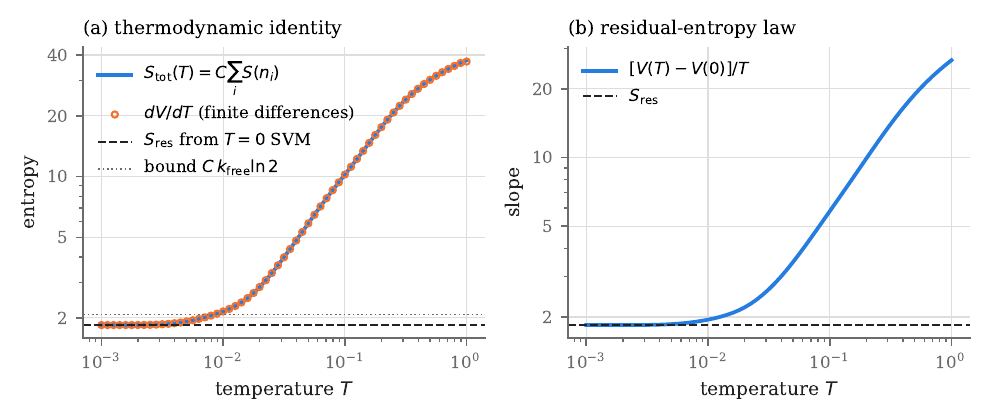}
\caption{Residual entropy on the synthetic data of Figure~\ref{fig:occ}. (\textbf{a}) Total entropy $\Stot(T)$ (line) and finite-difference derivative $dV/dT$ (circles), which coincide as required by~\eqref{eq:identity}. As $T\to0$, both approach the residual entropy $\Sres$ computed from the $T=0$ SVM (dashed), below the bound $C\,\kfree\ln2$ (dotted); the entropy does not vanish at zero temperature because the free support vectors remain partially occupied. (\textbf{b}) The slope $[V(T)-V(0)]/T$ converges to $\Sres$, confirming the residual-entropy law~\eqref{eq:resid}: the first correction to the SVM objective at small temperature is fixed by the free support vectors alone.\label{fig:entropy}}
\end{figure}

Theorem~\ref{thm:resid} predicts $\Sres=C\sum S(n_i^*)$ over the three free support vectors, which evaluates to $\Sres=1.8413$, below the bound $3\ln2=2.0794$. The measured slope $[V(T)-V(0)]/T$ at $T=10^{-3}$ is $1.8414$. Over $61$ temperatures between $10^{-3}$ and $1$, finite-difference derivatives $dV/dT$ agree with $\Stot(T)$ to within $0.15\%$, confirming the identity~\eqref{eq:identity} (Figure~\ref{fig:entropy}).

\subsection{Real data: Wisconsin diagnostic breast cancer}

\begin{figure}[htbp]
\centering
\includegraphics[width=\linewidth]{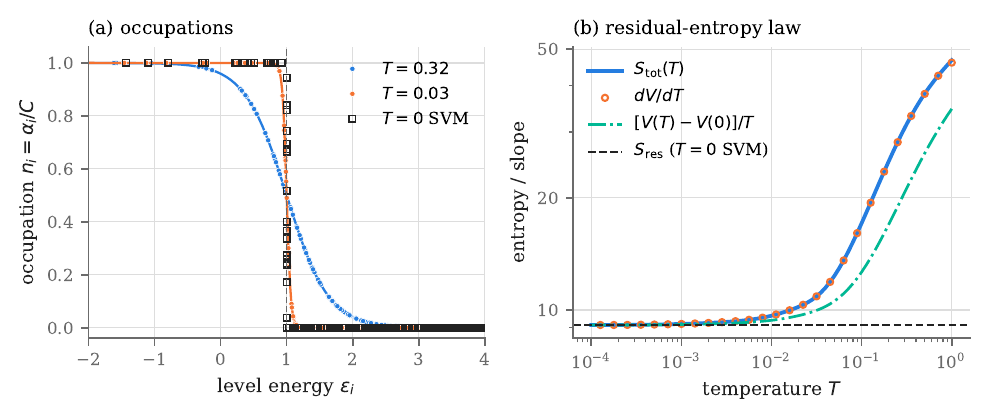}
\caption{Wisconsin diagnostic breast-cancer data ($n=569$, $d=30$, $C=1$). (\textbf{a}) Occupations versus level energy at two temperatures (circles, with the Fermi function as curves) and for the exact SVM at $T=0$ (squares); the $17$ free support vectors form a column of partially occupied levels at the Fermi level $\varepsilon=1$. (\textbf{b}) Total entropy $\Stot(T)$, its identity with $dV/dT$, and convergence of the slope $[V(T)-V(0)]/T$ to the residual entropy $\Sres$ computed from the $T=0$ solution.\label{fig:bc}}
\end{figure}

To test the residual-entropy law outside a controlled setting, we used the Wisconsin diagnostic breast-cancer data~\cite{Street1993,UCIBreastCancer} as distributed with scikit-learn ($n=569$ samples, $d=30$ features, standardized), with a linear SVM and $C=1$. LIBSVM identifies $40$ support vectors, $23$ bound and $\kfree=17$ free. Because the law involves differences of order $T$ in the optimal value, we refined the $T=0$ solution by solving the KKT conditions exactly on the active set found by LIBSVM, which reduced the primal--dual gap from $6\times10^{-6}$ to $4\times10^{-14}$ and was confirmed by checking all KKT inequalities. The residual entropy predicted by Theorem~\ref{thm:resid} is $\Sres=9.1174$, below the bound $17\ln2=11.784$. The measured slope $[V(T)-V(0)]/T$ at $T=10^{-4}$ is $9.1195$, a relative difference of $0.02\%$, and $dV/dT$ agrees with $\Stot(T)$ over $81$ temperatures between $10^{-4}$ and $1$ with median relative error $2\times10^{-5}$ (maximum $0.1\%$). Figure~\ref{fig:bc} shows the occupations, which follow the Fermi function at $T>0$ and collapse at $T=0$ onto a Fermi sea with $17$ partially occupied levels at the Fermi level.

\subsection{Condensation and exclusion}

\begin{figure}[htbp]
\centering
\includegraphics[width=\linewidth]{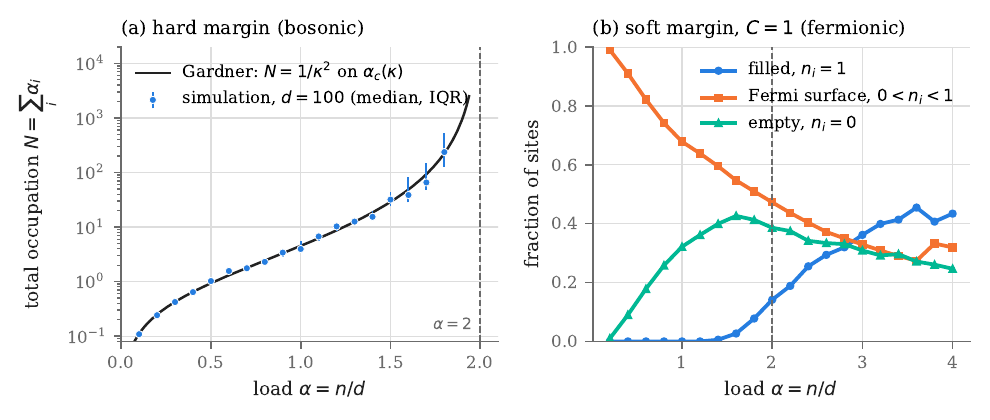}
\caption{Condensation and exclusion on random data. (\textbf{a}) Hard-margin SVM on random patterns ($d=100$, no bias): total occupation $N=\sum_i\alpha_i=1/\kappa^2$ (median and interquartile range over $20$ instances) against Gardner's equation of state. As the load $\alpha=n/d$ approaches the separability threshold $\alpha=2$ the margin closes and $N$ diverges: the Bose gas condenses. (\textbf{b}) Soft-margin SVM ($C=1$) on the same ensemble: fractions of empty, Fermi-surface, and filled sites. At small load, almost every point sits at the Fermi surface; as the load grows, points first empty and then fill, the filled fraction rising from zero near $\alpha\approx1.4$ and becoming the largest beyond $\alpha\approx3$. All three fractions change smoothly through $\alpha=2$: exclusion prevents condensation.\label{fig:cond}}
\end{figure}

For the hard margin without bias, we used $d=100$, $20$ random instances per load, and solved the dual exactly by reducing it to the minimum-norm point of the convex hull of $\{y_i\vx_i\}$, computed by non-negative least squares; on a test instance this agreed with a direct dual solver to six digits. Figure~\ref{fig:cond}a compares the median $N=\sum_i\alpha_i$ with Gardner's prediction $1/\kappa^2$ on~\eqref{eq:gardner}. Agreement holds over four decades, up to the divergence near $\alpha=2$; at $\alpha=1.8$ and $1.9$, respectively, $90\%$ and $65\%$ of the finite instances were separable, as expected from finite-size broadening of the transition. Figure~\ref{fig:cond}b shows the soft-margin SVM ($C=1$) on the same ensemble, solved by a bound-constrained quasi-Newton method. The fractions of empty, Fermi-surface, and filled sites vary smoothly through $\alpha=2$; the Fermi sea fills gradually, and there is no divergence.

\section{Outlook: Further Consequences for SVMs and Kernel Methods}\label{sec:outlook}

The construction suggests several further correspondences. We state them as conjectures or directions, not results.

\subsection{Leave-one-out as test-particle insertion}

In a Bayesian version of the model, the leave-one-out predictive probability is a ratio of evidences, $Z(D)/Z(D\setminus i)$. This is the structure of Widom's test-particle formula for the chemical potential~\cite{Widom1963} of the non-blocking probability $Z(N-j)/Z(N)$ in loss and locking models~\cite{MitraWeinberger1984}, and of the blocking probability $1-G(\bm b-A\bm e_r)/G(\bm b)$ of an activity of type $r$ in multi-facility blocking models, the ratio of normalization constants on which exact algorithms for such models are built~\cite{Kelly1986,Conway1994EfficientDM}. Grand-canonical estimates of such ratios from a single fugacity suggest leave-one-out estimates from a single fit, in the spirit of the Jaakkola--Haussler bound~\cite{JaakkolaHaussler1999} and cavity methods~\cite{MezardParisiVirasoro1987,OpperWinther2000}.

\subsection{Beyond the self-consistent field}

Integrating over $\vw$ with a Gaussian prior turns~\eqref{eq:intro} into a genuinely interacting system; the SVM is its zero-temperature saddle point. Corrections of Thouless--Anderson--Palmer type~\cite{TAP1977,Plefka1982,OpperWinther2000} play the role of the cluster (virial) corrections of an imperfect gas~\cite{Pathria1996} (Section~\ref{sec:cluster}), and the contrast between cavity-type (expectation propagation~\cite{Minka2001}) and saddle-point (Laplace) approximations mirrors that between the Erlang fixed point~\cite{Kelly1986} and ensemble averaging~\cite{WangPinsky1989}. For kernels with Markov structure in one dimension, such as the Ornstein--Uhlenbeck kernel, the evidence can be organized by transfer operators~\cite{Hartikainen2010}, the continuous analog of the transfer-matrix and dominant-singularity calculations of~\cite{PinskyYemini1984,Pinsky1986}. A natural nonequilibrium extension is training by Langevin or stochastic-gradient dynamics, whose stationary state is a Gibbs distribution over $\vw$; relaxation toward that state, and the annealing in $T$ used in Section~\ref{sec:numerics}, are dynamical counterparts of the equilibrium picture developed here.

\subsection{Intermediate statistics}

Fermions and bosons are the two ends of a family. A site that holds at most $q$ particles (Gentile statistics~\cite{Gentile1940}) has $\mathcal{Z}_q=\sum_{k=0}^qz^k=(1-z^{q+1})/(1-z)$, and~\eqref{eq:primalX} gives the loss
\begin{equation}
\ell^{(q)}_T(m)=T\ln\frac{1-z^{q+1}}{1-z},\qquad z=e^{(1-m)/T}.\label{eq:gentile}
\end{equation}
For $q=1$ this is the fermionic softplus, and as $q\to\infty$ it becomes the bosonic barrier. As $T\to0$, $\ell^{(q)}_T(m)\to q\max(0,1-m)$, so at zero temperature a Gentile site is the soft-margin SVM with $C$ replaced by $qC$. The two routes to the hard margin of Section~\ref{sec:hard} are therefore the two edges of one square: $q\to\infty$ at $T=0$ (lifting the cap) and $T\to0$ at $q=\infty$ (cooling the Bose gas). At finite $T$ and $q$,~\eqref{eq:gentile} is a two-parameter family of convex margin losses whose occupations are capped at $q$, interpolating between the bounded influence of the soft margin and the strict feasibility of the hard margin.

\subsection{Generalized exclusion}\label{sec:genexcl}

The box constraint is on-site exclusion. Interconnection networks impose exclusion between sites (hard-core interference graphs~\cite{Yemini1983,PinskyYemini1984}, Section~\ref{sec:switching}), and multi-facility blocking models impose shared capacities: an activity of type $r$ holds $a_{ir}$ servers of facility $i$, which has $b_i$ servers, and the state space is $\{\bm n:A\bm n\le\bm b\}$~\cite{Kelly1986,Conway1994EfficientDM}. The classifier counterpart replaces activity types by training points and facilities by groups with budgets, $\sum_ra_{ir}\alpha_r\le C_i$: the demand matrix $A$ records which budgets each point draws on, and a sparse demand matrix plays the role of a short-range kernel. (The blocking models carry Poisson weights $\rho_r^{n_r}/n_r!$, so under these capacities they are classical rather than fermionic.) Such classifiers, and those that forbid simultaneous support among redundant points, are convex or combinatorial extensions of the SVM that inherit the ensemble-averaging machinery and, through the cut-set decompositions of Section~\ref{sec:cutset}, exact algorithms.

\subsection{Kernels, distance and cluster expansions}\label{sec:cluster}

With a kernel that decays with distance, the SVM becomes a genuinely interacting many-body system, and the natural tool is the cluster expansion of the statistical mechanics of interacting gases~\cite[Chapter~9]{Pathria1996}. For the linear kernel, this machinery is not needed: the interaction $U=\frac12\|\vw\|^2$ has rank $d$, every charge interacts with every other through the $d$ collective variables $\vw$, and the self-consistent field of Section~\ref{sec:grand} already captures it. For the RBF kernel the interaction is short-ranged. Like labels repel ($y_iy_jK_{ij}>0$ raises $U$), opposite labels attract, and points farther apart than a few $\sigma$ do not interact at all; the system is a two-component, charged version of the Gaussian-core model of liquid-state theory~\cite{Stillinger1976}, in which particles interact through a soft Gaussian repulsion. The positions are the fixed data and the fluctuating variables are the occupations, so the closest analog is a lattice gas with quenched, distance-dependent couplings.

The expansion parameter is the number of training points within one kernel width, the analog of $\rho\sigma^3$ in a gas. In the dilute limit $\sigma\to0$, the kernel matrix tends to the identity, the points decouple, and each becomes a support vector with $\alpha_i=1$: the ideal gas, in which the classifier simply memorizes the data. Corrections come from pairs of points within about $\sigma$ of each other (the second virial coefficient), then from triples, and so on. At zero temperature, this structure can be made explicit. When every point is a free support vector, the KKT conditions read $Q\bm\alpha+\bm yb=\bm1$ with $Q_{ij}=y_iy_jK_{ij}$, and with $K_{ii}=1$ we may write $Q=I+E$, where $E$ contains the overlaps between distinct points. Then
\begin{equation}
\bm\alpha=\big(I-E+E^2-E^3+\cdots\big)(\bm1-\bm yb),\label{eq:walks}
\end{equation}
with $b$ fixed at each order by neutrality. The $m$-th term is a sum over walks of length $m$ through chains of mutually close points, the zero-temperature counterpart of the expansion in connected clusters: points in different connected components of the kernel graph contribute independently, and the components are coupled only through the common bias, which acts as a shared reservoir. The series converges when the spectral radius $\rho(E)$ is below one, the dilute regime, and diverges in the dense regime where many points overlap.

\paragraph*{Illustration.} We apply~\eqref{eq:walks} to the data of Example~\ref{ex:soft} with an RBF kernel and the hard margin ($C\to\infty$, so that occupations are not capped). The closest pairs are half a unit apart: $D$ lies between $B$ and $F$, of the opposite label, and the two $-1$ points $(0,1)$ and $(0,1.5)$ are neighbors of the same label. For $\sigma=0.2$ the overlap of such a pair is $e^{-0.25/0.08}=0.044$. The ideal-gas term gives $\alpha_i=1$ for all fourteen points. The pair term changes this as physics would suggest: $D$ is attracted by its two opposite-label neighbors and its occupation rises to $\alpha_D=1.094$, $B$ and $F$ rise to $1.038$, while the like-labeled pair repel and share their support, falling to $0.962$; the bias shifts every occupation by $\mp0.006$ to restore neutrality. The exact solution has $\alpha_D=1.098$ and $\alpha_B=\alpha_F=1.042$, which the second-order term reproduces to within $4\times10^{-4}$. Table~\ref{tab:cluster} shows the convergence as the kernel widens. The error falls by roughly a factor $\rho(E)$ per order, and the series fails between $\sigma=0.5$ and $\sigma=0.6$, where $\rho(E)$ crosses one: the data have become dense on the scale of the kernel, and the SVM behaves collectively rather than as a sum of small clusters. The Gaussian-core fluid shows the same two regimes: at low density it is described by cluster expansions, while at high density it becomes a weakly correlated mean-field fluid~\cite{Louis2000}, just as the linear SVM, whose interaction is infinitely long-ranged, is described exactly by the self-consistent field.

\begin{table}[htbp]
\renewcommand{\arraystretch}{1.35}
\caption{Walk (cluster) expansion~\eqref{eq:walks} of the RBF hard-margin SVM on the data of Example~\ref{ex:soft}: largest error $\max_i|\alpha_i-\alpha_i^{(k)}|$ of the expansion truncated at order $k$.\label{tab:cluster}}
\begin{tabular}{p{0.14\linewidth}p{0.14\linewidth}p{0.14\linewidth}p{0.14\linewidth}p{0.14\linewidth}p{0.14\linewidth}}
\toprule
$\sigma$ & $\rho(E)$ & $k=0$ & $k=1$ & $k=2$ & $k=3$\\
\midrule
$0.15$ & $0.005$ & $8.3\times10^{-3}$ & $3.0\times10^{-5}$ & $2.4\times10^{-7}$ & $1.2\times10^{-9}$\\
$0.2$ & $0.062$ & $9.8\times10^{-2}$ & $4.2\times10^{-3}$ & $3.7\times10^{-4}$ & $1.7\times10^{-5}$\\
$0.3$ & $0.355$ & $0.73$ & $0.21$ & $0.087$ & $0.026$\\
$0.4$ & $0.672$ & $2.2$ & $1.2$ & $0.82$ & $0.48$\\
$0.5$ & $0.948$ & $4.8$ & $3.6$ & $3.0$ & $2.3$\\
$0.6$ & $1.201$ & $9.5$ & $8.3$ & $7.5$ & $7.0$\\
\bottomrule
\end{tabular}
\end{table}

At finite temperature the same organization applies to the weight-space partition function of Section~\ref{sec:partition}, which for the RBF kernel is the evidence of Gaussian-process classification; a Mayer-type expansion of its logarithm in connected clusters of nearby points would give systematic corrections to the self-consistent field in the dilute regime.

\subsection{Feature correlations as interactions}\label{sec:features}

For the linear kernel the walk expansion is an expansion in feature correlations. The point--point interaction matrix $XX^{\mathsf T}$ ($n\times n$) and the feature covariance $X^{\mathsf T}X$ ($d\times d$) have the same non-zero eigenvalues, and every walk of length $m$ on the first is a power of the second, $(XX^{\mathsf T})^{m}=X(X^{\mathsf T}X)^{m-1}X^{\mathsf T}$. Strongly correlated features therefore mean a few large eigenvalues: an interaction of low rank and long range, in which every point couples to every other along the dominant direction, as in a mean-field system. Weakly correlated features give weaker interactions and a gas closer to ideal. The case in which every point is a free support vector, with a ridge term $\lambda$ in place of the box constraint (the least-squares SVM~\cite{Suykens1999}), makes this exact. With centered features, the centering taking the place of the bias,
\begin{equation}
\vw=(X^{\mathsf T}X+\lambda I)^{-1}X^{\mathsf T}\bm y=\frac1\lambda\sum_{m\ge0}\Big(-\frac{X^{\mathsf T}X}{\lambda}\Big)^{m}X^{\mathsf T}\bm y.\label{eq:featureseries}
\end{equation}
The leading term is proportional to the difference of the class means, the field exerted by the labels and the classifier of the high-temperature limit. Each further term corrects it by one more power of the covariance, and the series converges only when $\lambda$ exceeds the largest eigenvalue of $X^{\mathsf T}X$, the strength of the dominant correlation. On the versicolor--virginica pair of Section~\ref{sec:iris} the features are strongly correlated (petal length has correlation $0.83$ with sepal length and $0.82$ with petal width), and the eigenvalues of $X^{\mathsf T}X$ are $117$, $12.0$, $7.9$ and $2.8$. For $\lambda=200$ the relative error of~\eqref{eq:featureseries} is $56\%$ after one term, $19\%$ after three and $0.45\%$ after ten, falling by the ratio $117/200=0.59$ per term, and the fully corrected direction ($\lambda\to0$) makes an angle of $56^\circ$ with the mean difference. Correlations between features are thus interactions between training points, and they can turn the classifier far from the direction set by the class means alone. This is also the physical content of the remark on scaling in Section~\ref{sec:iris}: rescaling the features by a matrix $A$ replaces $\vx_i\cdot\vx_j$ by $\vx_i^{\mathsf T}A^{\mathsf T}A\,\vx_j$, with $A^{\mathsf T}A$ diagonal for standardization and equal to the inverse covariance for whitening, and so changes the forces between the points.

\subsection{Decomposition by cut-sets}\label{sec:cutset}

\begin{figure}[htbp]
\centering
\includegraphics[width=\linewidth]{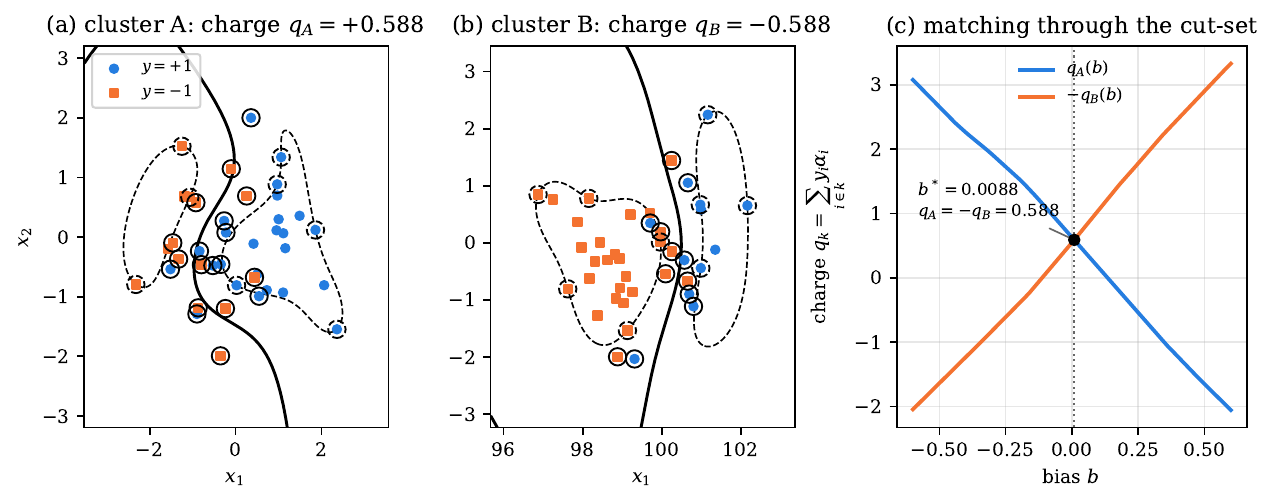}
\caption{Decomposition of the SVM by a cut-set. Two clusters of $40$ points, $100$ units apart, so that the RBF kernel ($\sigma=1$, $C=1$) between them vanishes. (\textbf{a},\textbf{b}) Each cluster solved on its own for a common bias: decision boundary (solid), margins $f=\pm1$ (dashed), filled levels ($\alpha_i=C$, solid circles) and levels at the Fermi surface ($0<\alpha_i<C$, dashed circles). Cluster A has more positive points and carries net charge $+0.588$; cluster B carries $-0.588$. (\textbf{c}) The only coupling is the neutrality constraint. As the bias increases, the charge of cluster A falls and that of cluster B rises; the curves $q_A(b)$ and $-q_B(b)$ cross at a single point, which is the bias of the full SVM. The result agrees with the SVM trained on all $80$ points to within $1.2\times10^{-15}$.\label{fig:cutset}}
\end{figure}

The coupling of clusters through the bias, noted in Section~\ref{sec:cluster}, can be made exact. When the kernel graph splits into components that do not interact, the only thing they share is the neutrality constraint $\sum_iy_i\alpha_i=0$: a cut-set consisting of a single facility used by every component. Fixing the charge $q_k=\sum_{i\in k}y_i\alpha_i$ carried by each component decouples them, and the dual becomes a sum over the ways of distributing zero total charge among components that are solved separately. This is the structure of the exact decomposition methods for multi-facility blocking models~\cite{Conway1994EfficientDM}. There the state of the activities that use a cut-set of facilities is fixed, the subsystems on either side become independent, and the normalization constant is a sum over cut-set states of products of subsystem normalization constants; when the demand matrix is sparse, the counterpart of a short-range kernel, this reduces the cost of exact computation by many orders of magnitude. The bias replaces the sum over cut-set states by a single multiplier, the grand-canonical treatment of the cut-set (Section~\ref{sec:ensembles}): for fixed $b$ the dual separates into one box-constrained problem per component, and $b$ is fixed by the single condition $\sum_kq_k(b)=0$. We checked this on two clusters of $40$ points each, with $25$ and $12$ positive labels, placed so far apart that the RBF kernel ($\sigma=1$, $C=1$) between them is exactly zero in double precision. Solving the clusters separately and matching their charges, $q_A=-q_B=0.588$, reproduces the full SVM, its $48$ support vectors and its bias to within $1.2\times10^{-15}$ (Figure~\ref{fig:cutset}). The two clusters carry opposite charges, and the bias is the chemical potential at which they exchange charge.

\section{Beyond Margin Classifiers: Toward a Statistical Physics of Modern Learning Systems}\label{sec:modern}

The previous section stayed within SVMs and kernel methods. Here we ask how far the same physics reaches into the large models that now dominate machine learning: overparameterized classifiers, deep networks and large language models. The SVM remains the anchor. Each direction below starts from a result established for it in Sections~\ref{sec:sites}--\ref{sec:others}, namely exclusion, residual entropy, maximum-entropy selection, condensation or loss-system blocking, and asks where the same mechanism appears in a modern architecture. Some of these links are direct consequences of the results, and we say so; the others are conjectures, stated as such.

\subsection{Generalization and scale}

Two large-scale phenomena of current interest in machine learning have natural readings in this language. The test error of the max-margin classifier peaks at the separability (interpolation) threshold, the ``double descent'' of~\cite{Belkin2019,Deng2019}; in the present picture the peak coincides with condensation, where $N=\|\vw\|^2$ diverges. In the opposite, strongly overparameterized regime ($d\gtrsim n\log n$ for isotropic Gaussian data) every training point becomes a support vector~\cite{Hsu2021}: a sharp transition to a phase in which every particle sits at the margin and the SVM coincides with the minimum-norm interpolator. Both transitions are sharp only in the limit of large systems. A thermodynamic treatment of them, including the finite-size windows that decide whether they can be observed on data sets of realistic size, is left for future work.

\subsection{Deep networks}\label{sec:deep}

The construction concerns margin classifiers, but several of its elements reappear in deep learning, and we list four directions as conjectures.

\begin{itemize}
\item \emph{Training as cooling.} On separable data, gradient descent on the logistic loss converges in direction to the maximum-margin classifier while the norm of the weights grows without bound~\cite{Soudry2018}, and for deep homogeneous networks, such as ReLU networks without biases, gradient descent on the cross-entropy loss converges to a KKT point of a margin-maximization problem~\cite{LyuLi2020}. In the language of this paper the growing norm is a falling temperature, $T\sim1/\|\vw\|$: long training cools the finite-temperature (logistic) solution toward the hard-margin Bose ground state, and the residual-entropy laws of Section~\ref{sec:lowT} would then describe how the loss approaches its limit.
\item \emph{Wide networks as kernel machines.} In the limit of infinite width, a network trained by gradient descent evolves as a kernel method with the neural tangent kernel~\cite{Jacot2018}. The results of Section~\ref{sec:kernels} then apply directly: the architecture fixes the kernel, that is the medium, and with it whether the trained network is a dilute Bose gas or one close to condensation. The peak of the test error at the interpolation threshold (Section~\ref{sec:limit} and the preceding subsection) would be the condensation of this gas.
\item \emph{Routing to experts as a loss network.} In mixture-of-experts models each token is routed to one or a few experts, each expert processes at most a fixed number of tokens per batch, set by a capacity factor, and tokens beyond that capacity are dropped~\cite{Fedus2022}. This is a loss system in the sense of Section~\ref{sec:erlang}: experts are facilities with a fixed number of servers, and routing a token to several experts is the multi-facility model~\eqref{eq:Gmulti}. Blocking theory and its limits of large size could predict the fraction of dropped tokens and guide the choice of the capacity factor, and the large-network results of Section~\ref{sec:largenets} suggest how the drop rate scales with the number of experts.
\item \emph{Gradient noise and the choice of examples.} Stochastic gradient descent with a constant step behaves like sampling from a stationary distribution, with an effective temperature set by the step size and the batch size~\cite{Mandt2017}. The effective temperature $\Teff^2=T^2+\pi s^2/8$ of Section~\ref{sec:lowT}, which combines smoothing with parameter noise, suggests how such noise and the smoothing of the loss add. Finally, the occupations $n_i=\alpha_i/C$ rank the training points by how much they hold the boundary, a ranking related to the empirical observation that some training examples are repeatedly forgotten and others can be removed without loss of accuracy~\cite{Toneva2019}.
\end{itemize}

\subsection{Large language models}\label{sec:llm}

Several ingredients of large language models fit the construction directly, and the first three below are consequences of results already established, not analogies.

\begin{itemize}
\item \emph{Preference training at finite and zero temperature.} Direct preference optimization~\cite{Rafailov2023} aligns a language model with human preferences by minimizing $-\ln\sigma(\beta z)$, where $z$ is the difference of the log-probability ratios of a preferred and a rejected response and $\beta>0$ is a parameter. Divided by $\beta$, this loss is the temperature-smoothed hinge of Section~\ref{sec:smooth}, $T\ln\bigl(1+e^{(\mu-z)/T}\bigr)$, with temperature $T=1/\beta$ and margin target $\mu=0$. As $T\to0$ it tends to the hinge $\max(0,-z)$, and SLiC-HF~\cite{Zhao2023} uses exactly a hinge, $\max(0,\delta-z)$, on the difference of log-likelihoods. The two methods are therefore the Fermi system at finite and at zero temperature. For a fixed representation of the responses the residual-entropy law of Section~\ref{sec:lowT} gives the first-order difference between the two objectives, fixed by the preference pairs that lie at the margin; whether it continues to hold approximately when the whole network is trained is an open question.
\item \emph{Decoding temperature and ties.} A language model generates text by sampling the next token from $\operatorname{softmax}(\bm s/T)$, where $\bm s$ are the scores of the tokens and $T$ is a temperature set by the user. As $T\to0$ the distribution tends to the uniform distribution over the tokens of highest score: when several tokens are tied, the limit selects the maximum-entropy distribution among the optimal ones, the counterpart of Corollary~\ref{cor:maxent}. The free energy obeys the same residual-entropy law, $T\ln\sum_je^{s_j/T}=s_{\max}+T\ln k+o(T)$, where $k$ is the number of tied tokens and $\ln k$ is the residual entropy. Greedy decoding is the ground state, and ties are its degeneracy.
\item \emph{Calibration as a fugacity.} Modern networks are often over-confident, and the standard remedy, temperature scaling~\cite{Guo2017}, divides all scores by a single temperature fitted by maximum likelihood on held-out data. As for the intercept of logistic regression (Section~\ref{sec:ensembles}), this is a one-dimensional convex problem, convex in $1/T$, in which a single thermodynamic parameter is chosen so that a predicted mean matches an observed one.
\item \emph{Serving as a loss system.} When a language model serves many users, the attention keys and values of each active request are held in the memory of the accelerator, and when memory is full new requests must wait or be rejected; memory managers such as PagedAttention~\cite{Kwon2023} allocate it in blocks. This is a loss system with a shared capacity, of the kind treated in Sections~\ref{sec:erlang} and~\ref{sec:genexcl}, with requests of different lengths holding different numbers of blocks. Blocking theory and its large-system limits could predict rejection rates and guide the sizing of memory: performance analysis in the classical sense, applied to a new kind of system. The occupations of Section~\ref{sec:fermisea} suggest a related use on the classification side: the fraction of test points in the window $0<n_i<1$ around the Fermi level, which requires no labels, could serve as an estimate of the error rate.
\item \emph{Attention sinks as condensation.} Attention weights are a Boltzmann distribution over the keys, with no upper limit on the weight of any one key. Language models are observed to place a large share of their attention on a few initial tokens, whatever their content, the so-called attention sinks~\cite{Xiao2024}. We conjecture that this is a form of condensation: uncapped occupations collapsing onto a few levels, as in the Bose system of Section~\ref{sec:bose}. Sparse alternatives to the softmax, such as sparsemax~\cite{Martins2016}, assign exactly zero weight to most keys, as the soft-margin SVM does to most training points, and a capped attention would be the corresponding Fermi system.
\end{itemize}

\section{Conclusions}\label{sec:conclusions}

Margin classifiers are degenerate Fermi and Bose systems. The temperature-smoothed SVM dual is exactly a grand potential with fermionic entropy; the SVM is its ground state, Pauli exclusion is the box constraint, and support vectors are the filled and Fermi-surface states. Taking this seriously yields statements that are new on the learning side: a residual-entropy law that fixes the first-order cost of smoothing in terms of the free support vectors; an effective temperature combining smoothing and parameter uncertainty; an ensemble-equivalence explanation of the relation between $C$- and $\nu$-SVMs; and a condensation picture in which the hard margin diverges at the separability threshold while exclusion keeps the soft margin regular. Replacing Fermi--Dirac by Bose--Einstein or Maxwell--Boltzmann statistics gives the hard-margin SVM and the exponential loss of boosting, so three classical classifiers are the three quantum statistics of one construction. The hard margin is reached either by lifting the exclusion cap or by cooling a Bose gas, and its residual-entropy law, unlike the fermionic one, receives a contribution from every support vector and is not bounded. The picture extends beyond these statements. The bias of the SVM acts as a magnetic field on spins given by the labels, and its susceptibility is that of Pauli paramagnetism, carried by the free support vectors alone. The separability threshold is a mean-field critical point with exact finite-size scaling, at which the size of the problem and the cost $C$ enter through the single combination $dC$. Kernels turn the interaction between charges into a function of distance, and for short-ranged kernels the solution is organized by a cluster expansion. On the Wisconsin breast-cancer data, the residual-entropy law predicts the first-order cost of smoothing to within $0.02\%$ from the $17$ free support vectors alone. On Fisher's Iris data the same system appears in both forms: setosa against the other species is a Bose gas, dilute in the petal plane and close to condensation in the sepal plane, and versicolor against virginica is a Fermi sea, in which the zero-temperature limit selects the maximum-entropy solution among the optimal ones. A kernel acts as a change of medium: it alters the interaction between the points but not their statistics, and it decides whether the Bose system exists and how close it is to condensation. The same two statistics govern switching networks, which have no transition, and the Erlang loss system, which condenses, and their large-size limits show the same sharp transitions and finite-size windows as the SVM. When the kernel graph splits into clusters, the bias is the chemical potential at which they exchange charge, the grand-canonical counterpart of the exact cut-set decompositions of blocking models. The same grand-canonical reasoning that was developed to analyze blocking in large computer systems thus describes how a classifier allocates its support among training points. The same language may help with larger learning systems: training a network with the cross-entropy loss as slow cooling toward a margin classifier, wide networks as kernel machines whose architecture sets the medium, the routing of tokens to experts of limited capacity as a loss network (Section~\ref{sec:deep}), and, for large language models, preference training, decoding temperature and calibration as the same system at finite and zero temperature (Section~\ref{sec:llm}).


\begin{acknowledgments}
This research received no external funding. During the preparation of this 
study, the author used Claude (Opus 5.5, Anthropic) to assist with deriving and checking formulas, 
writing and running the simulation and analysis code, producing the tables and figures, and drafting 
and editing the manuscript text. The author directed the research, reviewed and edited all output, 
and takes full responsibility for the content of this publication. The author declares no conflicts of interest.
\end{acknowledgments}

\section*{Data availability}
The Python code that reproduces every figure and numerical value in this paper (Figures~\ref{fig:ex1}--\ref{fig:cutset}, the checks in Sections~\ref{sec:pauli}, \ref{sec:boseresid}, \ref{sec:critical}, \ref{sec:switching}, \ref{sec:treekernel}, \ref{sec:largenets}, \ref{sec:erlang}, \ref{sec:iris}, \ref{sec:cluster}, \ref{sec:features} and~\ref{sec:cutset}, and the breast-cancer experiment), together with the numerical outputs and the figures, is available at 

\noindent
\url{https://github.com/eugenepinsky1/svm_fermi} (last accessed November 30, 2026).

\noindent
 Synthetic data are generated with fixed random seeds; the Wisconsin diagnostic breast-cancer data are publicly available from the UCI Machine Learning Repository~\cite{UCIBreastCancer}
and are distributed with scikit-learn.

\bibliography{references}

\end{document}